\documentclass[11pt,a4paper]{article}

\usepackage[utf8]{inputenc}
\usepackage[T1]{fontenc}
\usepackage{lmodern}
\input{t1lmr.fd}
\DeclareFontShape{T1}{lmr}{bx}{sc}{<->ssub*lmr/bx/n}{}
\usepackage[margin=1in]{geometry}
\usepackage{microtype}
\AtBeginDocument{\renewcommand{\_}{\textunderscore\allowbreak}}
\begingroup
\catcode`\-=\active
\catcode`\/=\active
\gdef\mdoTTbreaks{%
  \catcode`\-=\active \catcode`\/=\active
  \def-{\char`\-\allowbreak}%
  \def/{\char`\/\allowbreak}%
}
\endgroup
\NewCommandCopy{\mdoOrigTexttt}{\texttt}
\DeclareRobustCommand{\texttt}{\begingroup\mdoTTbreaks\mdoTextttArg}
\newcommand{\mdoTextttArg}[1]{\mdoOrigTexttt{\scantokens{#1\noexpand}}\endgroup}
\usepackage{amsmath,amssymb,amsfonts,amsthm}
\usepackage{booktabs}
\usepackage{tabularx}
\usepackage{xcolor}
\usepackage{graphicx}
\usepackage{pgfplots}
\pgfplotsset{compat=1.18}
\usepackage{listings}
\usepackage{upquote}
\usepackage{tcolorbox}
\tcbuselibrary{skins,breakable}

\usepackage{tikz}
\usetikzlibrary{
    arrows.meta,
    positioning,
    matrix,
    fit,
    calc,
    shapes.geometric,
    shapes.misc,
    shapes.symbols,
    backgrounds,
    shadows.blur,
    decorations.pathreplacing,
    patterns
}

\definecolor{mdoOrange}{RGB}{232, 113, 10}
\definecolor{mdoGray}{RGB}{95, 99, 104}
\definecolor{mdoLightGray}{RGB}{241, 243, 244}
\definecolor{mdoBorder}{RGB}{218, 220, 224}
\definecolor{mdoLink}{RGB}{15, 55, 115}

\lstdefinestyle{mdoListing}{
    backgroundcolor=\color{black!3},
    basicstyle=\ttfamily\small,
    breaklines=true,
    captionpos=b,
    frame=single,
    rulecolor=\color{black!25},
    numbers=left,
    numberstyle=\tiny\color{black!55},
    keywordstyle=\color{black}\bfseries,
    commentstyle=\color{black!65}\itshape,
    stringstyle=\color{black!85},
    showstringspaces=false,
    tabsize=2
}
\usepackage[
    colorlinks=true,
    linkcolor=mdoLink,
    citecolor=mdoLink,
    urlcolor=mdoLink,
    pdfauthor={Martin Lukasiewycz},
    pdftitle={MDO: A File Format for Teaching LLMs to Define a Design Space}
]{hyperref}
\usepackage{cleveref}

\theoremstyle{definition}

\theoremstyle{plain}

\theoremstyle{remark}

\newcommand{\mdo}{\textsc{MDO}}

\newtcolorbox{todobox}[1][Not Yet Implemented]{
    enhanced,
    breakable,
    colback=mdoOrange!7,
    colframe=mdoOrange,
    boxrule=0.6pt,
    leftrule=3.5pt,
    arc=2pt,
    left=8pt,
    right=8pt,
    top=5pt,
    bottom=5pt,
    before skip=6pt,
    after skip=6pt,
    fontupper=\small,
    before upper={\textcolor{mdoOrange}{\textbf{TODO (#1):}}\space}
}

\title{\textbf{\mdo{}: A File Format for Teaching LLMs\\[2pt]to Define a Design Space}}

\author{
    \textbf{Martin Lukasiewycz} \\
    \texttt{martin.lukasiewycz@axiomfab.org}
}

\date{}

\begin{document}

\maketitle

\begin{abstract}
Large language models (LLMs) readily draft technical specifications and creative scripts in Markdown, yet autoregressive generation favors immediate commitment.
On open-ended prompts, an LLM silently collapses unspoken trade-offs into a single implicit path.
Static prose lists leave compatibility rules and budgets unverified, whereas sequential clarifying questions force early commitment before downstream trade-offs are visible.
As a remedy, this paper presents \mdo{}, a document format, exploration interface, and authoring workflow that embeds structured design spaces inside readable Markdown.
For this purpose, an LLM generates an \mdo{} document combining discrete, numeric, and ordering decisions with conditional text sections and option metadata.
Boolean and pseudo-Boolean constraints capture cross-cutting dependencies and budgets while separating model recommendations from hard feasibility.
A deterministic local solver evaluates these rules in under a second without LLM round-trips, surfacing implied choices, feasible ranges, and conflicts via unit and bound propagation.
A compact authoring guide prevents common syntax slips upfront, while a local validator catches and repairs remaining structural or logical errors.
As users explore choices in any order and settle decisions, progressive materialization simplifies remaining conditions and folds chosen text into plain Markdown.
In controlled experiments on four data-sheet tasks across five models from two families, guided authoring achieves 100\% first-pass validity at lower token cost, while open-ended authoring with a mid-tier reasoning model across 16 tasks reaches 90.6\% first-pass validity (100\% after one repair) and steers spaces from 25 to 10{,}000 feasible configurations.
The open-source \mdo{} implementation is available at \url{https://github.com/axiomfab/mdo}.
\end{abstract}

\section{Introduction}\label{sec:introduction}

\begin{figure}[t]
\centering
\begin{tikzpicture}[
    font=\normalsize,
    >=Stealth,
    docNode/.style={
        rectangle,
        draw=black,
        line width=0.8pt,
        fill=white,
        align=center,
        text width=3.60cm,
        minimum height=1.22cm,
        inner sep=5pt
    },
    compNode/.style={
        rectangle,
        rounded corners=6pt,
        draw=black,
        line width=0.8pt,
        fill=white,
        align=center,
        text width=3.60cm,
        minimum height=1.22cm,
        inner sep=5pt
    },
    gateNode/.style={
        rectangle,
        dashed,
        draw=black,
        line width=0.8pt,
        fill=black!5,
        align=center,
        text width=3.60cm,
        minimum height=1.22cm,
        inner sep=5pt
    },
    subHdr/.style={
        font=\footnotesize\bfseries,
        align=center,
        inner sep=1pt
    },
    flowEdge/.style={
        ->,
        draw=black,
        line width=0.75pt
    },
    edgeLabel/.style={
        font=\footnotesize,
        align=center,
        fill=white,
        inner sep=1.5pt
    }
]

\matrix (ov) [
    matrix of nodes,
    row sep=1.35cm,
    column sep=1.72cm,
    nodes in empty cells
] {
    |[gateNode]| {\textbf{User}\\[-2pt]{\footnotesize Prompts \& revises}} &
    |[compNode]| {\textbf{LLM}\\[-2pt]{\footnotesize Implicit single path}} &
    |[docNode]| {\textbf{Plain \texttt{.md} File}\\[-2pt]{\footnotesize Static draft}} \\[0.65cm]
    |[compNode]| {\textbf{LLM + Validator}\\[-2pt]{\footnotesize Runs once on prompt}} &
    |[docNode]| {\textbf{\texttt{.mdo} Design Space}\\[-2pt]{\footnotesize Prose, options \& rules}} &
    |[docNode]| {\textbf{Plain \texttt{.md} File}\\[-2pt]{\footnotesize Finalized document}} \\
    &
    |[gateNode]| {\textbf{User}\\[-2pt]{\footnotesize Explores \& decides}} &
    \\
};

\node[subHdr, above=5pt of ov-1-2] {(a) Conventional Linear LLM Drafting (Repeated LLM Rewrites)};
\node[subHdr, above=5pt of ov-2-2] {(b) \mdo{} Workflow (One-Shot Design Space \& Local User Exploration)};

\draw[flowEdge] (ov-1-1) -- node[edgeLabel, above=3pt] {prompt /\\[-2pt]edit} (ov-1-2);
\draw[flowEdge] (ov-1-2) -- node[edgeLabel, above=3pt] {rewrites} (ov-1-3);
\draw[flowEdge] (ov-1-3) to[bend left=22] node[edgeLabel, below=2pt] {reads \& critiques} (ov-1-1);

\draw[flowEdge] (ov-2-1) -- node[edgeLabel, above=3pt] {creates once} (ov-2-2);
\draw[flowEdge] (ov-3-2) to[bend left=18] node[edgeLabel, left=4pt] {selects\\[-2pt]choices} (ov-2-2);
\draw[flowEdge] (ov-2-2) to[bend left=18] node[edgeLabel, right=4pt] {unit prop.\\[-2pt]\& bounds} (ov-3-2);
\draw[flowEdge] (ov-2-2) -- node[edgeLabel, above=3pt] {all decided} (ov-2-3);

\end{tikzpicture}
\caption{Comparison between conventional linear LLM drafting and the \mdo{} workflow. (a)~In standard prompting, the user repeatedly asks an LLM to rewrite a static \texttt{.md} draft whenever choices change, causing unstated rules and budgets to drift. (b)~Using the \mdo{} format, an LLM runs once with local validation to generate a \texttt{.mdo} design space; the user then explores options locally with near-zero-latency SAT and PB propagation until all decisions are made and the file collapses into a plain \texttt{.md} document.}
\label{fig:overview_lifecycle}
\end{figure}
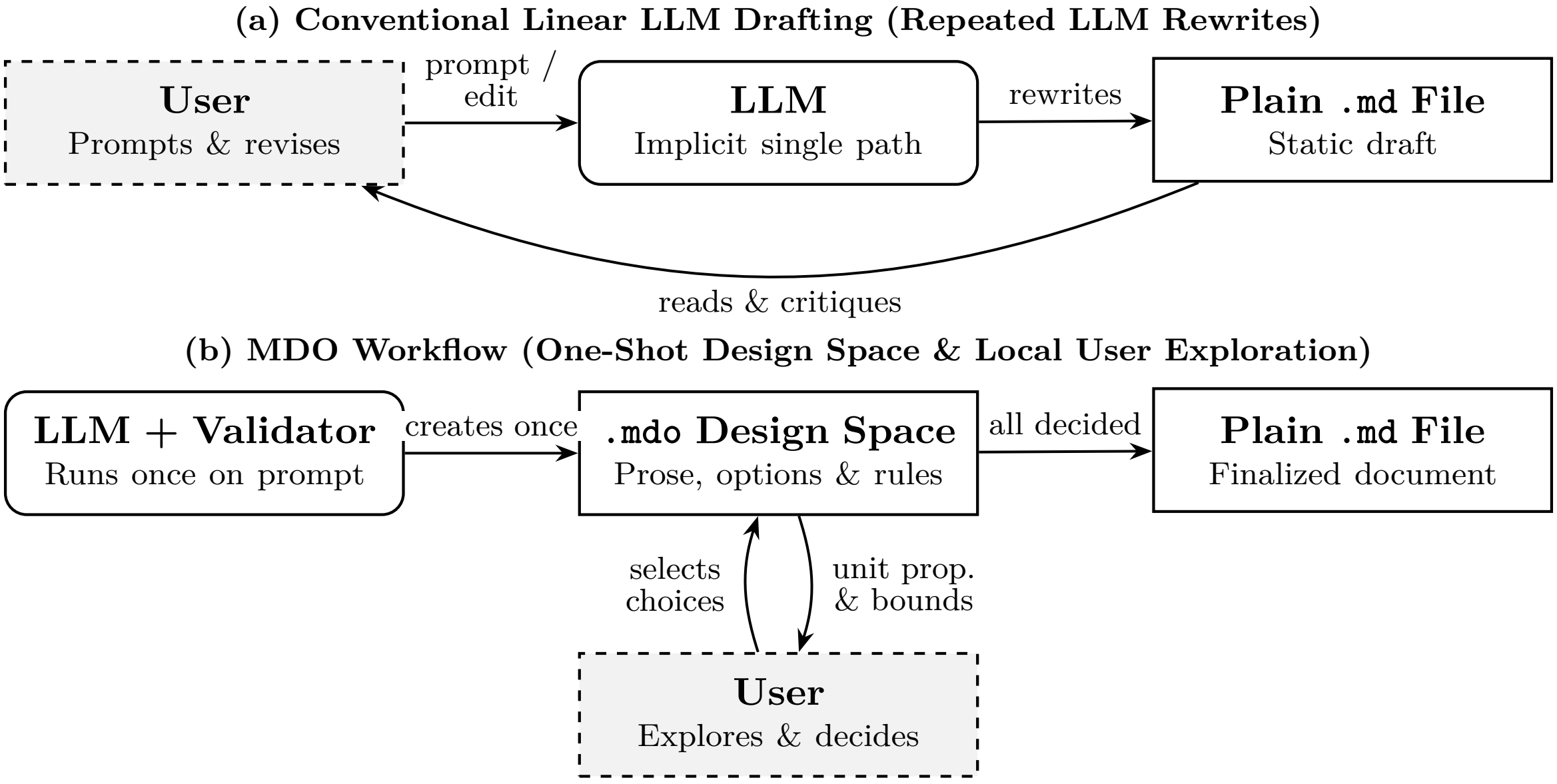

Large language models (LLMs) are widely used to draft Markdown documents ranging from software specifications, hardware architectures, and operational plans to creative scripts and articles.
Early-stage drafting leaves many choices open, for both technical and editorial reasons.
In engineering designs, choosing a storage engine constrains backup policies and memory budgets, whereas in creative writing, choosing a narrative arc or tone is a matter of user taste.
Autoregressive text generation, however, favors immediate linear commitment.
Given an open-ended prompt, an LLM typically resolves unspoken trade-offs and stylistic forks silently, writing the entire Markdown document around one implicit path (\Cref{fig:overview_lifecycle}a).

Conversational workarounds shift this burden without resolving it.
Asking an LLM to list options in static prose scatters alternatives across disconnected paragraphs or comparison tables with no shared state.
Cross-cutting compatibility rules and resource budgets, such as cost ceilings, memory limits, or stage orderings, remain informal claims that a standard Markdown viewer cannot check.
Conversely, instructing an agent to interview the user through sequential clarifying questions~\cite{zhang2023clarify} turns a coupled problem into a greedy, order-dependent walk.
Early answers narrow the design space before surrounding context or downstream consequences are visible, and changing an earlier answer requires regenerating prose where unstated rules often drift.

Existing toolchains address halves of this problem in isolation.
In software product line engineering, feature-modeling notations and textual variability languages such as Feature-Oriented Domain Analysis (FODA)~\cite{kang1990foda}, Clafer~\cite{bak2016clafer}, and the Universal Variability Language (UVL)~\cite{benavides2025uvl} pair with SAT-backed configurators~\cite{thum2014featureide,franz2021configfix} to check logical and numerical consistency~\cite{biere2021handbook}.
Those workbenches treat variability models as permanent, standalone domain artifacts for maintaining product families over time, separate from narrative Markdown documents.
Conversely, reactive Markdown ecosystems such as Idyll~\cite{conlen2018idyll}, MDX~\cite{otander2018mdx}, Observable~\cite{bostock2018observable}, and Quarto~\cite{allaire2022quarto} embed interactive controls inside prose, yet rely on forward dataflow.
Forward dataflow cannot prune incompatible upstream choices, propagate logical implications backward, or retire controls back into static text~\cite{rule2018exploration}.
Recent LLM exploration interfaces, including Luminate~\cite{suh2024luminate} and Selenite~\cite{liu2024selenite}, surface explicit design dimensions before commitment, but treat options as unconstrained grids and require fresh LLM calls to update prose.

To bridge this gap, this paper presents \mdo{}, a document format, solver-backed exploration interface, and closed-loop authoring workflow for representing constrained design spaces inside readable Markdown (\Cref{fig:overview_lifecycle}b).
Rather than collapsing open choices prematurely or interviewing the user in a fixed order, an LLM generates a single version-controlled \texttt{.mdo} file (or \texttt{.opt.md} for standard Markdown previews).
Users can also write or edit the file by hand, though delegating markup and constraint wiring to an LLM avoids the overhead of learning new syntax.
The document interleaves narrative text with typed decisions, option annotations, conditional text sections, and declarative Boolean and pseudo-Boolean (PB) constraints.
Variability in \mdo{} serves as temporary scaffolding toward a finished document, whether a technical specification, a system design, a script, or an article.
As the user settles decisions in any order, interactive controls and conditional branches fold into the text until only a plain Markdown file (\texttt{.md}) remains.

Three design principles shape the \mdo{} workflow:
\begin{enumerate}
    \item \textbf{Rich decision primitives with local SAT and PB solving:} \mdo{} represents open choices as categorical options, Boolean toggles, bounded numeric ranges, and item orderings (\Cref{sec:design_space_anatomy}). Options can carry any metadata that helps a user weigh trade-offs, such as rationales, pros and cons, model recommendations, or numeric costs, alongside live numerical summaries computed across choices. Hard compatibility rules and resource budgets are expressed as Boolean and PB constraints that remain strictly separate from soft recommendations (\Cref{sec:formalization}). A bundled solver checks these constraints locally in well under a second without LLM calls, using unit and bound propagation to surface implied choices, narrow valid numeric ranges, and explain conflicts.
    \item \textbf{Guided LLM authoring with a local validator safety net:} Standard syntax-constrained decoding~\cite{willard2023efficient,geng2023grammar} is unavailable on many hosted LLMs and only checks local grammar rules such as balanced tags. It cannot verify whole-document consistency, such as checking that every option defines a required cost attribute or that all constraints can be satisfied simultaneously. Following verifier-in-the-loop workflows~\cite{kambhampati2024modulo,gou2024critic}, \mdo{} pairs a compact authoring guide with a fast, zero-dependency local validator (\Cref{sec:llm_authoring}). With the authoring guide, LLMs usually produce valid \texttt{.mdo} documents on the first pass; when a draft does contain syntax, typing, or satisfiability mistakes, validator diagnostics let the LLM repair them locally before user handoff.
    \item \textbf{Interactive exploration and progressive materialization:} Users open \texttt{.mdo} documents in a standalone browser page, a code editor, or an agent side pane (\Cref{sec:mdo_format}). They can explore coupled choices in any order, preview conditional text branches, leave review comments for follow-up LLM edits, and freeze settled decisions once verified consistent. \emph{Progressive materialization} then compiles resolved choices directly into the document step by step: finalized selections replace inline controls, impossible text branches are removed, and partially resolved conditions are simplified in place. Because edits replace only the affected tag spans, all surrounding Markdown formatting stays untouched until every choice is settled and a plain \texttt{.md} file is emitted.
\end{enumerate}

An empirical evaluation (\Cref{sec:experimental_results}) tests this workflow on a 16-task benchmark suite drawn from four public corpora spanning software requirements, hardware bills of materials, multi-stage planning, and open-ended user prompts.
In a 100-run controlled study on four data-sheet tasks across five models from the Gemini~4 and Claude~5.5 families (\Cref{sec:eval_authoring}), the authoring guide lifts first-pass strict validity from 57.5\% under a minimal grammar prompt to 100\% across every model.
Preventing full-draft repair turns lowers overall token usage by 22.3\% and wall-clock latency by 9.8\%, while validator diagnostics still recover 16 of 17 failed minimal-prompt drafts in one repair turn (97.5\% overall convergence).
Guided \mdo{} drafting requires roughly three times the tokens of a single-solution Markdown baseline, and mid-tier models match frontier models with zero high-complexity sizing violations.
In a 64-run open-ended study evaluating Gemini~4 Neon across all 16 benchmark tasks without pre-built data sheets (\Cref{sec:eval_steering}), drafts reach 90.6\% first-pass validity and 100\% validity within a single repair turn.
Appending a single natural-language size target steers feasible configuration counts monotonically from 25 to 10{,}000 across every task while varying mean token use across steered tiers by under 7\% (and within 13\% of unsteered drafting).

\subsection{Contributions of the Paper}

Specifically, this paper makes four contributions:
\begin{enumerate}
    \item A taxonomy of document-embedded design-space primitives (\Cref{sec:design_space_anatomy}) and their formalization as a pseudo-Boolean specification supporting hybrid 0--1 encodings, unit and bound propagation, implied choices, feasible ranges, and step-by-step convergence (\Cref{sec:formalization}).
    \item The \mdo{} document format (\texttt{.mdo} and \texttt{.opt.md}), solver-backed interactive exploration interface, and format-preserving compilation into plain \texttt{.md} (\Cref{sec:format_decisions,sec:format_constraints,sec:format_values,sec:format_materialization}).
    \item A closed-loop LLM authoring workflow combining a compact authoring guide with a zero-dependency local validator that catches and repairs structural and logical errors prior to user review (\Cref{sec:llm_authoring}).
    \item An empirical evaluation across a 16-task benchmark suite drawn from four public corpora, measuring multi-model authoring reliability, validator impact, and design-space size steering (\Cref{sec:experimental_results}).
\end{enumerate}

The remainder of this paper is organized as follows.
\Cref{sec:design_space_anatomy} walks through the core decision primitives, conditional primitives, constraints, and step-by-step convergence workflow using a concrete example.
\Cref{sec:formalization} formalizes this model as a pseudo-Boolean specification, covering 0--1 variable encodings, unit and bound propagation, conflict explanations, feasible value ranges, and condition simplification.
\Cref{sec:mdo_format} presents the \mdo{} file syntax, interactive UI controls, format-preserving Markdown compilation, viewer integrations, and validator-backed LLM authoring loop.
\Cref{sec:experimental_results} reports the experimental results, \Cref{sec:related_work} compares \mdo{} against feature modeling, reactive Markdown, constraint configurators, and LLM exploration tools, and \Cref{sec:conclusion} concludes the paper and outlines future work.

\section{Anatomy of a Document-Embedded Design Space}\label{sec:design_space_anatomy}

When an LLM drafts a system specification, project plan, or creative script in plain Markdown, it must commit to a single narrative path and either omit alternatives or scatter them across static text.
A document-embedded design space turns those implicit forks into explicit, typed decision primitives placed directly inside the prose.
Logical compatibility rules, ordering precedences, and numeric resource budgets keep coupled options consistent as a user explores trade-offs and makes editorial choices.

To make these concepts concrete, consider a traveler prompting an LLM for a \emph{3-City Italy Trip Planner} under a \texttt{\$1,600} budget cap.
Four coupled choices remain open: selecting a \texttt{Transport Mode} (\texttt{High-Speed Rail} or \texttt{Rental Car}), toggling a Chianti \texttt{Winery Stop}, sizing \texttt{Total Nights} across hotels, and ordering a three-stop \texttt{City Route} (\texttt{Rome}, \texttt{Florence}, and \texttt{Venice}) whose intercity travel fares depend on which city pairs are visited consecutively.
While software, hardware, and machine-learning specifications motivate \mdo{}'s core engineering workflow (\Cref{sec:introduction,sec:experimental_results}), this everyday itinerary lets any reader inspect trade-offs without specialized domain background.
Before formalizing the constraint model in \Cref{sec:formalization} and concrete file syntax in \Cref{sec:mdo_format} (where \Cref{lst:mdo_decisions} shows the corresponding document source), the subsections below use this itinerary to introduce decision primitives (\Cref{sec:decision_primitives}), conditional primitives (\Cref{sec:conditional_primitives}), and constraints and convergence (\Cref{sec:convergence_intuition}).

\subsection{Decision Primitives}\label{sec:decision_primitives}

An \mdo{} document declares a finite set of named decisions.
Each decision has a discrete domain of at least two allowed values and a lifecycle status (\emph{open} or \emph{locked}) that governs whether it remains mutable during interactive exploration.
\mdo{} organizes open points into four primitive families (spanning the five types in \Cref{tab:decision_primitives}):

\begin{enumerate}
    \item \textbf{1-of-$n$ categorical choices:} A finite set of at least two named options presented inline as a dropdown selector. In the Italy trip example, \texttt{Transport Mode} selects between \texttt{High-Speed Rail} and \texttt{Rental Car}.
    \item \textbf{Boolean toggles:} A binary choice between true and false presented as an inline toggle. In the Italy trip example, \texttt{Winery Stop} enables or skips a half-day Chianti vineyard tasting.
    \item \textbf{Bounded integers and bounded decimal numbers:} Finite, ordered sets of numeric values presented as an interactive stepper and range slider, declared either as a uniform arithmetic grid (lower bound, upper bound, and step size) or as an explicit list of discrete values. The two variants differ in numeric precision: bounded integers restrict selections to whole-number counts, whereas bounded decimal numbers permit finite decimal quantities. In the Italy trip example, \texttt{Total Nights} ranges over whole-number counts from \texttt{4} to \texttt{10} in steps of \texttt{1}, whereas a decimal cap such as daily driving hours in 0.5\,h increments uses a bounded decimal grid.
    \item \textbf{Permutations and element ordering:} The set of $N!$ bijections ordering $N$ named items, supporting either a \emph{linear} path topology ($1 \to \dots \to N$, default) or an origin-anchored \emph{cyclic} tour topology ($1 \to \dots \to N \to 1$, wrapping slot $N$ back to slot $1$ for round-trip itineraries or ring schedules). Beyond relative precedence (requiring one item to appear earlier or later than another), permutations support consecutive transition predicates: directed immediate succession (item $b$ immediately follows item $a$) and undirected adjacency ($a$ and $b$ occupy consecutive slots in either order). Depending on document layout, a permutation reorders either a compact numbered item list or entire prose sections directly in place. In the Italy trip example, \texttt{City Route} orders the \texttt{Rome}, \texttt{Florence}, and \texttt{Venice} itinerary sections along a linear route.
\end{enumerate}

Both numeric and ordering primitives restrict domains to finite discrete sets.
Numeric decisions operate over exact discrete grids or value lists; extending decimal grids to continuous real intervals via satisfiability modulo theories (SMT) solvers is a natural extension, but remains out of scope for this paper.
Similarly, permutation decisions cap the number of reordered items (at most $N = 10$ in \mdo{}) for solver efficiency so that the $N!$ search space does not grow prohibitively large.

\begin{table}[t]
\centering
\caption{Overview of the decision primitives in \mdo{}, their discrete domain structure, inline UI control, and quantitative attribute attachment.}
\label{tab:decision_primitives}
\begin{tabularx}{\textwidth}{@{}l >{\raggedright\arraybackslash}X l l@{}}
\toprule
\textbf{Primitive} & \textbf{Domain (at least 2 values)} & \textbf{Inline Control} & \textbf{Attributes} \\
\midrule
Categorical choice & Named options (1-of-$n$) & Dropdown & Per option \\
Boolean toggle & True or false ($0$--$1$) & Toggle & Per option \\
Bounded integer & Whole-number grid or value list & Stepper / slider & Per unit \\
Bounded decimal & Decimal grid or value list & Stepper / slider & Per unit \\
Permutation & Item orderings ($N!$) & Reorder card / blocks & Per item \\
\bottomrule
\end{tabularx}
\end{table}

Decisions rarely exist as bare value sets; users compare alternatives through trade-off notes, quantitative costs, and initial model suggestions.
\mdo{} therefore attaches three forms of human-readable, quantitative, and advisory metadata directly to decisions.

\paragraph{Descriptions and Trade-Off Metadata.}
Every decision carries a human-readable label and an optional rationale explaining why the choice matters or why a particular selection is recommended.
Individual options and permutation items can further define a concise summary, neutral factual details, and explicit pros and cons.
In the Italy trip example, \texttt{Rental Car} records door-to-door access to Tuscan hill towns and vineyards as a pro and historic-center traffic cameras and garage fees as a con, placing practical context directly beside the selector.

\paragraph{Typed Attributes.}
Decisions can also carry scalar attributes whose values are finite numbers, strings, or Booleans.
On categorical and Boolean decisions, attributes attach per option; on numeric decisions, they attach per unit and scale linearly with the selected value; and on permutations, they attach per item alongside each item's 1-based sequence position.
String and Boolean attributes provide structured descriptive metadata when inspecting options, whereas numeric attributes also participate directly in budget constraints and derived expressions, either on an individual decision or summed across all decisions sharing an attribute name.
In the Italy trip example, \texttt{Winery Stop} attaches \texttt{\$140} when enabled and \texttt{\$0} otherwise, and \texttt{Total Nights} attaches \texttt{\$160} per night.
Intercity transit fares depend on both \texttt{Transport Mode} and which city pairs are visited consecutively: \texttt{High-Speed Rail} sets base leg fares (\texttt{\$80} for \texttt{Rome}--\texttt{Florence}, \texttt{\$90} for \texttt{Florence}--\texttt{Venice}, and \texttt{\$160} for \texttt{Rome}--\texttt{Venice}), and \texttt{Rental Car} adds per-leg driving differentials (\texttt{+\$80}, \texttt{+\$80}, and \texttt{+\$140}, yielding \texttt{\$160}, \texttt{\$170}, and \texttt{\$300}) via consecutive-adjacency predicates and Boolean-indicator products.

\paragraph{Model Confidence.}
Any decision primitive may attach optional non-negative confidence weights to candidate options, numeric values, or item orderings, which \mdo{} normalizes into a preference distribution summing to $1$.
Conceptually, confidence weights capture what the authoring LLM would choose if asked to resolve that single decision in isolation, estimating how likely each candidate would be to appear in a standalone plain-Markdown solution independently of other decisions.
On an unselected open permutation, the highest-weight satisfiable ordering seeds the initial displayed sequence without committing a selection, and stylistic choices where the model is indifferent simply omit confidence weights.
Confidence weights remain strictly decoupled from hard constraints: they surface non-binding model recommendations, whereas feasibility is governed exclusively by compatibility and budget rules, so a high-confidence candidate can still be pruned when coupled selections rule it out.
In the Italy trip example, \texttt{Transport Mode} weights \texttt{High-Speed Rail} at \texttt{70\%} and \texttt{Rental Car} at \texttt{30\%}, while \texttt{City Route} weights \texttt{Rome $\to$ Florence $\to$ Venice} at \texttt{70\%} as the default south-to-north arc (followed by \texttt{20\%} for \texttt{Rome $\to$ Venice $\to$ Florence} and \texttt{10\%} for \texttt{Florence $\to$ Rome $\to$ Venice}).

\subsection{Conditional Primitives}\label{sec:conditional_primitives}

Beyond the decision controls themselves, prose and quantitative summaries elsewhere in a document frequently depend on how open decisions resolve.
\mdo{} provides three conditional primitives that react to the active decision state without introducing additional decision variables.

\paragraph{Choice References.}
A decision is typically edited at one primary control point, yet later sections, summaries, or headings often refer back to its value.
Read-only choice references mirror a decision's resolved option label, numeric value, or arrow-delimited item sequence elsewhere in the text.
In the Italy trip example, an opening overview sentence mirrors the active \texttt{City Route} sequence inline, and the itinerary introduction echoes the chosen \texttt{Transport Mode} for intercity reservations without duplicating its selector.

\paragraph{Derived Values.}
Documents also embed live quantitative summaries evaluated from arithmetic expressions over numeric decisions, permutation positions, numeric attributes, cross-decision sums, and Boolean indicators.
While participating decisions remain open, a derived value displays a live $[\min, \max]$ range enclosing the values permitted by the active design space; once its inputs resolve, the range collapses to a single formatted number.
In the Italy trip example, budget summaries compute both total trip spend and nightly average cost across pairwise intercity leg fares, the winery detour, and hotel nights, displaying live dollar intervals while choices remain open and collapsing to exact amounts once resolved.

\paragraph{Conditional Prose.}
Paragraphs, configuration snippets, or narrative passages often apply only to specific combinations of choices.
Conditional prose sections guard inline phrases or multi-paragraph blocks with logical or quantitative conditions over decisions.
Sections guaranteed true under the current selections appear directly in the text, sections proven impossible drop away, and adjacent mutually exclusive branches collapse into compact interactive switchers while undecided.
In the Italy trip example, an inline conditional phrase notes the tasting fee when \texttt{Winery Stop} is enabled, a nested conditional block inside the \texttt{Florence} chapter adds the Greve in Chianti detour, and two mutually exclusive blocks switch transit instructions between \texttt{High-Speed Rail} and \texttt{Rental Car}.

\subsection{Constraints and Convergence}\label{sec:convergence_intuition}

Independent decisions define a Cartesian product of combinations, many of which violate domain dependencies or resource budgets.
\mdo{} keeps the option space and conditional prose synchronized through hard constraints and a three-stage convergence workflow.

\paragraph{Constraints.}
Constraints prune invalid combinations across all four primitive families by combining logical dependencies between options, ordering precedences, consecutive transitions (immediate succession or undirected adjacency), or 1-based slot rules on permutations, and linear budgets over numeric decisions, attributes, and weighted Boolean-indicator products.
Rather than relying on an LLM to re-read the document and remember which combinations conflict, a deterministic solver evaluates all constraints locally on every edit without LLM round-trips.
When current selections force another open decision to a single valid option, number, or sequence, \mdo{} surfaces that consequence immediately as an \emph{implied} choice.
When rules narrow numeric domains or item positions, steppers, sliders, and slot ranges tighten to their surviving feasible bounds, and contradictory tentative selections highlight the adjustable open decisions responsible.
In the Italy trip example, rules cap total spend (combining lodging, the winery tasting, and mode-specific pairwise intercity leg fares) at \texttt{\$1,600}, order \texttt{Rome} before \texttt{Venice}, and require both \texttt{Rental Car} and the directed \texttt{Rome $\to$ Florence} consecutive leg whenever \texttt{Winery Stop} is enabled.
Enabling \texttt{Winery Stop} (\texttt{\$140}) immediately implies \texttt{Rental Car} and the unique route \texttt{Rome $\to$ Florence $\to$ Venice} (\texttt{\$330} in driving legs), narrowing \texttt{Total Nights} from 4--8 down to 4--7 under the budget cap.

\paragraph{Progressive Convergence.}
An \mdo{} document does not require the user to settle every choice at once.
Interactive refinement progresses through three stages:
\begin{enumerate}
    \item \emph{Exploration:} The user freely toggles, slides, and reorders open decisions while observing implied choices, tightened numeric and slot bounds, and updated derived values and conditional sections. Exploration is fully reversible.
    \item \emph{Locking:} Once satisfied with a decision, the user marks it \emph{locked}. A lock guard verifies that all locked decisions remain jointly satisfiable so confirmed commitments cannot trap the document in an unrecoverable contradiction.
    \item \emph{Progressive materialization:} Resolved decisions (typically the locked set) fold directly into the Markdown text, replacing inline controls and choice references with chosen labels or numbers and unwrapping reordered prose sections in their finalized sequence. Conditional sections proven true unwrap into ordinary text, impossible sections are removed, and remaining contingent conditions simplify in place. Repeating this cycle retires open decisions step by step until a concrete, decision-free \texttt{.md} document is emitted.
\end{enumerate}

\Cref{sec:formalization} formalizes these primitives, constraints, solver operations, and convergence guarantees as a single pseudo-Boolean specification, and \Cref{sec:mdo_format} maps each component onto the concrete \mdo{} syntax and interactive interface.

\section{Formalization: Pseudo-Boolean Specification and Convergence}\label{sec:formalization}

Having introduced the decision primitives, metadata, and interactive workflow conceptually in \Cref{sec:design_space_anatomy}, this section formalizes an \mdo{} document as a single pseudo-Boolean (PB) specification evaluated by a deterministic solver.
An \mdo{} document declares a finite set of decisions $V$.
Each decision $v \in V$ has a finite discrete domain $D_v$ of $m = |D_v| \ge 2$ allowed values and a mutability status (\emph{open} or \emph{locked}); model confidence weights remain advisory preferences strictly outside the constraint specification.
A \emph{complete configuration} assigns one value $d \in D_v$ to every decision $v \in V$.
During interactive exploration, a \emph{partial assignment} $\sigma$ fixes selections $v = d$ ($d \in D_v$) on a subset of decisions while leaving the remaining decisions unassigned.

Formally, the valid design space is defined by a single \emph{pseudo-Boolean formula} $\Phi$ over $0$--$1$ variables.
Let a \emph{literal} $\ell_t$ denote either a binary variable $z \in \{0, 1\}$ or its logical negation $\bar{z} = 1 - z$.
A Boolean \emph{clause} is a disjunction ($\bigvee_{t} \ell_t$) of literals separated by logical OR, satisfied whenever at least one literal evaluates to $1$ (equivalently, $\sum_{t} \ell_t \ge 1$).
Pseudo-Boolean logic extends propositional SAT by combining clauses with integer linear inequalities over $0$--$1$ literals:
\begin{equation}\label{eq:pb_spec}
    \Phi = \bigwedge_{j} C_j,
    \quad
    \text{where each } C_j \text{ is a clause } \bigvee_{t} \ell_t
    \text{ or }
    \sum_{t} w_t \ell_t \ge c_0
    \;\; (w_t, c_0 \in \mathbb{Z}).
\end{equation}

Every relational comparison over finite-decimal linear expressions reduces directly to the canonical $\ge$ inequality in \eqref{eq:pb_spec}.
Numeric constants, grid values, numeric attributes, and constant quotients in PB constraints must be finite-decimal numbers with at most $p$ decimal places ($p \le 12$; non-terminating constant divisors such as $1/3$ fail fast during expression typing).
Moving variable terms to the left-hand side and constants to the right-hand side, then scaling by $10^p$ (where $p$ is the maximum decimal precision present) to avoid floating-point rounding drift, yields an exact integer linear expression $E = \sum_{t} w_t \ell_t$ compared against $c_0 \in \mathbb{Z}$:
\begin{itemize}
    \item \emph{Upper bounds and strict inequalities:} $E \le c_0$ negates both sides to $-E \ge -c_0$, while strict integer inequalities shift by one ($E > c_0 \iff E \ge c_0 + 1$ and $E < c_0 \iff -E \ge -c_0 + 1$).
    \item \emph{Equalities and disequalities:} An equality $E = c_0$ splits into the two-inequality conjunction $(E \ge c_0) \land (-E \ge -c_0)$; for instance, $\sum_{i=1}^{m} \ell_{v,i} = 1$ expands to $\sum_{i=1}^{m} \ell_{v,i} \ge 1$ and $\sum_{i=1}^{m} (-\ell_{v,i}) \ge -1$. A disequality $E \neq c_0$ splits into the disjunction $(E \ge c_0 + 1) \lor (-E \ge -c_0 + 1)$.
\end{itemize}
Logical combinations over literals and linear comparisons flatten into \eqref{eq:pb_spec} via standard propositional equivalences.
Top-level conjunctions ($\psi_1 \land \psi_2$) emit their conjuncts directly into $\Phi$, negation flips literals or maps $\neg(E \ge c_0)$ to its exact integer complement $-E \ge 1 - c_0$, implication $\psi_1 \implies \psi_2$ rewrites to $\neg \psi_1 \lor \psi_2$, and logical equivalence $\psi_1 \iff \psi_2$ rewrites to $(\neg \psi_1 \lor \psi_2) \land (\psi_1 \lor \neg \psi_2)$.
Whenever a linear inequality appears inside a disjunction or a Boolean condition $\psi$ appears as a $0$--$1$ term inside a linear sum, a fresh binary auxiliary variable $b \in \{0, 1\}$ ($b = 1 \iff \psi$) reifies the subexpression into canonical clauses and PB inequalities via standard Tseitin transformation~\cite{tseitin1983complexity}.
To keep arithmetic linear, multiplying two binary indicators $b_1, b_2 \in \{0, 1\}$ reduces directly to a single binary indicator $b_{12} \in \{0, 1\}$ representing their conjunction ($b_1 b_2 = 1 \iff \psi_1 \land \psi_2$).

The \emph{feasible design space} is the set of all complete configurations that satisfy $\Phi$.
Under a partial assignment $\sigma$, the current state is \emph{satisfiable} if at least one complete configuration extends $\sigma$ and satisfies $\Phi$ (written $\Phi \land \sigma$ is satisfiable), and in \emph{conflict} (unsatisfiable) otherwise.
The four subsections below encode each decision primitive into $0$--$1$ variables and PB constraints (\Cref{sec:encoding}), formalize solver diagnostics, implication, and lock guards (\Cref{sec:solving}), derive exact feasible numeric ranges, permutation slot sets, and sound derived-value enclosures (\Cref{sec:interval_bounds}), and establish guard cofactoring and progressive convergence guarantees (\Cref{sec:convergence}).

\subsection{Encoding Decision Primitives}\label{sec:encoding}

Compiling a design space into \eqref{eq:pb_spec} maps each decision primitive of \Cref{sec:decision_primitives} to $0$--$1$ variables, domain constraints, and linear value or attribute expansions (\Cref{tab:solver_encoding}):

\begin{enumerate}
    \item \textbf{1-of-$n$ categorical choices:} A categorical decision $v$ over $m \ge 2$ options $D_v = \{d_1, \dots, d_m\}$ uses $m$ one-hot indicator variables $\ell_{v,1}, \dots, \ell_{v,m} \in \{0, 1\}$ constrained by the cardinality equality $\sum_{i=1}^{m} \ell_{v,i} = 1$ (two canonical PB inequalities), where $\ell_{v,i} = 1$ selects option $d_i$. When option $d_i$ carries a finite-decimal numeric attribute $a_{v,i}$, decision $v$ contributes the linear term $\sum_{i=1}^{m} a_{v,i} \ell_{v,i}$.
    \item \textbf{Boolean toggles:} A Boolean decision $v$ over $D_v = \{\mathrm{false}, \mathrm{true}\}$ maps directly to a single binary variable $z_v \in \{0, 1\}$, with positive literal $\ell_v = z_v$ representing $\mathrm{true}$ and negated literal $\bar{\ell}_v = 1 - z_v$ representing $\mathrm{false}$. Because $z_v + \bar{z}_v = 1$ holds identically, a Boolean toggle requires one binary variable and zero domain constraints. Option-level numeric attributes $a_{v,\mathrm{true}}$ and $a_{v,\mathrm{false}}$ expand linearly as $a_{v,\mathrm{true}} z_v + a_{v,\mathrm{false}}(1 - z_v)$.
    \item \textbf{Bounded integers and bounded decimal numbers:} Numeric domains use a hybrid representation governed by a threshold $\theta_{\mathrm{oh}} = 32$. Explicit value lists $D_v = \{d_1, \dots, d_m\}$ and small grids with $m \le \theta_{\mathrm{oh}}$ (where direct per-value indicator pruning is convenient) use $m$ one-hot variables $\ell_{v,1}, \dots, \ell_{v,m} \in \{0, 1\}$ constrained by $\sum_{i=1}^{m} \ell_{v,i} = 1$ (two PB inequalities), expanding the numeric value as $x_v = \sum_{i=1}^{m} d_i \ell_{v,i}$. For larger uniform grids ($d_i = l + i \cdot \delta$ for $0 \le i < m$ with $m > \theta_{\mathrm{oh}}$), encoding the zero-based grid index in $B = \lceil \log_2 m \rceil$ binary bit variables $z_{v,0}, \dots, z_{v,B-1} \in \{0, 1\}$ reduces the variable count from $O(m)$ to $O(\log m)$, expanding
    \begin{equation}\label{eq:binary_expansion}
        x_v = l + \delta \sum_{k=0}^{B-1} 2^k z_{v,k}
    \end{equation}
    subject to the single domain bound $\sum_{k=0}^{B-1} 2^k z_{v,k} \le m - 1$ (one PB inequality, or zero when $m = 2^B$). A per-unit numeric attribute $a_v$ scales linearly as $a_v x_v$.
    \item \textbf{Permutations and element ordering:} A permutation decision $v$ over $N \ge 2$ items\footnote{In practice, \mdo{} limits $N$ to at most $10$ so that interactive solving and exact single-permutation bound queries remain instantaneous.} uses a lazy $N \times N$ position-assignment matrix. If no constraint or prose guard references $v$, the specification allocates zero variables for $v$. When referenced, $v$ introduces $N^2$ binary indicators $\ell_{v,i,p} \in \{0, 1\}$ ($1 \le i, p \le N$, where $\ell_{v,i,p} = 1$ places item $i$ at 1-based slot $p$), governed by $2N$ row and column assignment equalities ($4N$ canonical PB inequalities with $2N^2$ total literal occurrences):
    \begin{equation}\label{eq:perm_bijection}
        \sum_{p=1}^{N} \ell_{v,i,p} = 1 \quad (1 \le i \le N)
        \qquad \text{and} \qquad
        \sum_{i=1}^{N} \ell_{v,i,p} = 1 \quad (1 \le p \le N).
    \end{equation}
    Testing whether item $i$ occupies a constant slot $p$ corresponds directly to the single literal $\ell_{v,i,p}$ (or $\bar{\ell}_{v,i,p}$), whereas general linear expressions expand item $i$'s 1-based slot position as
    \begin{equation}\label{eq:perm_pos_expansion}
        p_{v,i} = \sum_{p=1}^{N} p \, \ell_{v,i,p}.
    \end{equation}
    Relative precedence (requiring item $i$ to precede item $j$ for $i \neq j$) translates to the strict linear inequality $p_{v,i} < p_{v,j}$, normalizing to $\sum_{p=1}^{N} p \, \ell_{v,j,p} - \sum_{p=1}^{N} p \, \ell_{v,i,p} \ge 1$.
    Consecutive transition indicators between distinct items $i, j$ are reified lazily over the same $N \times N$ matrix so unreferenced pairs incur zero variable overhead.
    Let $\mathcal{S} = \{1, \dots, N-1\}$ for linear orderings and $\mathcal{S} = \{1, \dots, N\}$ for cyclic orderings (defined for $N \ge 3$ so wrap-around transitions do not collapse onto a degenerate two-item loop), with $\mathrm{succ}(p) = (p \bmod N) + 1$ wrapping slot $N$ back to slot $1$ when cyclic.
    Because \eqref{eq:perm_bijection} indexes slots from $1$ to $N$ without rotational symmetry breaking, a cyclic permutation models $N!$ origin-anchored cyclic schedules starting at slot~$1$, and precedence $p_{v,i} < p_{v,j}$ compares visit order relative to slot~$1$.
    A directed transition indicator $e_{v,i,j} \in \{0, 1\}$ (true when item $j$ immediately follows item $i$) links via slot-pair Tseitin auxiliaries $t_{v,i,j,p} \iff (\ell_{v,i,p} \land \ell_{v,j,\mathrm{succ}(p)})$ for each $p \in \mathcal{S}$:
    \begin{equation}\label{eq:perm_transition_reify}
        e_{v,i,j} \iff \bigvee_{p \in \mathcal{S}} \bigl(\ell_{v,i,p} \land \ell_{v,j,\mathrm{succ}(p)}\bigr).
    \end{equation}
    An undirected adjacency indicator over the unordered pair $\{i, j\}$ links to $u_{v,\{i,j\}} \iff (e_{v,i,j} \lor e_{v,j,i})$.
    Because the time-indexed assignment equalities \eqref{eq:perm_bijection} enforce a bijection between items and slots, every satisfying assignment forms a single linear sequence or anchored cycle directly, trading $N^2$ position indicators (plus $\Theta(N)$ lazy Tseitin variables and clauses per referenced transition, up to $O(N^3)$ across all pairs) against edge-only encodings of the traveling salesperson problem that require subtour-elimination cuts.
    Finally, because all $N$ items remain present in every permutation, a per-item numeric attribute $a_{v,i}$ contributes the constant scalar $a_{v,i}$ individually and $\sum_{i=1}^{N} a_{v,i}$ in cross-decision totals.
\end{enumerate}

\begin{table}[t]
\centering
\caption{Encoding of decision primitives into $0$--$1$ variables and canonical domain PB inequalities (one-hot threshold $\theta_{\mathrm{oh}} = 32$, domain size $m = |D_v| \ge 2$, bit width $B = \lceil \log_2 m \rceil$, permutation size $N \ge 2$ with $k$ referenced transitions). Each cardinality equality ($\sum \ell = 1$) normalizes to two canonical $\ge$ inequalities; referenced transitions add $O(kN)$ lazy Tseitin clauses.}
\label{tab:solver_encoding}
\begin{tabularx}{\textwidth}{@{}l >{\raggedright\arraybackslash}X l c c@{}}
\toprule
\textbf{Primitive} & \textbf{Condition} & \textbf{Encoding} & \textbf{0--1 Vars} & \textbf{Domain PB Ineqs.} \\
\midrule
Categorical choice & Any $m \ge 2$ & One-hot ($\sum \ell = 1$) & $m$ & $2$ \\
Boolean toggle & Binary ($m = 2$) & Single literal & $1$ & $0$ \\
Integer / number & $m \le \theta_{\mathrm{oh}}$ or value list & One-hot ($\sum \ell = 1$) & $m$ & $2$ \\
Integer / number & Uniform grid ($m > \theta_{\mathrm{oh}}$) & Binary bit-vector & $B$ & $\le 1$ \\
Permutation & Unreferenced ($N \ge 2$) & Lazy preset & $0$ & $0$ \\
Permutation & Referenced ($N \ge 2$) & $N \times N$ assignment & $N^2 + O(kN)$ & $4N$ \\
\bottomrule
\end{tabularx}
\end{table}

\subsection{Pseudo-Boolean Solving and Interactive Diagnostics}\label{sec:solving}

Once a document is compiled into the canonical conjunction \eqref{eq:pb_spec}, evaluating $\Phi \land \sigma$ reduces directly to standard pseudo-Boolean satisfiability solving.
Established DPLL and conflict-driven pseudo-Boolean solvers combine clausal unit propagation and linear PB bound propagation with backtracking search over finite $0$--$1$ domains~\cite{davis1962dpll,een2006translating,sheini2006pueblo,biere2021handbook}.
Because every decision domain $D_v$ is finite, solver evaluation is sound and complete, certifying unsatisfiability or returning a concrete witness configuration whenever $\Phi \land \sigma$ is consistent.

\paragraph{Implication, Conflict Attribution, and Lock Guards.}
Under a satisfiable partial assignment $\sigma$, a candidate value $d \in D_v$ for an unassigned decision $v \in V$ (including a complete $N$-item sequence on a permutation) is semantically forced whenever every satisfying completion of $\Phi \land \sigma$ assigns $v = d$ ($\Phi \land \sigma \implies v = d$).
For inline \emph{implied} badges, \mdo{} surfaces consequences detected directly by clausal unit and linear PB bound propagation, supplemented by exact domain-collapse promotion on numeric intervals and permutation slot sets (\Cref{sec:interval_bounds}); for open categorical menus, solver candidate probing prunes infeasible options directly inside the dropdown even when auxiliary Tseitin transition variables mask top-level PB propagation.
Implied values populate a transient effective assignment without overwriting explicit user selections in $\sigma$, so clearing an upstream choice immediately retracts its implied consequences.

When $\sigma$ introduces a conflict ($\Phi \land \sigma$ is unsatisfiable), \mdo{} distinguishes direct rule violations from multi-constraint deadlocks.
Each user rule is evaluated under strong Kleene three-valued logic $K_3$~\cite{kleene1952metamathematics} over Boolean connectives while testing atomic clauses and PB inequalities modulo the primitive domain axioms $\Phi_{\mathrm{dom}}$ (marking an atom false when $\Phi_{\mathrm{dom}} \land \sigma$ admits no satisfying domain completion, and mapping literals back to their parent decisions $v \in V$ to blame participating \emph{open} decisions ahead of \emph{locked} commitments).
If no single rule is falsified modulo $\Phi_{\mathrm{dom}}$ yet the solver finds $\Phi \land \sigma$ jointly unsatisfiable, \mdo{} reports a global deadlock conservatively across all active open selections rather than extracting a minimal unsatisfiable subset via QuickXPlain~\cite{junker2004quickxplain}.
Finally, while tentative open selections may freely explore temporary conflicts, locking an assignment $v = d$ ($d \in D_v$) is guarded by verifying satisfiability of $\Phi \land \sigma_{\mathrm{locked}} \land (v = d)$, where $\sigma_{\mathrm{locked}} \subseteq \sigma$ denotes the currently locked assignments.
Locked commitments therefore remain jointly satisfiable throughout exploration.

\subsection{Feasible Numeric Ranges, Slot Sets, and Derived Values}\label{sec:interval_bounds}

When numeric decisions, constrained permutations, or quantitative attributes participate in $\Phi$, interactive exploration requires not only a binary satisfiability check, but also the surviving numeric intervals and item slot sets permitted by $\Phi \land \sigma$.

\paragraph{Exact Feasible Bounds for Numeric Decisions.}
To compute the exact feasible range $[x_v^{\min}, x_v^{\max}]$ of an open numeric decision $v$ under $\sigma$ (with $v$ left unassigned), one-hot and binary-encoded domains are queried according to their representation.
For one-hot numeric domains ($m \le \theta_{\mathrm{oh}}$ or explicit value lists), each candidate surviving initial propagation is probed directly with the solver.
For binary-encoded uniform grids, enumerating every value is prohibitive.
Starting from the propagated index bracket of span $n$, the solver tests the lower endpoint and, if unsatisfiable, runs a witness-guided binary search that adds temporary PB upper-bound cuts on the bit index.
Whenever a probe succeeds with a witness at index $i$ below the midpoint, the upper bracket shrinks directly to $i - 1$, accelerating convergence; a symmetric search locates the exact maximum index in at most $2\lceil \log_2 n \rceil + 2$ solver queries total.
Whenever $x_v^{\min} = x_v^{\max}$ on an open numeric decision under a satisfiable state, that unique value is promoted as an implied selection.

\paragraph{Exact Feasible Slot Sets for Permutations.}
For an open referenced permutation decision $v$ over $N$ items, \mdo{} computes each item's exact viable slot set $P_{v,i} \subseteq \{1, \dots, N\}$ and slot bounds $[p_{v,i}^{\min}, p_{v,i}^{\max}]$ under $\sigma$ (with $v$ left unassigned).
The solver first tests advisory preference orderings in descending weight order (falling back to the declared item order or a base solver probe) to obtain an initial satisfying witness and record its $N$ item--slot pairs as confirmed.
It then probes only the remaining unconfirmed $(i, p)$ pairs that survived propagation, prioritizing unconfirmed slots during branching so each satisfying witness certifies up to $N$ item--slot pairs simultaneously.
Items with $|P_{v,i}| = 1$ are pinned to their unique forced slot, and if all $N$ items are pinned under a satisfiable state, the resulting ordering is promoted as an implied selection.

\paragraph{Derived Value Enclosures.}
Derived value expressions (\Cref{sec:conditional_primitives}) extend linear arithmetic over decisions, attributes, and transition indicators by permitting non-linear division by open expressions (such as dividing total trip cost by the number of nights).
Rather than solving global non-linear optimization problems on every keystroke, \mdo{} computes sound $[\min, \max]$ outer enclosures that narrow with $\sigma$ and collapse to exact scalars once participating decisions resolve.
For linear expressions without a variable divisor, fixed selections are substituted into Boolean-indicator products first, after which single-decision terms are grouped by decision and summed across their exact per-decision bounds (tightened globally against $\Phi \land \sigma$ via witness-guided PB binary search whenever multi-decision indicator products couple terms, while uncoupled multi-decision sums form a fast marginal outer enclosure).
When an open permutation $v$ contributes weighted position or consecutive-transition terms, summing rows or transitions independently would ignore the bijection \eqref{eq:perm_bijection}.
Instead, Held--Karp dynamic programming computes exact single-permutation $[\min, \max]$ bounds before PB binary-search tightening.
This pass runs in $O(N^2 2^N)$ time on linear orderings (or cyclic tours with a single fixed anchor) and $O(N^3 2^N)$ time when sweeping up to $N$ viable slot-$1$ anchors under slot-dependent weights or pins.
When a variable divisor is present, \mdo{} applies recursive interval arithmetic~\cite{moore2009interval}.
To mitigate the interval dependency problem when an open decision enters both numerator and denominator or when a denominator straddles zero, expressions with up to $K_{\max} = 4096$ marginal domain combinations enumerate surviving per-decision tuples (verifying with the solver that zero-denominator tuples are unreachable before enclosing the non-zero values).
Beyond $K_{\max}$, sound interval enclosures apply whenever zero is excluded from the denominator, failing fast otherwise to prevent division by zero; any interval narrower than $10^{-10}$ resolves to a single scalar.

\subsection{Cofactoring and Progressive Convergence}\label{sec:convergence}

An \mdo{} document pairs its constraint specification $\Phi$ with inline decision controls, choice references, reorderable item sections, derived value expressions, and conditional prose sections guarded by Boolean or PB formulas $g$.
Converging from an open design space to a concrete document partially evaluates these prose guards and retires settled decisions step by step.

\paragraph{Three-Valued Guard Classification and Branch Exclusivity.}
Under a satisfiable partial assignment $\sigma$, two solver refutation queries classify each prose guard $g$: \emph{always true} if $\Phi \land \sigma \land \neg g$ is unsatisfiable, \emph{always false} if $\Phi \land \sigma \land g$ is unsatisfiable, and \emph{contingent} otherwise.
If $\sigma$ itself is in conflict, classification falls back to syntactic $K_3$ evaluation so a temporary contradiction does not vacuously render every guard both true and false.
For any contiguous sequence of conditional prose sections under a satisfiable state, pairwise satisfiability checks ($\Phi \land \sigma \land g_a \land g_b$) determine whether the branches are mutually exclusive, and one joint refutation check ($\Phi \land \sigma \land \bigwedge_r \neg g_r$) distinguishes an exhaustive $1$-of-$k$ partition from a partial $0$--$1$-of-$k$ group.

\paragraph{Guard Cofactoring.}
When a resolved subset of decisions $M \subseteq V$ is materialized, each remaining contingent guard $g$ is simplified via \emph{cofactoring} ($g \mapsto g|_{\sigma_M}$).
Cofactoring substitutes the resolved values in $\sigma_M$ for option predicates, numeric scalars, and 1-based item positions (evaluating resolved precedence and consecutive-transition predicates while leaving unmaterialized decisions intact), folds Boolean identities and constant PB inequalities, and re-checks satisfiability against the residual specification.
Guards that collapse to always-true or always-false resolve immediately, while surviving contingent guards retain only their unresolved dependencies.

\begin{figure}[t]
\centering
\begin{tikzpicture}[
    font=\normalsize,
    >=Stealth,
    extDocNode/.style={
        rectangle,
        draw=black,
        line width=0.8pt,
        fill=white,
        align=center,
        text width=2.32cm,
        minimum height=1.32cm,
        inner sep=4pt
    },
    extCompNode/.style={
        rectangle,
        rounded corners=6pt,
        draw=black,
        line width=0.8pt,
        fill=white,
        align=center,
        text width=2.32cm,
        minimum height=1.32cm,
        inner sep=4pt
    },
    docNode/.style={
        rectangle,
        draw=black,
        line width=0.8pt,
        fill=white,
        align=center,
        text width=2.72cm,
        minimum height=1.32cm,
        inner sep=4pt
    },
    solverNode/.style={
        rectangle,
        rounded corners=6pt,
        draw=black,
        line width=0.8pt,
        fill=white,
        align=center,
        text width=2.72cm,
        minimum height=1.32cm,
        inner sep=4pt
    },
    gateNode/.style={
        rectangle,
        dashed,
        draw=black,
        line width=0.8pt,
        fill=black!5,
        align=center,
        text width=3.80cm,
        minimum height=1.18cm,
        inner sep=5pt
    },
    flowEdge/.style={
        ->,
        draw=black,
        line width=0.75pt
    },
    edgeLabel/.style={
        font=\footnotesize,
        align=center,
        fill=white,
        inner sep=1.5pt
    }
]

\matrix (flow) [
    matrix of nodes,
    nodes={anchor=center},
    row sep=1.20cm,
    nodes in empty cells
] {
    |[extCompNode]| {\textbf{LLM +}\\[-2pt]\textbf{Validator}\\[-1.5pt]{\footnotesize Runs once}} &[1.26cm]
    |[docNode]| {\textbf{Prose \& $\Phi$}\\[-2pt]{\footnotesize Decisions, guards $g$}} &[1.16cm]
    |[solverNode]| {\textbf{Cofactoring}\\[-2pt]{\footnotesize Simplify $g$, retire vars}} &[1.26cm]
    |[extDocNode]| {\textbf{Plain \texttt{.md}}\\[-2pt]{\footnotesize Verified solution}} \\
    &
    |[docNode]| {\textbf{Partial State $\sigma$}\\[-2pt]{\footnotesize Open \& locked}} &
    |[solverNode]| {\textbf{PB Solver}\\[-2pt]{\footnotesize Prop., bounds, $K_3$}} &
    \\
};

\begin{scope}[on background layer]
    \node[
        draw=black!60,
        densely dotted,
        rounded corners=8pt,
        fill=black!3,
        inner sep=9pt,
        fit=(flow-1-2)(flow-2-3),
        label={[font=\footnotesize\bfseries, above=2pt]north:\texttt{.mdo} Design Space Exploration}
    ] (mdoSpace) {};
\end{scope}

\node[gateNode, below=1.02cm of mdoSpace] (user) {\textbf{User}\\[-2pt]{\footnotesize Explores, locks \& materializes}};

\draw[flowEdge] (flow-1-1) -- node[edgeLabel, above=2pt] {creates\\[-2pt]once} (flow-1-2);

\draw[flowEdge] (flow-1-2) -- node[edgeLabel] {domains} (flow-2-2);
\draw[flowEdge] (flow-2-2) -- node[edgeLabel, above=2pt] {$\Phi \land \sigma$} (flow-2-3);
\draw[flowEdge] (flow-2-3) -- node[edgeLabel] {materialize} (flow-1-3);
\draw[flowEdge] (flow-1-3) -- node[edgeLabel, above=2pt] {open\\[-2pt]remain} (flow-1-2);

\draw[flowEdge] (user) -- node[edgeLabel, left=3pt] {select / lock} (flow-2-2);
\draw[flowEdge] (flow-2-3) -- node[edgeLabel, right=3pt] {implied \& bounds} (user);

\draw[flowEdge] (flow-1-3) -- node[edgeLabel, above=2pt] {resolved} (flow-1-4);

\end{tikzpicture}
\caption{Formal exploration and progressive convergence architecture, expanding the \texttt{.mdo} design-space stage of \Cref{fig:overview_lifecycle}b. Within the \texttt{.mdo} design space, user selections update the partial state $\sigma$ against $\Phi$, while the PB solver returns implied choices, feasible bounds, conflict blame, and lock-guard checks. Materializing settled decisions cofactors remaining guards $g$ and retires resolved variables until all decisions resolve into a plain \texttt{.md} document.}
\label{fig:convergence_model}
\end{figure}
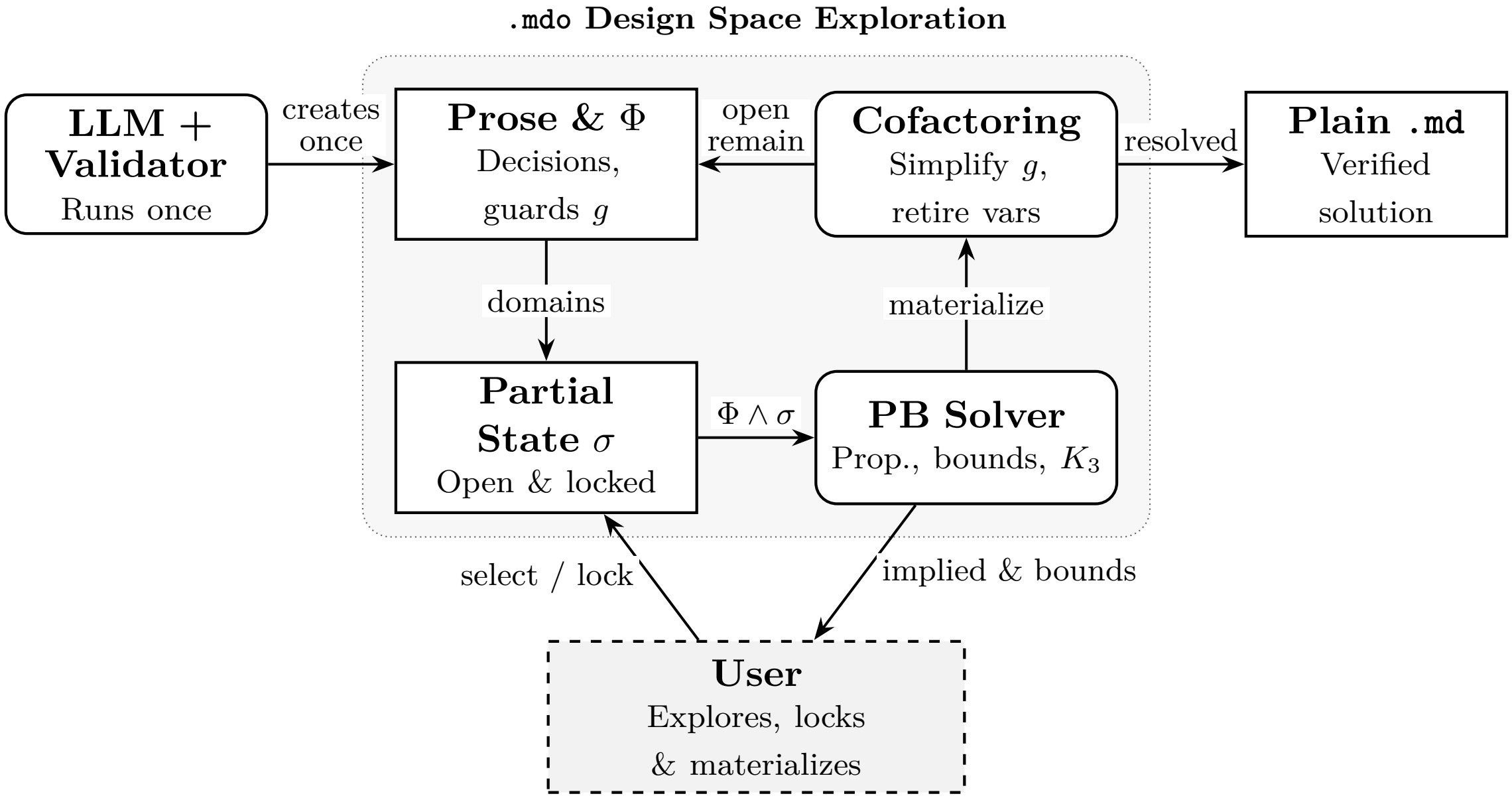

\paragraph{Progressive Materialization and Convergence Properties.}
Expanding the high-level exploration loop of \Cref{fig:overview_lifecycle}b, \Cref{fig:convergence_model} shows how an interactive session advances from the initial validated \texttt{.mdo} design space to a finalized \texttt{.md} document through three operations:
\begin{itemize}
    \item \emph{Exploration:} Assigning, reordering, or clearing an open decision in $\sigma$. Exploration is reversible and leaves the document specification $\Phi$ unchanged while recomputing implied choices, $K_3$ conflicts, feasible numeric bounds, and viable permutation slots.
    \item \emph{Locking:} Promoting a selected assignment $v = d$ into $\sigma_{\mathrm{locked}}$, admitted only when $\Phi \land \sigma_{\mathrm{locked}} \land (v = d)$ is satisfiable.
    \item \emph{Progressive materialization:} Given a resolved subset of decisions $M \subseteq V$ (by default the locked decisions) under a satisfiable state $\Phi \land \sigma$, materialization substitutes each $v \in M$ with its concrete text or finalized section order, resolves derived values whose inputs lie in $M$, unwraps always-true conditional prose, prunes always-false prose, rewrites contingent guards via cofactoring, persists newly implied values on open decisions, and retires $M$ together with constraints referencing $M$.
\end{itemize}

Retiring constraints that reference partially materialized variables reflects an explicit readability trade-off: persisting newly implied selections preserves direct consequences without synthesizing opaque residual PB inequalities inside the document source.
Because derived value expressions splice to scalars only once all of their inputs belong to $M$ (rather than cofactoring inline formulas) and propagation-level implication does not project multi-variable PB constraints onto remaining open choices, partial materialization of a proper subset $M \subsetneq V$ requires $M$ to include either all or none of the decisions referenced by each derived value expression and keeps decisions coupled with open peers in multi-variable constraints locked until those peers enter $M$.
Once $M = V$, all decisions and conditional guards resolve, variability metadata is stripped, and \mdo{} emits a plain, decision-free \texttt{.md} document.

Three properties follow directly from this model.
First, extending $\sigma$ monotonically narrows the set of satisfying completions of $\Phi \land \sigma$, so implied choices, feasible bounds, and resolved guards remain stable while $\Phi \land \sigma$ stays satisfiable.
Second, because every lock transition checks satisfiability of the extended locked prefix against $\Phi$, locking can never trap the user in an unsatisfiable state.
Third, because every non-empty admissible materialization step strictly decreases $|V|$, progressive refinement terminates in at most $|V|$ steps at a concrete \texttt{.md} document realizing a verified solution of $\Phi$ whenever coupled constraints and derived expressions are retired only after their participating decisions resolve.
\Cref{sec:mdo_format} maps each element of this formal model onto the concrete \mdo{} document syntax, source-offset splicing pipeline, interactive interface, and LLM validation loop.

\section{The \mdo{} Format and Interactive Exploration}\label{sec:mdo_format}

An \mdo{} document realizes the formal pseudo-Boolean model of \Cref{sec:formalization} inside a single, version-controlled text file while serving directly as an interactive exploration interface.
Rather than splitting variability declarations, prose templates, and configurator state across separate files, \mdo{} pairs a strict YAML frontmatter envelope with lightweight JSX-style inline and block tags~\cite{otander2018mdx} inside GitHub-Flavored Markdown.
Source documents use the \texttt{.mdo} extension by default, or the compound \texttt{.opt.md} alias for zero-configuration rendering on platforms such as GitHub, GitLab, and Obsidian that preview only \texttt{.md} files.
Plain \texttt{.md} is reserved exclusively for compiled output and is rejected as an \mdo{} input so finalized documents cannot be mistaken for open design spaces.

Across all interactive hosts, an \mdo{} document renders inside a unified three-tab workspace shell (\Cref{fig:ui_materialization}).
\emph{Preview} renders the live Markdown prose with embedded decision controls, solver feedback, derived badges, and conditional branch switchers.
The \emph{\texttt{.md}} tab previews the compiled plain-Markdown document, and \emph{\texttt{.mdo}} (or \emph{\texttt{.opt.md}}) exposes a synchronized raw-source editor with live validation.
End users explore options, inspect trade-off cards, and diagnose rule conflicts inside \emph{Preview} without reading raw formulas, whereas the \emph{\texttt{.mdo}} source tab targets LLM authoring, developer inspection, and version-control review.
A compact header bar tracks convergence through a locked-decision counter, a reactive-bounds highlight switch, and a review-comments drawer.
As summarized in \Cref{tab:format_formalization_map}, the subsections below pair each syntactic layer of \mdo{} with its interactive UI representation and its formal counterpart in \Cref{sec:formalization}: decision schemas and inline controls (\Cref{sec:format_decisions}), constraint syntax and live solver diagnostics (\Cref{sec:format_constraints}), derived values and conditional prose (\Cref{sec:format_values}), review comments, source-offset materialization, and hosting (\Cref{sec:format_materialization}), and closed-loop LLM authoring (\Cref{sec:llm_authoring}).

\begin{table}[t]
\centering
\caption{Correspondence between \mdo{} format layers, interactive exploration widgets, and the formal specification, encoding, solver, bounds, and convergence semantics of \Cref{sec:formalization}.}
\label{tab:format_formalization_map}
\small
\begin{tabularx}{\textwidth}{@{}>{\raggedright\arraybackslash}p{0.27\textwidth} >{\raggedright\arraybackslash}X >{\raggedright\arraybackslash}p{0.27\textwidth}@{}}
\toprule
\textbf{\mdo{} Layer} & \textbf{Syntax \& Interactive Representation} & \textbf{Formal Counterpart} \\
\midrule
Decisions \& inline controls (\Cref{sec:format_decisions}) & YAML \texttt{decisions}, \texttt{<Decision />}, \texttt{<Choice />}, \texttt{<Permutation>} / \texttt{<Item>}; dropdown pills, hover cards, toggles, sliders, reorder controls & Primitive encoding, $\sigma$, exact bounds \& slots (\Cref{sec:encoding,sec:interval_bounds}) \\
\addlinespace[3pt]
Constraints \& solver feedback (\Cref{sec:format_constraints}) & YAML \texttt{constraints}, \texttt{<Constraint />}; implied badges, pruned options, $K_3$ blame, lock guards & PB specification $\Phi$, propagation \& $K_3$ diagnostics (\Cref{sec:formalization,sec:solving}) \\
\addlinespace[3pt]
Derived values \& conditional prose (\Cref{sec:format_values}) & \texttt{<Value>}, \texttt{<When>}; live $[\min, \max]$ range chips, $1$-of-$k$ and $0$--$1$-of-$k$ branch switchers & Outer interval enclosures \& three-valued guard classification (\Cref{sec:interval_bounds,sec:convergence}) \\
\addlinespace[3pt]
Comments, materialization \& hosts (\Cref{sec:format_materialization}) & \texttt{comments}, positional syntax-tree analysis, descending offset splicing to \texttt{.md}; HTML, IDE, sidecar hosts & Guard cofactoring \& progressive convergence (\Cref{sec:convergence}) \\
\addlinespace[3pt]
LLM validator loop (\Cref{sec:llm_authoring}) & Compact authoring guide, six-tier fail-fast local validator diagnostics & Schema, DPLL+PB \& lock-guard verification (\Cref{sec:solving}) \\
\bottomrule
\end{tabularx}
\end{table}

\subsection{Decisions and Inline Controls}\label{sec:format_decisions}

Realizing the primitive domains and partial assignment $\sigma$ encoded in \Cref{sec:encoding} (and introduced in \Cref{sec:decision_primitives}), every \mdo{} document begins at line~1, column~1 with a YAML frontmatter block fenced by \texttt{---}.
To support surgical persistence without disturbing existing formatting, \mdo{} parses this block with a dedicated offset-tracking parser rather than a generic YAML serializer.
The parser enforces strict structural invariants: indentation must use multiples of two spaces (tabs are rejected), keys cannot be left dangling without an explicit scalar or collection (\texttt{""}, \texttt{[]}, or \texttt{\{\}}), and unquoted strings containing \texttt{": "} or \texttt{\#} fail fast.
Every decision ID, option ID, permutation item ID, and attribute key must match \texttt{\textasciicircum[a-z][a-z0-9\_]*\$}.
Forbidding hyphens in identifiers is a deliberate grammar choice that keeps bare variable names unambiguous from subtraction inside pseudo-Boolean expressions.
Alongside the required \texttt{title} and \texttt{decisions} mapping (plus optional \texttt{version}, \texttt{values}, \texttt{constraints}, and \texttt{comments}), the parser records exact character-offset spans for every decision block and its \texttt{status}, \texttt{selected}, and \texttt{rationale} fields.
When present, \texttt{values} declares an acyclic directed graph of named expression macros (disjoint from decision IDs and reserved keywords) reusable across \texttt{constraints}, \texttt{<Constraint />}, \texttt{<When>}, and \texttt{<Value>}, subject to linearity whenever expanded inside a constraint or guard.

Each entry under \texttt{decisions} declares a human-readable \texttt{label}, a lifecycle \texttt{status} (\texttt{open} or \texttt{locked}), its explicit \texttt{selected} value in $\sigma$ (which must be non-\texttt{null} whenever \texttt{status: locked}), an optional \texttt{rationale}, and one of the four primitive schemas shown in \Cref{lst:mdo_decisions}:
\begin{itemize}
    \item \emph{Categorical choices (\texttt{type: select}, default):} Require an \texttt{options} mapping with at least two entries. Each option defines a \texttt{label} and optional \texttt{summary}, non-empty string lists (\texttt{details}, \texttt{pros}, \texttt{cons}), scalar \texttt{attributes} (finite numbers, non-empty strings, or Booleans), and optional non-negative \texttt{confidence} weights normalized to $0$--$100\%$.
    \item \emph{Boolean toggles (\texttt{type: boolean}):} Range over \texttt{true} and \texttt{false} (or \texttt{null} while undecided), reusing the parent decision's \texttt{label} while permitting optional \texttt{options.true} and \texttt{options.false} metadata overrides and \texttt{confidence} weights.
    \item \emph{Bounded integers and numbers (\texttt{type: integer} or \texttt{number}, inferred when numeric bounds are given without \texttt{options}):} Declare either a uniform arithmetic grid via \texttt{min}, \texttt{max} ($\text{\texttt{max}} > \text{\texttt{min}}$), and optional positive \texttt{step} dividing $\text{\texttt{max}} - \text{\texttt{min}}$ evenly, or an explicit \texttt{values} array of at least two distinct numbers, with optional per-unit \texttt{attributes} and optional \texttt{confidence} weights over candidate values.
    \item \emph{Permutations (\texttt{type: permutation}, inferred when \texttt{items} is given):} Declare $2 \le N \le 10$ items either as an item-metadata map (supporting per-item \texttt{label}, \texttt{pinned} slot anchors, \texttt{summary}, \texttt{details}, \texttt{pros}, \texttt{cons}, and \texttt{attributes}, while reserving \texttt{pos} for 1-based slot indices) or as a compact item-ID list. An optional Boolean \texttt{cyclic} flag defaults to \texttt{false} for linear paths ($1 \to N$); setting \texttt{cyclic: true} (for $N \ge 3$) models origin-anchored cyclic tours ($1 \to \dots \to N \to 1$), surfacing a \texttt{Cyclic} badge in the header and closing loop notation (\texttt{A $\to$ B $\to$ C $\to$ A}) in \texttt{<Choice />}. Permutations render in \emph{Mode~A} via \texttt{<Decision />} or in \emph{Mode~B} via body \texttt{<Permutation>} sections, storing \texttt{null} or an exact $N$-item ID array in \texttt{selected} alongside optional \texttt{order}/\texttt{weight} \texttt{confidence} presets.
\end{itemize}

\begin{lstlisting}[caption={Excerpt of an \mdo{} document declaring categorical, Boolean, numeric, and Mode~B permutation decisions and frontmatter constraints (including \texttt{next}, \texttt{adjacent}, and Boolean-indicator products) alongside inline body controls.},label={lst:mdo_decisions}]
---
title: "3-City Italy Trip Planner"
decisions:
  transport:
    label: "Transport Mode"
    status: open
    selected: null
    confidence: { train: 70, rental_car: 30 }
    rationale: "Rail links city centers without ZTL camera fines."
    options:
      train:
        label: "High-Speed Rail"
        summary: "Express trains between central stations."
        pros: ["Central station arrivals without garage overhead"]
        cons: ["Fixed timetables limit rural countryside detours"]
      rental_car:
        label: "Rental Car"
        summary: "Compact automatic rental car for intercity legs."
        pros: ["Direct access to Tuscan hill towns and vineyards"]
        cons: ["Historic-center ZTL camera zones and garage fees"]
  winery_stop:
    label: "Winery Stop"
    type: boolean
    status: open
    selected: null
    options:
      true:
        attributes: { cost_usd: 140 }
      false:
        attributes: { cost_usd: 0 }
  nights:
    label: "Total Nights"
    type: integer
    status: open
    selected: null
    min: 4
    max: 10
    step: 1
    attributes: { cost_usd: 160 }
  city_order:
    label: "City Route"
    type: permutation
    status: open
    selected: null
    items:
      rome: { label: "Rome" }
      florence: { label: "Florence" }
      venice: { label: "Venice" }
    confidence:
      - order: [rome, florence, venice]
        weight: 70
      - order: [rome, venice, florence]
        weight: 20
      - order: [florence, rome, venice]
        weight: 10
values:
  travel_cost: "80 * (city_order.rome adjacent city_order.florence)
     + 90 * (city_order.florence adjacent city_order.venice)
     + 160 * (city_order.rome adjacent city_order.venice)
     + 80 * (transport == rental_car) * (city_order.rome adjacent city_order.florence)
     + 80 * (transport == rental_car) * (city_order.florence adjacent city_order.venice)
     + 140 * (transport == rental_car) * (city_order.rome adjacent city_order.venice)"
  total_cost: "sum(cost_usd) + travel_cost"
constraints:
  - "winery_stop => transport == rental_car"
  - "winery_stop => city_order.rome next city_order.florence"
  - "total_cost <= 1600"
---
This itinerary covers <Choice id="city_order" /> over
<Decision id="nights" /> nights, traveling between cities by
<Decision id="transport" />
(winery stop: <Decision id="winery_stop" />).

Confirm <Choice id="transport" /> reservations for each intercity leg.

<Permutation id="city_order">
<Item id="rome">
### Rome
Tour the Colosseum, Roman Forum, and Trastevere before heading north.
</Item>
<Item id="florence">
### Florence
Explore the Uffizi Gallery, Duomo dome climb, and Oltrarno workshops.

<When expr="winery_stop">
- **Chianti detour:** Stop in Greve in Chianti for a cellar tasting.

</When>
</Item>
<Item id="venice">
### Venice
Ride Vaporetto Line 1 to St. Mark's Basilica and the Rialto market.
</Item>
</Permutation>
\end{lstlisting}

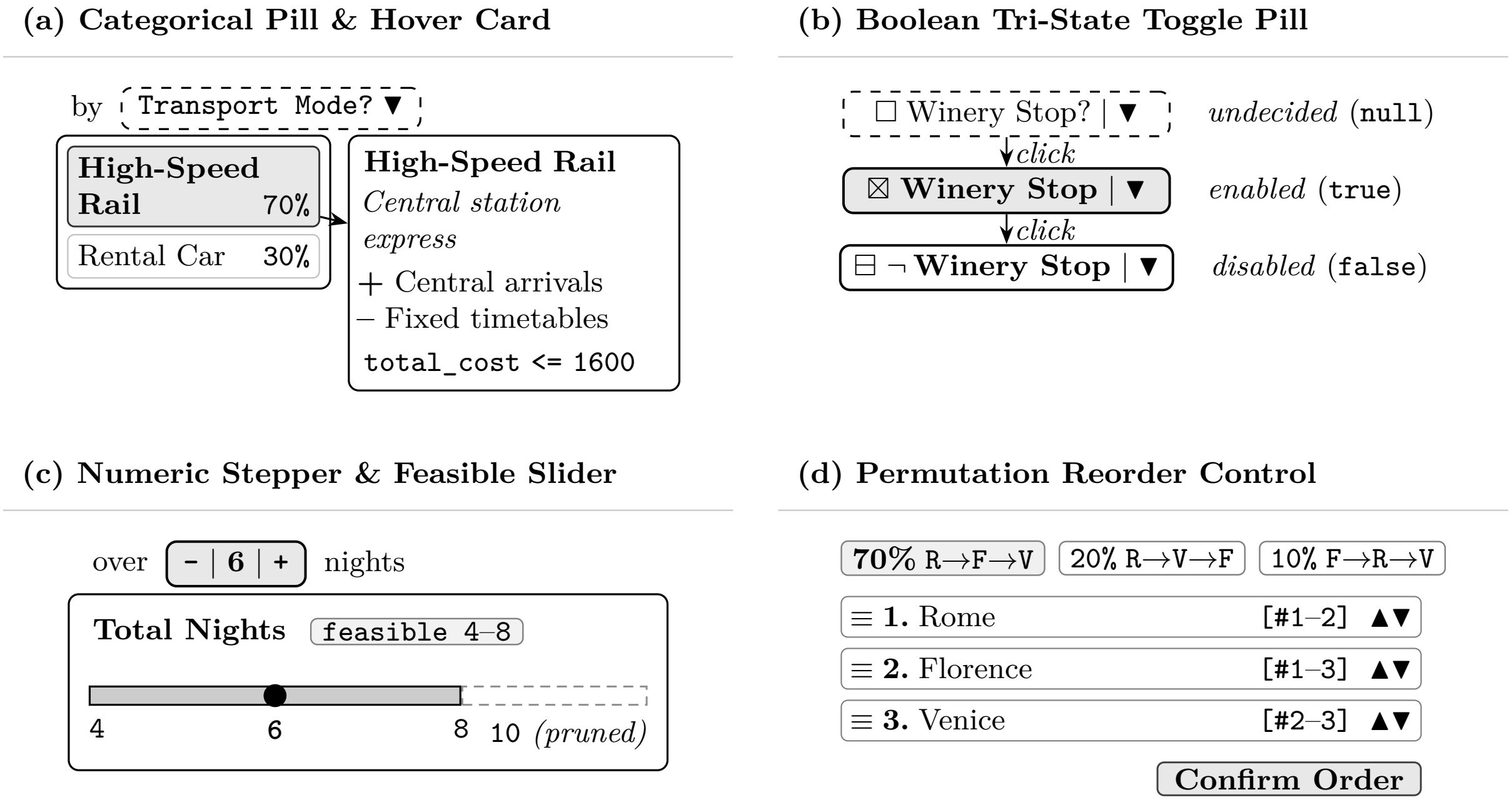
\begin{figure}[t]
\centering
\tcbset{
    mdoPanel/.style={
        enhanced,
        frame hidden,
        colback=white,
        colframe=white,
        boxrule=0pt,
        left=4pt,
        right=4pt,
        top=6pt,
        bottom=5pt,
        toptitle=2pt,
        bottomtitle=3pt,
        colbacktitle=white,
        coltitle=black,
        fonttitle=\footnotesize\bfseries,
        titlerule=0.4pt,
        titlerule style={black!22},
        width=0.485\textwidth,
        nobeforeafter
    }
}

\begin{tcolorbox}[mdoPanel, equal height group=decRowOne, title={(a) Categorical Pill \& Hover Card}]
\centering
\begin{tikzpicture}[
    font=\footnotesize,
    >=Stealth,
    pill/.style={rectangle, rounded corners=3pt, draw=black, dashed, line width=0.6pt, fill=white, inner xsep=5pt, inner ysep=2.5pt},
    rowSel/.style={rectangle, rounded corners=2pt, draw=black!80, fill=black!9, line width=0.55pt, align=left, text width=2.45cm, inner sep=3pt},
    rowIdle/.style={rectangle, rounded corners=2pt, draw=black!25, fill=white, line width=0.4pt, align=left, text width=2.45cm, inner sep=3pt},
    card/.style={rectangle, rounded corners=3pt, draw=black, line width=0.6pt, fill=white, inner sep=4.5pt, align=left}
]
    \node[inner sep=1pt] (prose) {by};
    \node[pill, right=4pt of prose] (pill) {\texttt{Transport Mode?}\;$\blacktriangledown$};

    \node[rowSel, below=6pt of prose.south west, anchor=north west] (r1) {\textbf{High-Speed Rail}\hfill\texttt{70\%}};
    \node[rowIdle, below=2pt of r1] (r2) {Rental Car\hfill\texttt{30\%}};
    \begin{scope}[on background layer]
        \node[card, fit=(r1)(r2), inner sep=3pt] (menu) {};
    \end{scope}

    \node[card, right=5pt of menu.north east, anchor=north west, text width=3.18cm] (hover) {%
        \raggedright
        \textbf{High-Speed Rail}\\[1pt]
        \emph{Central station express}\\[2pt]
        \textbf{+} Central arrivals\\
        \textbf{--} Fixed timetables\\[2pt]
        \mbox{\texttt{total\_cost <= 1600}}%
    };

    \draw[->, line width=0.6pt] (r1) -- (hover);
\end{tikzpicture}
\end{tcolorbox}%
\hfill
\begin{tcolorbox}[mdoPanel, equal height group=decRowOne, title={(b) Boolean Tri-State Toggle Pill}]
\centering
\begin{tikzpicture}[
    font=\footnotesize,
    >=Stealth,
    pillOpen/.style={rectangle, rounded corners=3pt, draw=black, dashed, line width=0.6pt, fill=white, minimum width=3.45cm, inner xsep=4pt, inner ysep=2.2pt},
    pillSet/.style={rectangle, rounded corners=3pt, draw=black, line width=0.75pt, fill=black!9, font=\footnotesize\bfseries, minimum width=3.45cm, inner xsep=4pt, inner ysep=2.2pt}
]
    \node[pillOpen] (s1) {$\square$\;Winery Stop?\;$\vert\;\blacktriangledown$};
    \node[pillSet, below=9pt of s1] (s2) {$\boxtimes$\;Winery Stop\;$\vert\;\blacktriangledown$};
    \node[pillSet, fill=white, below=9pt of s2] (s3) {$\boxminus$\;$\neg$\,Winery Stop\;$\vert\;\blacktriangledown$};

    \node[right=7pt of s1, anchor=west] {\emph{undecided} (\texttt{null})};
    \node[right=7pt of s2, anchor=west] {\emph{enabled} (\texttt{true})};
    \node[right=7pt of s3, anchor=west] {\emph{disabled} (\texttt{false})};

    \draw[->, line width=0.55pt] (s1) -- node[right, inner sep=2pt] {\emph{click}} (s2);
    \draw[->, line width=0.55pt] (s2) -- node[right, inner sep=2pt] {\emph{click}} (s3);
\end{tikzpicture}
\end{tcolorbox}

\vspace{7pt}

\begin{tcolorbox}[mdoPanel, equal height group=decRowTwo, title={(c) Numeric Stepper \& Feasible Slider}]
\centering
\begin{tikzpicture}[
    font=\footnotesize,
    pillSet/.style={rectangle, rounded corners=3pt, draw=black, line width=0.75pt, fill=black!9, font=\footnotesize\bfseries, inner xsep=5pt, inner ysep=2.2pt},
    badge/.style={rectangle, rounded corners=2pt, draw=black!50, line width=0.45pt, fill=black!5, inner xsep=3.5pt, inner ysep=1.2pt},
    card/.style={rectangle, rounded corners=3pt, draw=black, line width=0.6pt, fill=white, inner sep=6pt}
]
    \node[inner sep=1pt] (p1) {over};
    \node[pillSet, right=4pt of p1] (step) {\texttt{-}\;$\vert$\;\textbf{6}\;$\vert$\;\texttt{+}};
    \node[right=4pt of step, inner sep=1pt] (p2) {nights};

    \node[font=\footnotesize\bfseries, below=12pt of p1.south west, anchor=north west, inner sep=1pt] (hdr) {Total Nights};
    \node[badge, right=6pt of hdr] (feas) {\texttt{feasible 4}{\normalfont--}\texttt{8}};

    \node[
        rectangle, draw=black, fill=black!20, line width=0.6pt,
        minimum width=1.95cm, minimum height=5.5pt, inner sep=0pt,
        below=11pt of hdr.south west, anchor=north west
    ] (trkLo) {};
    \node[
        rectangle, draw=black, fill=black!20, line width=0.6pt,
        minimum width=1.95cm, minimum height=5.5pt, inner sep=0pt,
        right=0pt of trkLo
    ] (trkHi) {};
    \node[
        rectangle, draw=black!45, densely dashed, fill=white, line width=0.55pt,
        minimum width=1.95cm, minimum height=5.5pt, inner sep=0pt,
        right=0pt of trkHi
    ] (trkNo) {};

    \node[circle, draw=black, fill=black, minimum size=6.5pt, inner sep=0pt, right=0pt of trkLo.east, anchor=center] (thumb) {};

    \node[below=4pt of trkLo.south west, anchor=north west, inner sep=0pt] (t4) {\texttt{4}};
    \node[font=\footnotesize\bfseries, below=4pt of thumb, inner sep=0pt] (t6) {\texttt{6}};
    \node[below=4pt of trkHi.south east, anchor=north, inner sep=0pt] (t8) {\texttt{8}};
    \node[below=4pt of trkNo.south east, anchor=north east, inner sep=0pt] (t10) {\texttt{10} \emph{(pruned)}};

    \begin{scope}[on background layer]
        \node[card, fit=(hdr)(feas)(trkLo)(trkNo)(t4)(t10), inner sep=6pt] {};
    \end{scope}
\end{tikzpicture}
\end{tcolorbox}%
\hfill
\begin{tcolorbox}[mdoPanel, equal height group=decRowTwo, title={(d) Permutation Reorder Control}]
\centering
\begin{tikzpicture}[
    font=\footnotesize,
    badge/.style={rectangle, rounded corners=2pt, draw=black!50, line width=0.45pt, fill=black!6, inner xsep=3.2pt, inner ysep=1.5pt},
    row/.style={rectangle, rounded corners=2pt, draw=black!50, fill=white, align=left, text width=6.1cm, inner sep=2.6pt},
    btn/.style={rectangle, rounded corners=2pt, draw=black!75, line width=0.55pt, fill=black!9, inner xsep=5pt, inner ysep=1.8pt}
]
    \node[badge] (pre1) {\textbf{70\%}\;\texttt{R}$\to$\texttt{F}$\to$\texttt{V}};
    \node[badge, fill=white, right=4pt of pre1] (pre2) {\texttt{20\%}\;\texttt{R}$\to$\texttt{V}$\to$\texttt{F}};
    \node[badge, fill=white, right=4pt of pre2] (pre3) {\texttt{10\%}\;\texttt{F}$\to$\texttt{R}$\to$\texttt{V}};

    \node[row, below=6pt of pre1.south west, anchor=north west, text width=5.95cm] (r1) {$\equiv$\;\textbf{1.}\;Rome\hfill\texttt{[\#1}{\normalfont--}\texttt{2]}\;\;$\blacktriangle\blacktriangledown$};
    \node[row, below=3pt of r1, text width=5.95cm] (r2) {$\equiv$\;\textbf{2.}\;Florence\hfill\texttt{[\#1}{\normalfont--}\texttt{3]}\;\;$\blacktriangle\blacktriangledown$};
    \node[row, below=3pt of r2, text width=5.95cm] (r3) {$\equiv$\;\textbf{3.}\;Venice\hfill\texttt{[\#2}{\normalfont--}\texttt{3]}\;\;$\blacktriangle\blacktriangledown$};

    \node[btn, below=6pt of r3.south east, anchor=north east] {\textbf{Confirm Order}};
\end{tikzpicture}
\end{tcolorbox}

\caption{Interactive inline controls rendered in \emph{Preview} for the four \mdo{} decision primitive families (\Cref{sec:format_decisions}), illustrated on the \emph{3-City Italy Trip Planner} example (\Cref{lst:mdo_decisions}).}
\label{fig:ui_decisions}
\end{figure}

In the Markdown body, self-closing \texttt{<Decision id="..." />} tags (requiring double-quoted JSX attributes) bind each declaration to an inline interactive control in \emph{Preview} (\Cref{fig:ui_decisions}).
Read-only \texttt{<Choice id="..." />} badges mirror the resolved label, scalar, or arrow-delimited sequence (\texttt{A $\to$ B $\to$ C}) elsewhere in the text and open the bound control when clicked:
\begin{enumerate}
    \item \emph{Dropdown pills and hover cards:} A categorical \texttt{<Decision />} renders as a compact inline pill showing \texttt{<Label>?} while undecided and the chosen option's \texttt{label} once resolved. Clicking the pill opens a popover listing candidate options sorted by normalized \texttt{confidence} percentage badges. Hovering any option row previews its label directly inside the prose pill (and spotlights any matching inline \texttt{<When>} variant) while opening an adjacent hover card with \texttt{confidence}, typed \texttt{attributes}, \texttt{summary}, \texttt{details}, \texttt{pros}/\texttt{cons}, and participating constraints (\Cref{fig:ui_decisions}a).
    \item \emph{Boolean toggles:} A Boolean \texttt{<Decision />} renders as a tri-state inline checkbox pill that cycles across undecided (\texttt{<Label>?}), \texttt{true} (\texttt{<Label>}), and \texttt{false} (\texttt{$\neg$ <Label>}) on click (\Cref{fig:ui_decisions}b), paired with an adjacent menu chevron exposing the rationale, lock button, and comment action.
    \item \emph{Numeric steppers and feasible-bound sliders:} Bounded \texttt{integer} and \texttt{number} controls render inline decrement/increment (\texttt{-}/\texttt{+}) steppers flanking the active numeric readout. Opening the popover displays a discrete chip selector for small value lists ($m \le 8$) or a range slider overlaid with a shaded feasible-interval bar and live \texttt{feasible min}{\normalfont--}\texttt{max} readout (\Cref{sec:interval_bounds}), snapping pointer drags to the nearest viable grid or list value (\Cref{fig:ui_decisions}c).
    \item \emph{Permutation reorder controls:} Mode~A permutations render via \mbox{\texttt{<Decision />}} as an inline numbered list card with drag handles, up/down swap buttons, item hover cards (surfacing item attributes and live feasible slot ranges \texttt{\#lo}{\normalfont--}\texttt{hi} or \texttt{pinned \#p}), and clickable \texttt{confidence} preset chips. Mode~B permutations wrap body sections in paired block-level \texttt{<Permutation id="...">} and \texttt{<Item id="...">} tags, extracting default item labels from leading Markdown headings while preserving stationary prose between slots. Users drag or step entire Markdown sections in place, collapse sections into a compact outline view, and click \texttt{Confirm} to commit an undecided preset ordering (\Cref{fig:ui_decisions}d).
\end{enumerate}

\subsection{Constraints and Live Solver Feedback}\label{sec:format_constraints}

Realizing the canonical pseudo-Boolean formula $\Phi$ of \Cref{sec:formalization}, \mdo{} accepts rules in two equivalent locations: globally inside the frontmatter \texttt{constraints} string array (suited to cross-cutting resource budgets) or locally via self-closing \texttt{<Constraint expr="..." />} body tags placed directly beside the prose they enforce.
Inline \texttt{<Constraint />} nodes remain hidden in \emph{Preview} so narrative flow is uninterrupted, while the parser deduplicates and merges both sources into $\Phi$.

\begin{lstlisting}[float=t,caption={Summary grammar of \mdo{} Boolean and pseudo-Boolean expressions shared across \texttt{constraints}, \texttt{<Constraint />}, and \texttt{<When>} (derived \texttt{<Value>} tags extend \texttt{Term} with general non-constant divisors).},label={lst:constraint_grammar}]
Expr         ::= EquivExpr
EquivExpr    ::= ImplExpr ( "<=>" ImplExpr )*
ImplExpr     ::= OrExpr ( "=>" ImplExpr )?
OrExpr       ::= AndExpr ( "||" AndExpr )*
AndExpr      ::= UnaryExpr ( "&&" UnaryExpr )*
UnaryExpr    ::= "!" UnaryExpr | "(" Expr ")" | PermRel | RelAtom | Id
PermRel      ::= Id "." Id PermOp Id "." Id
PermOp       ::= "before" | "after" | "next" | "adjacent"
RelAtom      ::= Id ( "==" | "!=" ) Id
               | LinExpr ( "<=" | "<" | ">=" | ">" | "==" | "!=" ) LinExpr
LinExpr      ::= Term ( ( "+" | "-" ) Term )*
Term         ::= Factor ( "*" Const | "/" NonZeroConst )*
               | Const "*" Term | BoolInd ( "*" BoolInd )*
Factor       ::= ( "-" )? ( Const | Id | Id "." Id | Id "." Id ".pos"
               | "pos(" Id "." Id ")" | Id "." Id "." Id
               | "sum(" Id ")" | "(" LinExpr ")" | BoolInd )
BoolInd      ::= "(" Expr ")"
Const        ::= Number
NonZeroConst ::= Number
\end{lstlisting}

Both constraint forms and \texttt{<When>} guards share the expression grammar in \Cref{lst:constraint_grammar}, organized around four authoring constructs:
\begin{itemize}
    \item \emph{Logical operators and option predicates:} Propositional connectives combine subformulas via negation (\texttt{!}), conjunction (\texttt{\&\&}), disjunction (\texttt{||}), implication (\texttt{=>}), and logical equivalence (\texttt{<=>}, testing Boolean equality between two conditions). Atomic option tests reference bare unquoted \texttt{snake\_case} identifiers directly: a Boolean decision appears positively or negated (\texttt{winery\_stop}, \texttt{!winery\_stop}), and a categorical decision compares against declared option IDs (\texttt{transport == rental\_car}, \texttt{transport != train}).
    \item \emph{Permutation ordering, transition, and slot predicates:} Between distinct items \texttt{i} and \texttt{j} of a permutation \texttt{v}, relative precedence predicates (\texttt{v.i before v.j} and \texttt{v.i after v.j}) enforce $p_{v,i} < p_{v,j}$ and $p_{v,i} > p_{v,j}$, while consecutive transition predicates enforce immediate directed succession (\texttt{v.i next v.j}, compiling to $e_{v,i,j}$ in \Cref{eq:perm_transition_reify}) or undirected adjacency (\texttt{v.i adjacent v.j}, compiling to $u_{v,\{i,j\}}$ and wrapping slot~$N$ back to slot~$1$ when \texttt{cyclic: true}). Individual 1-based item positions are accessed as \texttt{v.i.pos} (or \texttt{pos(v.i)}), with constant-slot tests (\texttt{v.i.pos == p} and \texttt{v.i.pos != p} for $p \in \{1, \dots, N\}$) compiling directly to single matrix literals $\ell_{v,i,p}$ and $\bar{\ell}_{v,i,p}$.
    \item \emph{Numeric operands and attribute references:} Linear terms combine numeric constants, bounded numeric decisions (\texttt{nights}), 1-based slot indices (\texttt{city\_order.rome.pos}), numeric attributes, and parenthesized $\{0, 1\}$ Boolean indicators such as \texttt{(transport == rental\_car)}. For a numeric attribute \texttt{a}, \texttt{v.a} expands to $\sum_i a_{v,i}\ell_{v,i}$ on categorical choices, $a_{v,\mathrm{true}}z_v + a_{v,\mathrm{false}}(1 - z_v)$ on Boolean toggles, and $a_v x_v$ on numeric decisions, whereas \texttt{v.i.a} resolves to item \texttt{i}'s constant scalar on a permutation \texttt{v} (unindexed \texttt{v.a} on a permutation is rejected because all $N$ items remain present in every ordering). Global sums \texttt{sum(a)} accumulate across all decisions defining \texttt{a}, including all $N$ items of any participating permutation.
    \item \emph{Linear arithmetic and relational comparators:} Quantitative rules compare linear expressions via \texttt{<=}, \texttt{<}, \texttt{>=}, \texttt{>}, \texttt{==}, and \texttt{!=}, normalizing to canonical integer PB inequalities (\Cref{sec:formalization}). Addition (\texttt{+}) and subtraction (\texttt{-}) combine terms; to preserve linearity and exact base-10 scaling in constraints and \texttt{<When>} guards, multiplication (\texttt{*}) accepts constant factors or products of $\{0, 1\}$ Boolean indicators (such as \texttt{140 * (transport == rental\_car) * (city\_order.rome adjacent city\_order.venice)}, while rejecting non-linear multi-valued products such as \texttt{nights * rate}), and constant divisors (\texttt{/}) must yield terminating decimals within $p \le 12$ places, whereas division by open decisions (\texttt{total\_cost / nights}) is reserved for derived \texttt{<Value>} summaries (\Cref{sec:format_values}).
\end{itemize}
Before invoking integer scaling, indicator-product folding, and Tseitin reification~\cite{tseitin1983complexity} (\Cref{sec:formalization,sec:encoding}), static validation checks linearity, $\{1, \dots, N\}$ constant slot bounds, indexed permutation attribute access, and attribute totality across every option or item of each participating decision.

Every user edit in \emph{Preview} re-runs the bundled zero-dependency DPLL+PB solver (\Cref{sec:solving}) synchronously in the browser with sub-millisecond to few-millisecond latency and no LLM round-trips.
When an edit alters downstream effective values, viable option sets, or numeric brackets, affected widgets emit a brief visual halo pulse so cross-document consequences remain immediately visible.
During exploration, the interface distinguishes four solver-driven states:
\begin{enumerate}
    \item \emph{Implied versus user-selected states:} Decisions explicitly set by the user render with solid active styling and expose a one-click \texttt{Clear} action. Conversely, when clausal unit propagation, linear PB bound propagation, or collapsed numeric/permutation domain bounds force an unselected \texttt{open} decision to a unique value (\Cref{sec:solving,sec:interval_bounds}), the pill renders in a distinct implied style with a corner-arrow implication icon and an \texttt{Implied} badge. Because implication populates only the transient effective assignment rather than overwriting \texttt{selected: null} in YAML, clearing the upstream choice immediately retracts the derived consequence; clicking an implied option promotes it to an explicit selection.
    \item \emph{Pruned and infeasible candidates:} For each open categorical or discrete numeric menu, solver candidate probing and bound queries identify choices that contradict $\Phi \land \sigma$ under the current explicit selections (even when auxiliary transition variables mask top-level PB propagation). Infeasible rows and numeric chips display a conflict indicator, and hovering a pruned option highlights the exact violated constraint formulas inside its hover card. When the toolbar's reactive-bounds switch is enabled, permutation rows likewise surface persistent \texttt{\#lo}{\normalfont--}\texttt{hi} slot badges or \texttt{pinned \#p} indicators.
    \item \emph{$K_3$ conflict attribution:} Because exploratory editing allows tentative open selections to collide temporarily, conflicting pills switch to error styling and render the falsified constraint formulas at the top of their popover as interactive formula chips whose atoms highlight linked decisions on hover. Evaluating rules under strong Kleene three-valued logic $K_3$~\cite{kleene1952metamathematics} modulo primitive domain axioms attributes blame preferentially to participating \texttt{open} decisions rather than \texttt{locked} invariants, or reports a global deadlock banner across active open selections when no single rule fails individually yet $\Phi \land \sigma$ is jointly unsatisfiable.
    \item \emph{Satisfiability lock guards:} Clicking the lock icon in a decision footer checks satisfiability of all currently locked decisions together with the target value under $\Phi$. If the candidate would contradict the locked prefix (or remains undecided), the lock control is disabled with an explanatory tooltip, enforcing the monotonicity guarantee of \Cref{sec:solving} that locked commitments remain jointly satisfiable.
\end{enumerate}

\subsection{Derived Values and Conditional Prose}\label{sec:format_values}

Realizing the conditional primitives of \Cref{sec:conditional_primitives}, documents summarize derived budgets and scope paragraphs to specific branches (\Cref{lst:values_when}).

\paragraph{Live \texttt{<Value>} Range Badges.}
Documents embed derived quantitative summaries through paired \texttt{<Value>} tags (accepting an optional \texttt{format} attribute) or self-closing \texttt{<Value expr="..." />} tags.
Their expression language extends \texttt{Term} in \Cref{lst:constraint_grammar} by permitting general division by open expressions (such as nightly average spend \texttt{total\_cost / nights}), evaluated via the grouped linear bound and outer interval-enclosure engine~\cite{moore2009interval} of \Cref{sec:interval_bounds}.
Optional format specifiers (\texttt{0.00}, \texttt{\$0.00}, \texttt{.2f}, or \texttt{fixed:2}) standardize rounding and currency prefixes across live rendering and compiled Markdown.
While participating decisions remain open and the interval width exceeds $10^{-10}$, \texttt{<Value>} renders an inline \texttt{min}\,{\normalfont--}\,\texttt{max} range chip (for example, \texttt{\$810.00}\,{\normalfont--}\,\texttt{\$1590.00} for total spend including pairwise rail fares and car differentials, and the marginal outer enclosure \texttt{\$181.25}\,{\normalfont--}\,\texttt{\$312.50} per night enclosing the exact coupled maximum of \texttt{\$277.50}) whose tooltip exposes the underlying formula; once upstream selections or implied values collapse the interval, the badge transitions in place to a resolved scalar chip.

\begin{lstlisting}[float=t,caption={Derived \texttt{<Value>} budget badges referencing frontmatter \texttt{values:} macros (\mbox{\texttt{total\_cost}}) paired with inline and mutually exclusive block \texttt{<When>} regions.},label={lst:values_when}]
Estimated trip spend is <Value format="$0.00">total_cost</Value>
(<Value format="$0.00">total_cost / nights</Value> per night)
<When expr="winery_stop">, including the tasting fee</When>.

<Constraint expr="city_order.rome before city_order.venice" />

<When expr="transport == train">
- **Rail logistics:** Book Frecciarossa Base fares 30 days ahead.

</When>

<When expr="transport == rental_car">
- **Driving logistics:** Pre-book garages outside historic ZTL boundaries.

</When>
\end{lstlisting}

\paragraph{Conditional \texttt{<When>} Regions and Branch Switchers.}
Paired \texttt{<When expr="...">...</When>} tags (self-closing \texttt{<When />} is rejected) guard either inline phrasing spans or multi-paragraph Markdown blocks under arbitrary Boolean or PB expressions.
On every state update, the renderer classifies each guard via the three-valued solver refutation checks of \Cref{sec:convergence}: always-true regions render seamlessly as active prose, always-false regions drop out of \emph{Preview}, and contingent regions collapse into compact interactive previews so undecided branches do not clutter reading flow:
\begin{itemize}
    \item \emph{Inline contingent spans:} A standalone contingent inline \texttt{<When>} (such as the \texttt{winery\_stop} fee note in \Cref{lst:values_when}) collapses into a \texttt{? if <guard>} peek pill that expands inline on click. When two or more adjacent contingent inline \texttt{<When>} spans test mutually exclusive atoms of the same decision, \mdo{} merges them into a single \texttt{$k$ variants} pill that spotlights the matching text inline whenever the user hovers options in that decision's menu.
    \item \emph{SAT-verified block switchers:} Contiguous runs of contingent block-level \texttt{<When>} nodes are partitioned via pairwise satisfiability checks (\Cref{sec:convergence}). Whenever adjacent guards are verified as mutually exclusive under $\Phi \land \sigma$, \mdo{} collapses the run into a single-line branch switcher bar, distinguishing exhaustive $1$-of-$k$ partitions from partial $0$--$1$-of-$k$ groups. If all branches test simple atoms of a single shared decision, the bar header displays that decision's \texttt{label} alongside compact option tabs; for compound cross-decision guards, tabs render formatted formula chips. Hovering any tab previews its hidden Markdown body in place while illuminating halos around the upstream decision pills that govern the branch.
\end{itemize}

\subsection{Review Comments, Materialization, and Hosting}\label{sec:format_materialization}

\begin{figure}[!t]
\centering
\begin{tikzpicture}[
    font=\normalsize,
    shotFrame/.style={
        rectangle,
        draw=black!40,
        line width=0.6pt,
        inner sep=0pt
    }
]

\node[shotFrame] {\includegraphics[width=14.6cm]{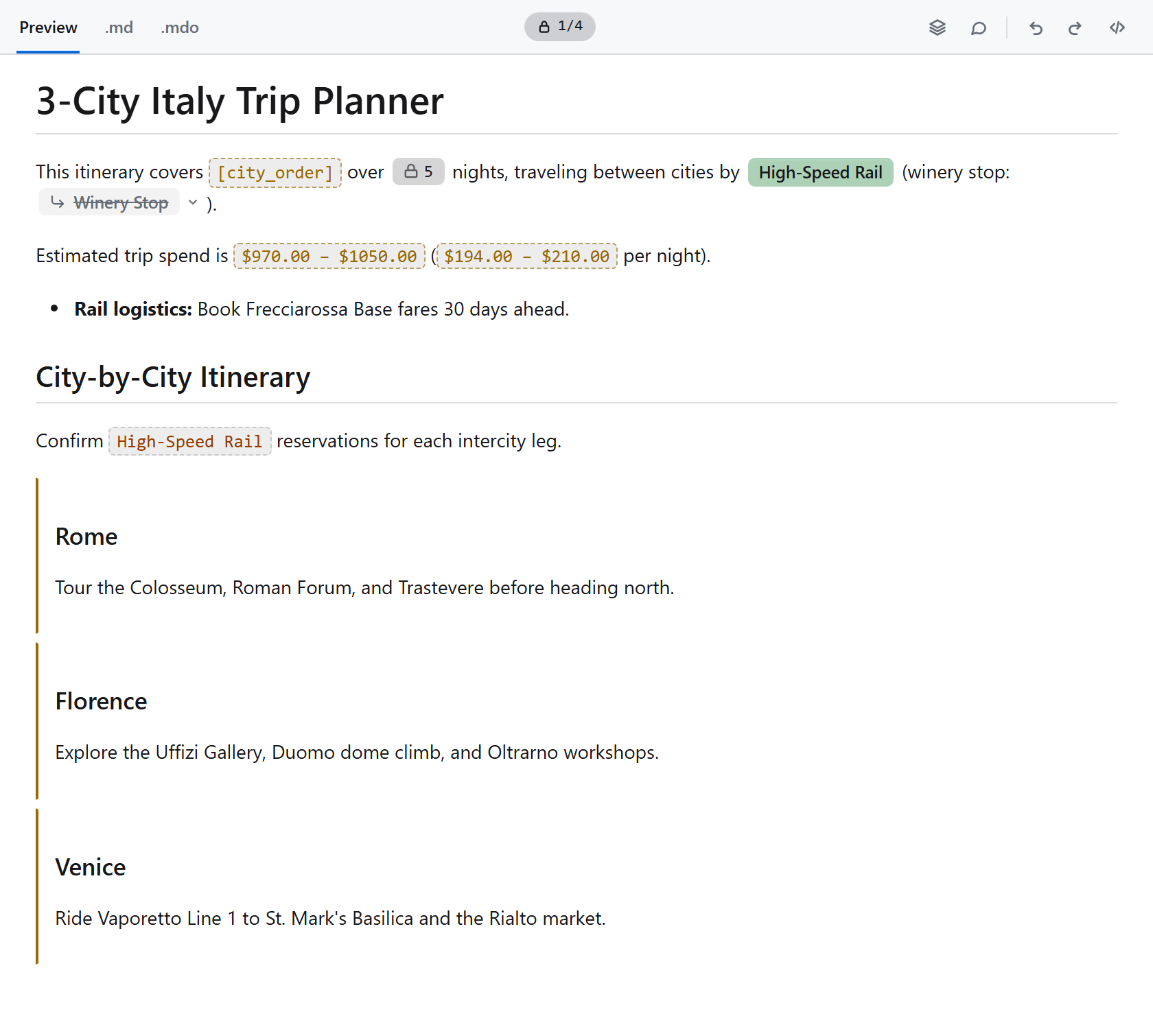}};

\end{tikzpicture}
\caption{Live screenshot of the \mdo{} three-tab workspace shell rendering the \emph{3-City Italy Trip Planner} example (\Cref{lst:mdo_decisions,lst:values_when}) with all four decision states active simultaneously: \texttt{city\_order} remains \emph{open} (\texttt{[city\_order]} and reorderable city sections, keeping \texttt{<Value>} spend badges as live intervals), \texttt{nights} is \emph{locked} at \texttt{5} ($1/4$ in the header bar), \texttt{transport} is explicitly \emph{selected} as \texttt{High-Speed Rail} (unwrapping the rail \texttt{<When>} bullet), and \texttt{winery\_stop} is \emph{implied} false by unit propagation (\Cref{sec:format_decisions,sec:format_constraints,sec:format_materialization}).}
\label{fig:ui_materialization}
\end{figure}

Closing the loop from interactive exploration to a plain Markdown file combines document-embedded review threads, an offset-preserving parsing and splicing pipeline, and three synchronized host environments (\Cref{fig:ui_materialization}).

\paragraph{Inline Review Comment Threads.}
Rather than stranding feedback in ephemeral chat transcripts or external pull-request line anchors that drift as text changes, \mdo{} stores review threads directly in the YAML frontmatter \texttt{comments} array as structured entries (\texttt{id}, \texttt{target}, \texttt{text}, boolean \texttt{resolved}, and optional \texttt{quote}, \texttt{author}, and \texttt{created\_at}), where \texttt{target} names either \texttt{"general"} or a declared decision ID.
Clicking \texttt{Comment} inside any decision popover pre-selects that decision in the top-bar \texttt{Review Comments} drawer (which badges unresolved thread counts and opens automatically whenever unresolved threads exist).
Adding, resolving, reopening, or deleting a comment splices only the \texttt{comments:} frontmatter span on disk.
During human--AI iteration, an LLM agent inspects entries with \texttt{resolved: false}, updates options, rationales, or constraints while leaving \texttt{status: locked} decisions untouched, and marks addressed threads \texttt{resolved: true}.

\paragraph{Positional AST Analysis and Exact Character-Offset Splicing.}
A naive compiler that parses Markdown into an abstract syntax tree (AST), mutates nodes, and re-serializes the tree via a Markdown pretty-printer rewrites bullet markers, table column padding, soft line wraps, and YAML comments across the entire file, producing noisy Git diffs on every click.
\mdo{} avoids full-tree re-serialization by combining a read-only positional AST analysis pass with surgical character-offset splicing.

Parsing constructs a positional CommonMark and GitHub-Flavored Markdown syntax tree over the document and runs two sequential analysis passes:
\begin{enumerate}
    \item \emph{Offset-preserving tag extraction:} The first pass scans text and HTML AST nodes for \mdo{} tags while treating fenced code blocks and inline backtick spans as literal skip zones, so documents can show raw \mdo{} syntax without escaping. When block-level \texttt{<When>}, \texttt{<Permutation>}, or \texttt{<Item>} tags split a paragraph or wrap multi-block slices, the parser lifts block boundaries cleanly and re-parses inner Markdown while shifting every child node's line, column, and character offset back to exact raw-source coordinates.
    \item \emph{Constraint-graph assembly and solver annotation:} The second pass validates frontmatter schemas and byte spans, verifies that every body tag references a declared decision or item (enforcing 1-to-1 \texttt{<Item>} coverage, forbidding nested permutations, and populating default Mode~B item labels from leading headings), merges frontmatter and inline constraints into $\Phi$, and runs DPLL+PB propagation and bound queries (\Cref{sec:encoding,sec:solving,sec:interval_bounds}) to annotate interactive controls with live solver state.
\end{enumerate}

When persisting interactive edits, partially materializing resolved decisions (by default the \texttt{locked} set, or a chosen subset), or compiling a finalized document, \mdo{} verifies that $\Phi \land \sigma$ is satisfiable and collects a set of non-overlapping edit spans $[a, b) \to s$ over the original source string:
\begin{itemize}
    \item \emph{Inline tags:} Resolved \mbox{\texttt{<Decision />}} tags splice to bold option labels (\texttt{**<Label>**}) for categorical choices, bold truth values (\texttt{**True**} or \texttt{**False**}) for Boolean toggles, bare numbers for numeric decisions, or numbered Markdown lists (\texttt{1. <Label>}) for Mode~A permutations. Read-only \mbox{\texttt{<Choice />}} tags splice to plain labels, scalars, or \texttt{A $\to$ B $\to$ C} sequences, and \texttt{<Value>} tags splice to their formatted scalar once all referenced decisions belong to the materialized set (leaving decisions that share an unresolved \texttt{<Value>} or multi-variable constraint locked together until their coupled peers enter the materialized set, \Cref{sec:convergence}). Inline \mbox{\texttt{<Constraint />}} tags referencing materialized decisions are excised using line-aware span removal so standalone tag lines leave no blank-line artifacts.
    \item \emph{Reorderable sections and conditional prose:} Mode~B \texttt{<Permutation>} containers recursively splice each \texttt{<Item>} body and any stationary prose between slots, then reassemble stationary gaps and unwrapped items in the resolved sequence. Conditional \texttt{<When>} blocks apply guard cofactoring (\Cref{sec:convergence}): falsified blocks are deleted cleanly, always-true blocks strip their opening and closing tag lines while recursively splicing inner nodes, and contingent blocks rewrite only their opening tag to \texttt{<When expr="<simplified>">}.
    \item \emph{Frontmatter retirement:} Partial materialization removes retired decision blocks from \texttt{decisions:}, persists newly implied values onto remaining open decisions, and drops constraints referencing retired variables. Once all decisions are resolved, full materialization splices every tag and strips the entire YAML frontmatter block, leaving a clean, self-contained \texttt{.md} document.
\end{itemize}
After checking that no two edit spans overlap, the splicer applies all replacements in strictly descending character-offset order.
Because edits execute back-to-front, earlier source offsets remain invariant throughout splicing, leaving every untouched paragraph, code fence, table, and YAML comment byte-for-byte identical.

\paragraph{Three Interactive Hosting Environments.}
All three user-facing hosts embed the identical browser exploration shell and self-contained solver runtime, differing only in how source mutations persist:
\begin{enumerate}
    \item \emph{Standalone offline HTML bundle:} Packages a document's raw source, stylesheet, and zero-dependency compiler and solver runtime into a single self-contained \texttt{.html} file. Users can open the file in any browser without local tooling, drag and drop additional \texttt{.mdo} or \texttt{.opt.md} files into the window, explore configurations, and copy compiled \texttt{.md} or updated source to the clipboard.
    \item \emph{IDE custom editor:} Registers directly on \texttt{.mdo} and \texttt{.opt.md} files inside the code editor. Every selection, lock toggle, comment edit, or single-decision materialization posts minimal offset edits back to the workspace text buffer, providing instant bidirectional disk synchronization alongside raw text tabs, automatic light, dark, and high-contrast theme matching, and native undo/redo.
    \item \emph{Agent workspace sidecar:} Opens clicked \texttt{.mdo} and \texttt{.opt.md} files directly inside an auxiliary side pane beside an active agent conversation. The viewer maintains multi-step undo/redo history and validates every mutation before writing to disk, allowing a user and an AI agent to co-edit the same design space live.
\end{enumerate}
The open-source \mdo{} implementation, encompassing the compiler, local solver, standalone validator, authoring guide, and interactive hosts, is available at \url{https://github.com/axiomfab/mdo}.

\subsection{LLM Authoring Protocol and Validator-in-the-Loop Repair}\label{sec:llm_authoring}

Realizing the solver propagation, $K_3$ conflict attribution, and lock guards of \Cref{sec:solving} as an authoring feedback loop~\cite{kambhampati2024modulo,gou2024critic}, \mdo{} pairs a compact authoring guide with a standalone, zero-dependency local validator.
Grammar-constrained token decoding~\cite{willard2023efficient,geng2023grammar} can restrict surface syntax when logit access is available, yet it cannot easily enforce whole-document invariants across hosted LLMs, such as attribute totality across options, exact 1-to-1 \texttt{<Item>} coverage inside \texttt{<Permutation>} blocks, or global pseudo-Boolean satisfiability.
Instead, \mdo{} guides LLMs with explicit syntactic and semantic rules up front while using deterministic local verification as a safety net before user handoff.

\paragraph{Compact Authoring Guide and LLM-Targeted Invariants.}
Rather than supplying an exhaustive reference manual that consumes context budget without preventing common generative slips, the authoring guide concentrates on four patterns targeting recurring LLM failure modes in hybrid YAML, JSX, and logic formats:
\begin{enumerate}
    \item \emph{Strict grammar boundaries with paired anti-patterns:} Every syntactic rule pairs the permitted form with the exact mistake models routinely emit. Identifiers under \texttt{decisions}, \texttt{options}, \texttt{items}, and \texttt{attributes} must match \texttt{\textasciicircum[a-z][a-z0-9\_]*\$} (\texttt{state\_store}, never \texttt{state-store}, avoiding ambiguity with subtraction in linear expressions), and formula atoms must use bare unquoted identifiers (\texttt{auth\_mode == jwt\_oidc}, never \texttt{auth\_mode == 'jwt\_oidc'}). JSX tag attributes must use double quotes and obey self-closing versus paired rules, and live tags must never be wrapped in Markdown backticks, which parser skip zones treat as literal code. Finally, YAML frontmatter must begin on line~1 with 2-space indentation (tabs forbidden), bare \texttt{true:} and \texttt{false:} Boolean override keys (never quoted \texttt{"true":}), double-quoted scalars whenever values contain \texttt{": "} or \texttt{\#}, and explicit \texttt{""}, \texttt{[]}, or \texttt{\{\}} values rather than dangling empty keys.
    \item \emph{Minimal verified template:} The guide embeds a complete, self-contained \texttt{.mdo} skeleton exercising both locked and open decisions, normalized \texttt{confidence} weights, \texttt{pros}/\texttt{cons} versus neutral \texttt{details}, frontmatter and inline constraints, and mutually exclusive inline and block \texttt{<When>} regions. Anchoring generation in one verified structural skeleton reduces structural drift compared to prose schema descriptions alone.
    \item \emph{Semantic discipline for metadata and lock immutability:} The guide instructs models to reserve \texttt{pros} and \texttt{cons} for genuine trade-offs (using \texttt{summary} and \texttt{details} for neutral facts rather than inventing filler downsides) and omit redundant \texttt{label} keys on Boolean \texttt{options.true}/\texttt{options.false} overrides. Models must also declare explicit 1-based \texttt{pinned} slot integers whenever $\Phi$ unconditionally fixes a permutation item's position, avoid single-option choices ($m \ge 2$) or out-of-range permutations ($2 \le N \le 10$), and treat \texttt{status: locked} decisions as strictly read-only unless the user explicitly requests a change.
    \item \emph{Zero-dependency local verification:} Because coding agents operate across arbitrary user repositories and sandboxed environments, the validator ships as a single self-contained bundle with zero external package or binary solver dependencies, allowing deterministic verification without workspace setup.
\end{enumerate}

\paragraph{Standalone Validator and Lifecycle Operations.}
The local validator exposes five deterministic operations spanning the full authoring and convergence lifecycle:
\begin{itemize}
    \item \emph{Exploratory and strict validation:} Parses a single \texttt{.mdo} or \texttt{.opt.md} document (or all supported documents in a directory, rejecting plain \texttt{.md} files) through the full schema, AST, expression, and DPLL+PB pipeline. Exploratory mode permits intentionally open selection conflicts during interactive editing, whereas \emph{strict validation} gates automated handoff by rejecting any unsatisfiable $\Phi \land \sigma$ state, $K_3$ conflict, or unconditional ($\Phi$-only, ignoring $\sigma$) degeneracy: dead categorical or Boolean options, singleton numeric domains, undeclared solver-pinned permutation items, or dead and tautological \texttt{<When>} guards.
    \item \emph{Witness solving:} Queries the DPLL+PB solver for a concrete satisfying configuration extending all locked selections (or all explicit selections) and reports exact cross-product and feasible configuration counts, certifying feasibility and supporting automated configuration sampling.
    \item \emph{Partial materialization:} Executes exact character-offset splicing (\Cref{sec:format_materialization}) over locked decisions (or a designated decision subset), aborting if $\Phi \land \sigma$ is in conflict or if any target decision remains undecided.
    \item \emph{Final compilation:} Emits the finalized plain \texttt{.md} document once every decision is resolved.
    \item \emph{Standalone HTML bundling:} Packages the document and browser runtime into a single offline HTML explorer (\Cref{sec:format_materialization}).
\end{itemize}

\begin{table}[!t]
\centering
\caption{Six-tier fail-fast diagnostic error taxonomy enforced sequentially by the \mdo{} validator.}
\label{tab:error_taxonomy}
\small
\begin{tabularx}{\textwidth}{@{}>{\raggedright\arraybackslash}p{0.23\textwidth} >{\raggedright\arraybackslash}p{0.23\textwidth} >{\raggedright\arraybackslash}X@{}}
\toprule
\textbf{Validation Tier} & \textbf{Pipeline Stage} & \textbf{Representative Violations} \\
\midrule
1. File \& envelope & Envelope check & Plain \texttt{.md} input rejected; missing line-1 or closing \mbox{\texttt{---}} fence; empty or non-mapping frontmatter root. \\
\addlinespace[3pt]
2. YAML lexing \& indentation & Frontmatter lexer & Tabs or odd indentation; quoted Boolean keys (\texttt{"true":}); dangling empty keys (\texttt{key:}); unquoted \texttt{": "}; duplicate keys; unterminated quotes; trailing commas in inline collections. \\
\addlinespace[3pt]
3. Decision \& metadata schema & Schema validator & Non-\texttt{snake\_case} IDs; single-option \texttt{select} ($m < 2$); permutation size $N \notin [2, 10]$, non-Boolean \texttt{cyclic} (or on non-permutations), non-integer \texttt{pinned}, or reserved \texttt{pos} attribute; invalid \texttt{step} divisor or mixed \texttt{values}/\texttt{min}--\texttt{max}; malformed or zero-total \texttt{confidence} weights; \texttt{status: locked} with \texttt{selected: null}; out-of-domain \texttt{selected}. \\
\addlinespace[3pt]
4. Body tag syntax \& nesting & Body tag parser & Non-double-quoted or unsupported JSX attributes; non-self-closing \texttt{<Decision>}/\texttt{<Choice>}/\texttt{<Constraint>}; self-closing \texttt{<When>}/\texttt{<Permutation>}/\texttt{<Item>}; unclosed or mismatched tags; inline or nested \texttt{<Permutation>}; orphaned \texttt{<Item>}; unsupported \texttt{<Value format="...">}. \\
\addlinespace[3pt]
5. Cross-references \& expression typing & Constraint graph \& typing & Unknown decision, option, or item ID; missing or duplicate \texttt{<Item>} in \texttt{<Permutation>}; quoted option literals or chained comparisons; non-linear multi-valued products/quotients in constraints; self-referential or cross-decision \texttt{before}/\texttt{after}/\texttt{next}/\texttt{adjacent}; unindexed attribute access on permutations; out-of-range \texttt{pos} constants; missing/non-numeric attributes breaking totality; zero-straddling \texttt{<Value>} denominators. \\
\addlinespace[3pt]
6. Satisfiability, viability \& convergence gates & DPLL+PB solver \& lifecycle gates & Unsatisfiable $\Phi \land \sigma$ under strict validation or witness solving; $K_3$ falsified clauses or PB rules blaming open selections; global deadlocks; unconditional ($\Phi$-only) dead categorical/Boolean options, singleton numeric domains, undeclared pinned permutation items, or dead/tautological \texttt{<When>} guards under strict validation; materialization or compilation on conflicting or undecided targets. \\
\bottomrule
\end{tabularx}
\end{table}

\paragraph{Fail-Fast Diagnostic Error Taxonomy.}
During validation, \mdo{} checks six sequential layers in pipeline order (\Cref{tab:error_taxonomy}) and aborts immediately on the first violation with a structured diagnostic pinpointing the exact source line (frontmatter or body), offending identifier or expression, and expected syntactic form or valid value set.
Aborting on the first error is a deliberate engineering trade-off: rather than attempting heuristic error recovery that risks emitting noisy cascading diagnostics after a corrupted indentation block or unclosed tag, \mdo{} returns one unambiguous repair target per pass.
When an initial LLM draft contains violations across multiple tiers, the loop requires several quick validation passes; because local validation executes in a fraction of a second without network overhead, one or two repair turns remain fast relative to model generation.

\paragraph{Validator-in-the-Loop Repair and Human--AI Co-Authoring Cycle.}
Authoring operates across two nested feedback loops.
In the \emph{inner automated repair loop}, the LLM drafts or edits a \texttt{.mdo} file under the authoring guide and runs strict validation.
Most guided drafts pass immediately; whenever a check fails, the deterministic diagnostic feeds back into the agent's context so the LLM repairs the exact line or constraint violation before user handoff.
\Cref{lst:validator_trace} shows a representative three-tier progression: a Tier~3 hyphenated identifier fails immediately, a Tier~5 missing numeric attribute on one option catches an attribute-totality slip before PB compilation, and a Tier~6 strict satisfiability failure pinpoints an over-budget open selection (\texttt{total\_cost <= 1600}) until lowering \texttt{nights} yields a zero-conflict verified file.

\begin{lstlisting}[caption={Representative fail-fast validator diagnostics across schema (Tier~3), attribute totality (Tier~5), and strict pseudo-Boolean satisfiability (Tier~6) during automated LLM repair.},label={lst:validator_trace}]
# Tier 3 (Schema): hyphenated decision ID rejected before body parse
Error: CRITICAL: Invalid decision ID 'winery-stop';
  must match /^[a-z][a-z0-9_]*$/.

# Tier 5 (Expression typing): missing attribute violates totality
Error: CRITICAL: Constraint 'total_cost <= 1600' references
  attribute 'winery_stop.cost_usd', which is missing on option
  'winery_stop.false'.

# Tier 6 (Strict SAT/PB): K3 conflict blames over-budget open state
Error: CRITICAL: Strict validation failed for
  '3-City Italy Trip Planner': total_cost <= 1600

# Verified handoff after surgical repair:
VALID: '3-City Italy Trip Planner'
  (4 decisions, 0 locked, 0 conflicts)
\end{lstlisting}

Once the inner loop exits cleanly, the agent hands the verified document to the \emph{outer human--AI co-authoring loop} in the workspace sidecar, the IDE custom editor, or an offline HTML export.
During interactive exploration, the user evaluates trade-offs locally in well under a second without LLM calls, locks settled decisions under the solver lock guard, and leaves targeted feedback in frontmatter \texttt{comments} (\texttt{resolved: false}).
In the subsequent revision turn, the LLM reads the updated \texttt{.mdo} file, preserves every \texttt{status: locked} choice unchanged, incorporates new options, attributes, or constraints addressing unresolved comment threads, sets addressed threads to \texttt{resolved: true}, and re-runs strict validation before saving.
Because the IDE and sidecar hosts watch disk writes and synchronize mutations live, each validated agent revision updates the user's interactive workspace without discarding locked selections or manual formatting.

\section{Experimental Results}\label{sec:case_studies}\label{sec:experimental_results}

To evaluate \mdo{} beyond illustrative examples, this section measures closed-loop LLM authoring, validator impact, and design-space size steering across a 16-task benchmark suite drawn evenly from four public corpora.
\Cref{sec:eval_setup} details the deterministic task selection, uniform prompt wrappers, model configuration, and local verification protocol.
\Cref{sec:eval_authoring} compares authoring cost, first-pass validity, and complexity-bound adherence across five models spanning two families on four controlled data sheets, and \Cref{sec:eval_steering} evaluates open-ended generalization and cardinality steering with Gemini~4 Neon across all 16 benchmark tasks.

\subsection{Benchmark Suite and Experimental Setup}\label{sec:eval_setup}

Evaluating a document-embedded design-space format requires prompts that span genuine architectural forks, quantitative resource budgets, multi-stage ordering rules, and unconstrained real-world phrasing.
Hand-crafted synthetic tasks risk over-fitting to \mdo{} primitives, whereas sampling from a single corpus would leave parts of the constraint language untested.
The evaluation therefore curates a balanced $4 \times 4 = 16$ benchmark suite (\Cref{tab:benchmark_suite}) sampled deterministically across four established public datasets:
\begin{enumerate}
    \item \emph{Software requirements and architecture (PURE, \texttt{T01}--\texttt{T04}):} Four software requirements specification tasks sampled from an eight-task candidate pool distilled from the Public Requirements Dataset (PURE)~\cite{ferrari2017pure} into concise three-sentence architectural briefs naming target protocol, storage, replication, and fail-safe forks alongside throughput, latency, and cost ceilings.
    \item \emph{Attributed hardware bill-of-materials (BOM) and system sizing (ClaferMoo, \texttt{T05}--\texttt{T08}):} Four attributed variability and allocation models sampled from five multi-attribute specifications in the ClaferMoo benchmark suite~\cite{murashkin2013visualization} (representative of attributed product-line corpora alongside UVLHub~\cite{romeroorganvidez2024uvlhub}), supplied as 650-character domain excerpts exercising numeric attributes (cost, mass, battery life, resource capacity), pseudo-Boolean sums, and derived \texttt{<Value>} enclosures.
    \item \emph{Multi-stage sequencing and budgeted planning (NATURAL PLAN and TravelPlanner, \texttt{T09}--\texttt{T12}):} Two unmodified scheduling prompts from NATURAL PLAN~\cite{zheng2024naturalplan} (multi-city trip sequencing and urban meeting planning, filtered to $3 \le N \le 5$ entities to fit bounded permutations) paired with two multi-day dollar-budgeted itinerary queries from TravelPlanner~\cite{xie2024travelplanner} augmented with explicit total-spend summary and budget-cap targets.
    \item \emph{Real-world user architecture and planning prompts (WildBench, \texttt{T13}--\texttt{T16}):} Four single-turn English prompts sampled from 16 technical planning and system-configuration requests (150--1{,}200 characters) in the planning category of WildBench~\cite{lin2025wildbench}, passed verbatim as unmodified user queries where the model must infer both design forks and quantitative trade-offs from scratch.
\end{enumerate}

\begin{table}[!t]
\centering
\caption{The balanced $4 \times 4 = 16$ benchmark suite sampled deterministically across four public corpora.}
\label{tab:benchmark_suite}
\small
\begin{tabularx}{\textwidth}{@{}>{\raggedright\arraybackslash}p{0.055\textwidth} >{\raggedright\arraybackslash}p{0.21\textwidth} >{\raggedright\arraybackslash}X >{\raggedright\arraybackslash}p{0.31\textwidth}@{}}
\toprule
\textbf{ID} & \textbf{Source Corpus} & \textbf{Specification Domain} & \textbf{Primary Exercised Mechanics} \\
\midrule
\texttt{T01} & PURE~\cite{ferrari2017pure} & Building thermal and energy management (THEMAS) & Categorical forks, PB energy \& cost caps \\
\texttt{T02} & PURE & CDN peering and routing control plane & Topology choices, latency \& bandwidth rules \\
\texttt{T03} & PURE & Distributed case-tracking network (CCTNS) & Replication choices, availability interlocks \\
\texttt{T04} & PURE & Spacecraft telemetry ground-station interface & Link-layer choices, throughput bounds \\
\addlinespace[3pt]
\texttt{T05} & ClaferMoo~\cite{murashkin2013visualization} & Automotive subsystem BOM & Multi-attribute PB sums (cost, mass, fuel) \\
\texttt{T06} & ClaferMoo & Mobile device hardware BOM & Coupled feature conflicts \& battery/cost sums \\
\texttt{T07} & ClaferMoo & Attributed bicycle component BOM & Decimal attribute scaling \& mass ceilings \\
\texttt{T08} & ClaferMoo & Embedded avionics hardware--software allocation & Resource capacity \& redundancy rules \\
\addlinespace[3pt]
\texttt{T09} & NATURAL PLAN~\cite{zheng2024naturalplan} & Multi-city European trip sequencing (3 cities) & Bounded permutation \& visit precedences \\
\texttt{T10} & NATURAL PLAN & Urban multi-stop meeting schedule (3 contacts) & Slot windows \& pairwise ordering rules \\
\texttt{T11} & TravelPlanner~\cite{xie2024travelplanner} & 3-day St.\ Louis to Las Vegas itinerary (\$1{,}300) & Transport/lodging choices, PB budget cap \\
\texttt{T12} & TravelPlanner & 5-day Key West to Indiana itinerary (\$2{,}000) & Multi-day sizing, aggregate spend ceiling \\
\addlinespace[3pt]
\texttt{T13} & WildBench~\cite{lin2025wildbench} & 1\,TB SSD dual-partition sizing and wear strategy & Bounded numeric grids \& capacity split \\
\texttt{T14} & WildBench & Active Directory incident investigation plan & Triage stage ordering \& conditional playbooks \\
\texttt{T15} & WildBench & Multi-project master schedule tracking & Numeric cadence grids \& staffing budgets \\
\texttt{T16} & WildBench & Equipment-free home strength and hypertrophy plan & Split/volume choices, session ordering \& cap \\
\bottomrule
\end{tabularx}
\end{table}

\paragraph{Deterministic Selection and Uniform Prompt Wrappers.}
To prevent cherry-picking, each candidate pool is sorted lexicographically and sampled via a fixed-seed random draw of four tasks per category.
Every task is embedded in a uniform prompt wrapper supplying the task title, domain label, and specification brief followed by standardized structural targets (typed decisions, quantitative attributes, derived \texttt{<Value>} summaries, formal constraints, and conditional \texttt{<When>} regions).
For controlled multi-model authoring comparisons (\Cref{sec:eval_authoring}), one canonical task per category (\texttt{T01}, \texttt{T06}, \texttt{T11}, and \texttt{T16}) is paired with a syntax-free plain-Markdown data sheet that fixes candidate options, numeric domains, quantitative attributes, and domain rules across models.
A matched plain-Markdown baseline (\texttt{md}) presents the identical task inputs while requesting one concrete, constraint-consistent \texttt{.md} document, isolating the authoring overhead of \mdo{} from prompt wording and content differences.

\paragraph{Model Configuration and Verification Protocol.}
The evaluation spans two complementary scopes.
Closed-loop authoring and ablation (\Cref{sec:eval_authoring}) compare five models spanning two families at uniform Medium reasoning effort: three capability tiers of Gemini~4 (Carbon, a frontier flagship; Neon, a mid-tier reasoning model; and Hydrogen, a lightweight fast model) alongside two capability tiers of Claude~5.5 (Opus, frontier, and Sonnet, mid-tier).
Each model runs across five controlled conditions per task: a single-solution plain-Markdown baseline (\texttt{md}) and a $2 \times 2$ crossing of two-sided complexity contracts (\texttt{low} versus \texttt{high}) with authoring guidance (\texttt{BASIC} format summary versus the full \texttt{SKILL} authoring guide), paired with strict validation and up to two repair turns.
Validity is tracked both on the initial draft without repairs (\emph{first-pass validity}) and after at most two validator-guided repair turns (up to three drafts total).
Open-ended generalization and cardinality steering (\Cref{sec:eval_steering}) then evaluate Neon across all 16 benchmark tasks without pre-built data sheets.
All automated checks run locally through the standalone validator, enforcing all six tiers of \Cref{tab:error_taxonomy} and reporting exact cross-product $|\Omega_{\times}|$ and SAT-feasible counts $|\mathcal{S}(\Phi)|$ while logging model token counts and wall-clock latency separately.
All prompt templates, data sheets, raw per-turn drafts, validator diagnostics, and analysis scripts are available at \url{https://github.com/axiomfab/mdo-experiments}.

\subsection{Multi-Model Closed-Loop Authoring and Ablation}\label{sec:eval_authoring}

Comparing authoring cost and reliability across LLMs requires controlling for unprompted scope drift: given an open-ended prompt alone, different models invent option sets of widely varying size, confounding syntax reliability and latency with domain elaboration.
This experiment evaluates five models spanning two families at uniform Medium reasoning effort (Gemini~4 Carbon, Neon, and Hydrogen, alongside Claude~5.5 Opus and Sonnet) across four canonical tasks, one per benchmark category: \texttt{T01} (PURE: building thermal and energy management), \texttt{T06} (ClaferMoo: mobile phone hardware BOM), \texttt{T11} (TravelPlanner: budgeted three-day St.\ Louis to Las Vegas itinerary), and \texttt{T16} (WildBench: equipment-free home strength and hypertrophy plan).
Each task is supplied as a neutral plain-Markdown data sheet that fixes candidate options, numeric ranges, four-item sequencing blocks, scalar attributes, and hard domain rules while containing zero \mdo{} markup.

\begin{table}[!t]
\centering
\caption{Two-sided quantitative and structural bounds defining the \texttt{low} and \texttt{high} complexity contracts evaluated in \Cref{sec:eval_authoring} (nine checks per run).}
\label{tab:complexity_bounds}
\footnotesize
\setlength{\tabcolsep}{4.5pt}
\begin{tabularx}{\textwidth}{@{}l >{\raggedright\arraybackslash}X c c c c c c c c@{}}
\toprule
\textbf{Contract} & \textbf{Primitives} & \textbf{Dec.} & \textbf{Con.} & \textbf{$|\Omega_{\times}|$} & \textbf{$|\mathcal{S}(\Phi)|$} & \textbf{Pruned} & \textbf{\texttt{<When>}} & \textbf{\texttt{<Value>}} & \textbf{Words} \\
\midrule
\texttt{low} & No permutation & 4--5 & 2--4 & 16--500 & 8--150 & 25--80\% & 4--8 & 2--4 & 250--500 \\
\texttt{high} & All 4 families & 7--9 & 7--12 & 1k--50k & 50--2k & 60--95\% & 12--18 & 5--9 & 650--1{,}050 \\
\bottomrule
\end{tabularx}
\end{table}

Each model--task pair spans five conditions ($5 \times 4 \times 5 = 100$ runs total).
A single-turn plain-Markdown baseline (\texttt{md}) instructs the model to commit immediately to one constraint-consistent configuration (evaluated for token and latency cost without automated solver verification over free-form prose, averaging 875 words).
The remaining four conditions cross explicit two-sided complexity contracts (\texttt{low} versus \texttt{high}, \Cref{tab:complexity_bounds}) with authoring guidance: \texttt{BASIC} supplies only a minimal 42-line surface-syntax summary omitting lexical and strict-viability anti-patterns, whereas \texttt{SKILL} supplies the full 185-line authoring guide (whose paired anti-patterns, verified template, and semantic guardrails were refined against pilot diagnostics prior to this evaluation), each paired with strict validation and up to two repair turns ($r \le 2$).
Every turn runs in an isolated, tool-free session so models cannot invoke external tools or inspect the validator during generation; local strict six-tier validation averages 0.24\,s per draft, more than two orders of magnitude faster than a single model generation turn.


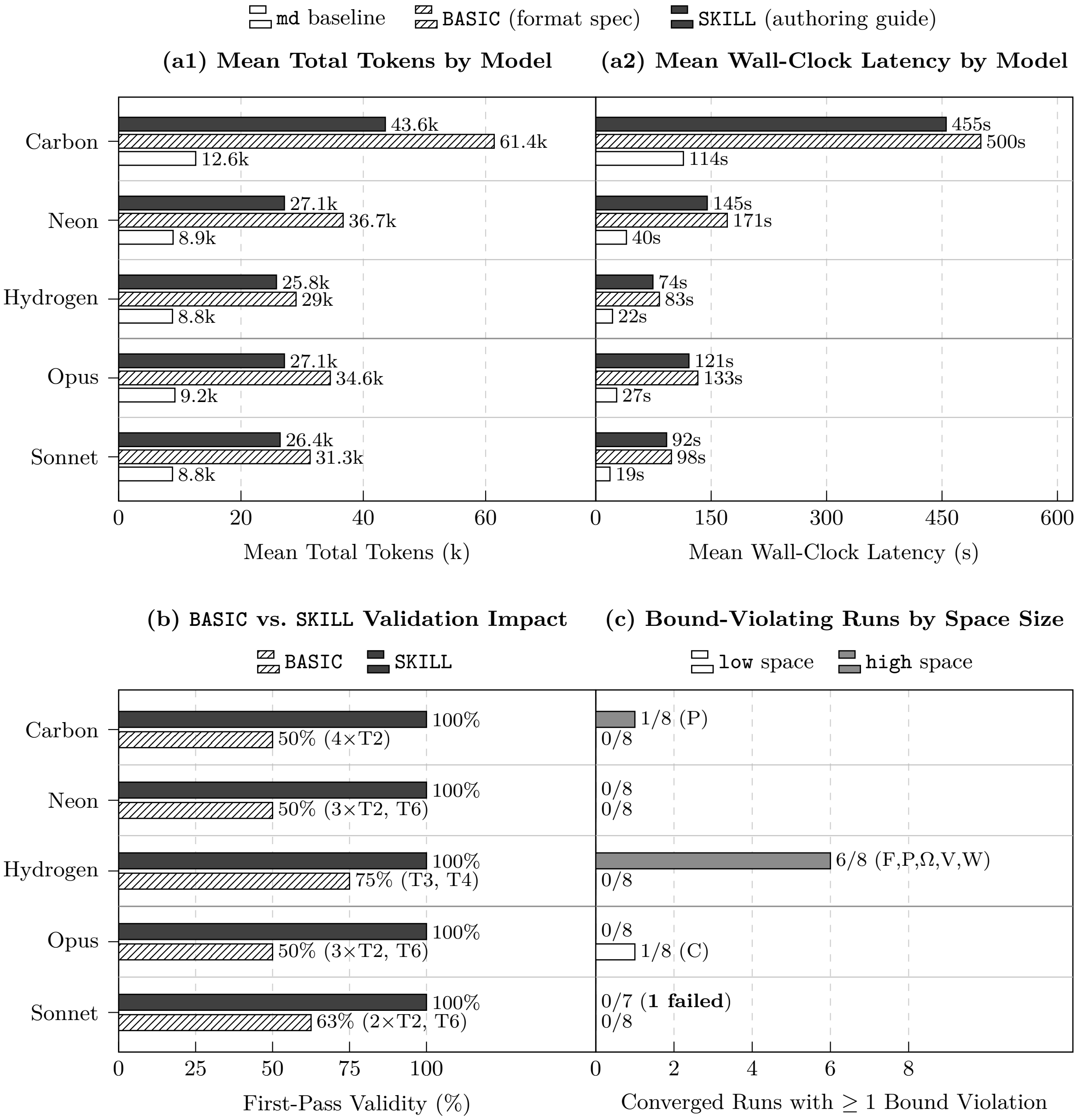
\begin{figure}[!t]
\centering

\begin{tikzpicture}[font=\normalsize]
\begin{axis}[
    name=costTok,
    xbar=1.4pt,
    bar width=5.6pt,
    y dir=reverse,
    scale only axis=true,
    width=6.85cm,
    height=5.8cm,
    xmin=0,
    xmax=78,
    xtick={0,20,40,60},
    ytick={1,2,3,4,5},
    yticklabels={Carbon,Neon,Hydrogen,Opus,Sonnet},
    xtick pos=bottom,
    ytick pos=left,
    xlabel={Mean Total Tokens (k)},
    xlabel style={font=\footnotesize},
    tick label style={font=\footnotesize},
    axis line style={draw=black, line width=0.5pt},
    tick style={draw=black, line width=0.4pt},
    xmajorgrids=true,
    grid style={dashed, black!20},
    enlarge y limits=0.14,
    title style={font=\footnotesize\bfseries},
    title={(a1) Mean Total Tokens by Model},
    nodes near coords={\pgfmathprintnumber[fixed,precision=1]{\pgfplotspointmeta}k},
    every node near coord/.append style={font=\scriptsize, anchor=west, xshift=2pt, inner sep=0pt, text=black},
    legend to name=mdoCostLegend,
    legend style={
        legend columns=3,
        draw=none,
        fill=none,
        font=\footnotesize,
        text=black,
        /tikz/every even column/.style={column sep=10pt}
    }
]
\draw[black!25, line width=0.4pt] (axis cs:0,1.5) -- (axis cs:78,1.5);
\draw[black!25, line width=0.4pt] (axis cs:0,2.5) -- (axis cs:78,2.5);
\draw[black!45, line width=0.55pt] (axis cs:0,3.5) -- (axis cs:78,3.5);
\draw[black!25, line width=0.4pt] (axis cs:0,4.5) -- (axis cs:78,4.5);
\addplot[draw=black, fill=white, line width=0.5pt]
    table[col sep=tab, x=md_tok, y=idx] {figures/data/summary_model_cost.txt};
\addplot[draw=black, pattern=north east lines, pattern color=black, line width=0.5pt]
    table[col sep=tab, x=basic_tok, y=idx] {figures/data/summary_model_cost.txt};
\addplot[draw=black, fill=black!75, line width=0.5pt]
    table[col sep=tab, x=skill_tok, y=idx] {figures/data/summary_model_cost.txt};
\legend{\texttt{md} baseline, \texttt{BASIC} (format spec), \texttt{SKILL} (authoring guide)}
\end{axis}

\begin{axis}[
    name=costWall,
    at={(costTok.south east)},
    anchor=south west,
    xshift=0pt,
    xbar=1.4pt,
    bar width=5.6pt,
    y dir=reverse,
    scale only axis=true,
    width=6.85cm,
    height=5.8cm,
    xmin=0,
    xmax=620,
    xtick={0,150,300,450,600},
    ytick={1,2,3,4,5},
    yticklabels={},
    ytick style={draw=none},
    xtick pos=bottom,
    xlabel={Mean Wall-Clock Latency (s)},
    xlabel style={font=\footnotesize},
    tick label style={font=\footnotesize},
    axis line style={draw=black, line width=0.5pt},
    tick style={draw=black, line width=0.4pt},
    xmajorgrids=true,
    grid style={dashed, black!20},
    enlarge y limits=0.14,
    title style={font=\footnotesize\bfseries},
    title={(a2) Mean Wall-Clock Latency by Model},
    nodes near coords={\pgfmathprintnumber[fixed,precision=0]{\pgfplotspointmeta}s},
    every node near coord/.append style={font=\scriptsize, anchor=west, xshift=2pt, inner sep=0pt, text=black}
]
\draw[black!25, line width=0.4pt] (axis cs:0,1.5) -- (axis cs:620,1.5);
\draw[black!25, line width=0.4pt] (axis cs:0,2.5) -- (axis cs:620,2.5);
\draw[black!45, line width=0.55pt] (axis cs:0,3.5) -- (axis cs:620,3.5);
\draw[black!25, line width=0.4pt] (axis cs:0,4.5) -- (axis cs:620,4.5);
\addplot[draw=black, fill=white, line width=0.5pt]
    table[col sep=tab, x=md_wall, y=idx] {figures/data/summary_model_cost.txt};
\addplot[draw=black, pattern=north east lines, pattern color=black, line width=0.5pt]
    table[col sep=tab, x=basic_wall, y=idx] {figures/data/summary_model_cost.txt};
\addplot[draw=black, fill=black!75, line width=0.5pt]
    table[col sep=tab, x=skill_wall, y=idx] {figures/data/summary_model_cost.txt};
\end{axis}

\node[anchor=south, yshift=7mm, text=black] at ($(costTok.north west)!0.5!(costWall.north east)$) {\pgfplotslegendfromname{mdoCostLegend}};
\end{tikzpicture}

\vspace{10pt}

\begin{tikzpicture}[font=\normalsize]
\begin{axis}[
    name=valAxis,
    xbar=1.8pt,
    bar width=6.5pt,
    y dir=reverse,
    scale only axis=true,
    width=6.85cm,
    height=5.2cm,
    xmin=0,
    xmax=155,
    xtick={0,25,50,75,100},
    ytick={1,2,3,4,5},
    yticklabels={Carbon,Neon,Hydrogen,Opus,Sonnet},
    xtick pos=bottom,
    ytick pos=left,
    xlabel={First-Pass Validity (\%)},
    xlabel style={font=\footnotesize},
    tick label style={font=\footnotesize},
    axis line style={draw=black, line width=0.5pt},
    tick style={draw=black, line width=0.4pt},
    xmajorgrids=true,
    grid style={dashed, black!20},
    enlarge y limits=0.14,
    legend style={
        at={(0.5,1.02)},
        anchor=south,
        legend columns=2,
        draw=none,
        fill=none,
        font=\footnotesize,
        /tikz/every even column/.style={column sep=8pt}
    },
    title style={font=\footnotesize\bfseries, yshift=14pt},
    title={(b) \texttt{BASIC} vs.\ \texttt{SKILL} Validation Impact}
]
\draw[black!25, line width=0.4pt] (axis cs:0,1.5) -- (axis cs:155,1.5);
\draw[black!25, line width=0.4pt] (axis cs:0,2.5) -- (axis cs:155,2.5);
\draw[black!45, line width=0.55pt] (axis cs:0,3.5) -- (axis cs:155,3.5);
\draw[black!25, line width=0.4pt] (axis cs:0,4.5) -- (axis cs:155,4.5);
\addplot[
    draw=black,
    pattern=north east lines,
    pattern color=black,
    line width=0.5pt,
    visualization depends on={value \thisrow{basic_note} \as \mdobasicnote},
    nodes near coords={\mdobasicnote},
    every node near coord/.append style={font=\scriptsize, anchor=west, xshift=2pt, inner sep=0pt, text=black}
]
    table[col sep=tab, x=basic_p1, y=idx] {figures/data/summary_validation.txt};
\addplot[
    draw=black,
    fill=black!75,
    line width=0.5pt,
    visualization depends on={value \thisrow{skill_note} \as \mdoskillnote},
    nodes near coords={\mdoskillnote},
    every node near coord/.append style={font=\scriptsize, anchor=west, xshift=2pt, inner sep=0pt, text=black}
]
    table[col sep=tab, x=skill_p1, y=idx] {figures/data/summary_validation.txt};
\legend{\texttt{BASIC}, \texttt{SKILL}}
\end{axis}

\begin{axis}[
    name=bndAxis,
    at={(valAxis.south east)},
    anchor=south west,
    xshift=0pt,
    xbar=1.8pt,
    bar width=6.5pt,
    y dir=reverse,
    scale only axis=true,
    width=6.85cm,
    height=5.2cm,
    xmin=0,
    xmax=12.2,
    xtick={0,2,4,6,8},
    ytick={1,2,3,4,5},
    yticklabels={},
    ytick style={draw=none},
    xtick pos=bottom,
    xlabel={Converged Runs with $\ge 1$ Bound Violation},
    xlabel style={font=\footnotesize},
    tick label style={font=\footnotesize},
    axis line style={draw=black, line width=0.5pt},
    tick style={draw=black, line width=0.4pt},
    xmajorgrids=true,
    grid style={dashed, black!20},
    enlarge y limits=0.14,
    legend style={
        at={(0.5,1.02)},
        anchor=south,
        legend columns=2,
        draw=none,
        fill=none,
        font=\footnotesize,
        /tikz/every even column/.style={column sep=8pt}
    },
    title style={font=\footnotesize\bfseries, yshift=14pt},
    title={(c) Bound-Violating Runs by Space Size}
]
\draw[black!25, line width=0.4pt] (axis cs:0,1.5) -- (axis cs:12.2,1.5);
\draw[black!25, line width=0.4pt] (axis cs:0,2.5) -- (axis cs:12.2,2.5);
\draw[black!45, line width=0.55pt] (axis cs:0,3.5) -- (axis cs:12.2,3.5);
\draw[black!25, line width=0.4pt] (axis cs:0,4.5) -- (axis cs:12.2,4.5);
\addplot[
    draw=black,
    fill=white,
    line width=0.5pt,
    visualization depends on={value \thisrow{low_note} \as \mdolownote},
    nodes near coords={\mdolownote},
    every node near coord/.append style={font=\scriptsize, anchor=west, xshift=2pt, inner sep=0pt, text=black}
]
    table[col sep=tab, x=low_runs, y=idx] {figures/data/summary_bounds.txt};
\addplot[
    draw=black,
    fill=black!45,
    line width=0.5pt,
    visualization depends on={value \thisrow{high_note} \as \mdohighnote},
    nodes near coords={\mdohighnote},
    every node near coord/.append style={font=\scriptsize, anchor=west, xshift=2pt, inner sep=0pt, text=black}
]
    table[col sep=tab, x=high_runs, y=idx] {figures/data/summary_bounds.txt};
\legend{\texttt{low} space, \texttt{high} space}
\end{axis}
\end{tikzpicture}

\caption{Controlled data-sheet authoring summary across four canonical tasks (\texttt{T01}, \texttt{T06}, \texttt{T11}, \texttt{T16}) and five models spanning two families (Gemini~4 Carbon, Neon, and Hydrogen, alongside Claude~5.5 Opus and Sonnet) for 100 runs total (full per-task breakdowns appear in Appendix~\ref{app:per_task_bars}). (a1--a2)~Mean total tokens and wall-clock latency across plain-Markdown single-solution baselines (\texttt{md}), minimal surface-grammar authoring (\texttt{BASIC}), and guided authoring (\texttt{SKILL}): avoiding validator repairs makes \texttt{SKILL} both cheaper in pooled per-model tokens ($-22.3\%$ overall) and faster ($-9.8\%$ overall) than \texttt{BASIC}. (b)~Strict first-pass validation rates comparing \texttt{BASIC} (50--75\%; 17 first-draft failures annotated by tier: 12$\times$T2, 1$\times$T3, 1$\times$T4, 3$\times$T6) against \texttt{SKILL} (100\% across all five models). (c)~Converged runs (out of 8 per model and space size; on Sonnet \texttt{high}, \textbf{1 of 8 runs failed to converge entirely} under \texttt{BASIC}, leaving $0/7$ converged runs) with at least one complexity-bound violation (codes: C~constraints, F~feasible, P~pruned\%, $\Omega$~cross-product, V~\texttt{<Value>}, W~words): Neon and Opus sustain zero violations across all 8 \texttt{high} runs (and Sonnet across its 7 converged runs), whereas Hydrogen violates bounds on 6/8.}
\label{fig:eval_authoring}
\end{figure}

\paragraph{Model Cost, Latency, and Authoring Overhead.}
\Cref{fig:eval_authoring}(a1--a2) reveals two consistent cost patterns across both model families and capability tiers (with individual task breakdowns in Appendix~\ref{app:per_task_bars}, \Cref{fig:eval_authoring_bars_a,fig:eval_authoring_bars_b}).
First, guided \mdo{} authoring (\texttt{SKILL}) requires roughly $3\times$ the tokens and $3.4\text{--}5.0\times$ the wall-clock time of drafting a single-solution \texttt{md} document.
Rather than committing to one narrative path, the model enumerates options, attaches scalar attributes, and wires coupled Boolean and PB constraints; that upfront cost equals roughly three to four static \texttt{.md} generations while enabling local exploration across dozens (\texttt{low}) to thousands (\texttt{high}) of verified configurations.
Across models, the four non-Carbon models cluster within 5\% of one another in guided token usage, whereas Gemini~4 Carbon consumes roughly 65\% more tokens and $3\text{--}6\times$ the wall-clock latency due to extended internal reasoning chains.
Second, in pooled per-model means and across every \texttt{high}-complexity cell, \texttt{SKILL} is both cheaper in tokens ($-22.3\%$ overall) and faster ($-9.8\%$ overall) than \texttt{BASIC}, even though the 185-line authoring guide enlarges the initial prompt by 60--69\% across models.
At \texttt{low} complexity, where \texttt{BASIC} already passes on the first draft in 15 of 20 runs, upfront guide tokens make \texttt{SKILL} 11--40\% larger on three models; at \texttt{high} complexity, preventing full-draft repair turns more than offsets that prompt overhead across every model.

\paragraph{Validation Impact of \texttt{SKILL} Versus \texttt{BASIC}.}
\Cref{fig:eval_authoring}(b) shows that upfront negative guardrails eliminate first-pass failures uniformly across both model families.
Given only the minimal \texttt{BASIC} surface summary, models pass strict validation on the first draft in 23 of 40 runs overall (57.5\%, ranging from 50\% to 75\% across models), whereas \texttt{SKILL} lifts first-pass validity to \textbf{100\%} (40/40) across every model and complexity tier with zero repairs.
All 17 \texttt{BASIC} first-draft failures stem from validator rules omitted from the minimal surface grammar: 12 hit the Tier~2 YAML~1.1 convention where Gemini and Claude quote Boolean override keys (\texttt{"true":}/\texttt{"false":}) instead of bare \texttt{true:}/\texttt{false:}, three on \texttt{T11 high} trigger the Tier~6 rule requiring explicit frontmatter pins whenever $\Phi$ forces an itinerary item into a single slot, and two on Hydrogen use a Boolean \texttt{pinned} value (Tier~3) or an unsupported Python-style \texttt{<Value>} format string (Tier~4).
Accepting quoted Boolean keys alone would raise \texttt{BASIC} first-pass validity to 34/40 (20/20 at \texttt{low}, 14/20 at \texttt{high}); the remaining six failures are viability traps (forced pins, a Boolean pin, and an unsupported format string) that only the full authoring guide prevents.
Once strict validation returns a line-accurate diagnostic, 16 of the 17 failed \texttt{BASIC} drafts recover on the first repair turn ($r = 1$), bringing overall validity within two repair turns to 39/40 (97.5\%).
The sole non-converged run (Claude Sonnet~5.5 on \texttt{T01 high} under \texttt{BASIC}) fixes its Tier~2 YAML error on turn~1 but cascades into two Tier~6 viability traps (an undeclared forced pin and a tautological \texttt{<When>} guard), exhausting the $r \le 2$ repair budget.
Local deterministic diagnostics thus recover isolated syntax slips in one step, while explicit lexical and viability anti-patterns prevent both parser friction and cascading semantic traps up front.

\paragraph{Design-Space Complexity Bounds Across Capability Tiers.}
Across the 79 converged \texttt{.mdo} documents, \Cref{fig:eval_authoring}(c) shows that scaling from \texttt{low} to \texttt{high} complexity separates lightweight models from mid-tier and frontier models on quantitative design-space contracts.
At \texttt{low} complexity, bound adherence is near-exact across all five models, with only a single constraint-count miss on Opus (five constraints against the 2--4 cap on \texttt{T11} under \texttt{SKILL}).
At \texttt{high} complexity, models must couple all four decision primitives under 7--12 constraints while keeping combinatorial size, pruning ratios, tag counts, and prose length inside two-sided windows (\Cref{tab:complexity_bounds}).
Neon and Opus sustain \textbf{zero bound violations} across all eight \texttt{high} runs ($0/8$), while Sonnet records zero bound violations across its seven converged \texttt{high} runs ($0/7$, with one \texttt{BASIC} run failing to converge entirely); Carbon misses one pruning cap by 0.4 percentage points (95.4\% versus 95\% on \texttt{T06}), and Hydrogen violates at least one contract bound on six of eight runs.
Five of Hydrogen's six \texttt{high} misses stem from combinatorial or pruning overshoot (exceeding feasible-count or pruning ceilings, paired with one extra \texttt{<Value>} tag on \texttt{T11}), while the sixth (\texttt{T01 high} under \texttt{SKILL}) satisfies every combinatorial bound and misses only the 650-word prose floor by 10 words (640 words).
Conversely, when candidate options are fixed by a shared data sheet, cross-family semantics align closely: on \texttt{T16 high}, nine of 10 runs across all five models converge to the exact same 1{,}819 feasible training plans.
In practice, pairing \texttt{SKILL} with lightweight models suffices for one-minute authoring of compact design spaces, whereas mid-tier reasoning models (Neon, Sonnet) and fast frontier models (Opus) form the cost--quality Pareto frontier for tightly bounded multi-primitive documents at one-fifth to one-third of Carbon's latency.

\subsection{Open-Ended Generalization and Cardinality Steering}\label{sec:eval_steering}

The controlled data-sheet study in \Cref{sec:eval_authoring} fixed candidate options and domain rules to isolate model-tier effects, showing that mid-tier reasoning models (such as Neon and Sonnet) paired with the authoring guide sit on the cost--quality Pareto frontier.
Practical specification workflows, however, begin without pre-built data sheets or nine-metric contracts: the LLM must invent the decision schema, attach quantitative attributes, and formulate coupled constraints from the task brief alone, guided at most by a single user-level size preference.
This subsection therefore selects Neon as a representative mid-tier reasoning model and evaluates it across all 16 benchmark tasks (\texttt{T01}--\texttt{T16}, spanning condensed PURE requirements briefs, ClaferMoo excerpts, TravelPlanner budgeted queries, and unmodified NATURAL PLAN and WildBench prompts, \Cref{sec:eval_setup}) under four conditions ($4 \times 16 = 64$ runs total): an \texttt{unsteered} baseline supplying only the task prompt and authoring guide, and three steered conditions that append a single sentence requesting approximately $N \in \{25, 500, 10{,}000\}$ feasible configurations after constraints (a $20\times$ geometric ladder), each paired with strict validation up to two repair turns ($r \le 2$).


\begin{figure}[!t]
\centering

\begin{tikzpicture}[font=\normalsize]
\begin{axis}[
    name=steerTok,
    xbar stacked,
    bar width=10pt,
    y dir=reverse,
    scale only axis=true,
    width=6.45cm,
    height=4.0cm,
    xmin=0,
    xmax=36,
    xtick={0,10,20,30},
    ytick={1,2,3,4},
    yticklabels={unsteered,target 25,target 500,target 10k},
    xtick pos=bottom,
    ytick pos=left,
    xlabel={Mean Total Tokens (k)},
    xlabel style={font=\footnotesize},
    tick label style={font=\footnotesize},
    axis line style={draw=black, line width=0.5pt},
    tick style={draw=black, line width=0.4pt},
    xmajorgrids=true,
    grid style={dashed, black!20},
    enlarge y limits=0.22,
    title style={font=\footnotesize\bfseries},
    title={(a1) Mean Total Tokens}
]
\draw[black!30, dashed, line width=0.45pt] (axis cs:0,1.5) -- (axis cs:36,1.5);
\draw[black!20, line width=0.35pt] (axis cs:0,2.5) -- (axis cs:36,2.5);
\draw[black!20, line width=0.35pt] (axis cs:0,3.5) -- (axis cs:36,3.5);
\addplot[draw=black, fill=white, line width=0.5pt]
    table[col sep=tab, x=in_k, y=idx] {figures/data/steering_summary_cost.txt};
\addplot[draw=black, fill=black!48, line width=0.5pt]
    table[col sep=tab, x=out_k, y=idx] {figures/data/steering_summary_cost.txt};
\end{axis}

\begin{axis}[
    at={(steerTok.south west)},
    anchor=south west,
    y dir=reverse,
    scale only axis=true,
    width=6.45cm,
    height=4.0cm,
    xmin=0,
    xmax=36,
    ymin=1,
    ymax=4,
    enlarge y limits=0.22,
    hide axis,
    clip=false
]
\addplot[
    only marks,
    mark=none,
    visualization depends on={value \thisrow{tok_lbl} \as \mdostoklbl},
    nodes near coords={\mdostoklbl},
    every node near coord/.append style={font=\footnotesize, anchor=west, xshift=2.5pt, inner sep=0pt, text=black}
] table[col sep=tab, x=tot_k, y=idx] {figures/data/steering_summary_cost.txt};
\end{axis}

\begin{axis}[
    name=steerWall,
    at={(steerTok.south east)},
    anchor=south west,
    xshift=0pt,
    xbar stacked,
    bar width=10pt,
    y dir=reverse,
    scale only axis=true,
    width=6.45cm,
    height=4.0cm,
    xmin=0,
    xmax=185,
    xtick={0,50,100,150},
    ytick={1,2,3,4},
    yticklabels={},
    ytick style={draw=none},
    xtick pos=bottom,
    xlabel={Mean Wall-Clock Latency (s)},
    xlabel style={font=\footnotesize},
    tick label style={font=\footnotesize},
    axis line style={draw=black, line width=0.5pt},
    tick style={draw=black, line width=0.4pt},
    xmajorgrids=true,
    grid style={dashed, black!20},
    enlarge y limits=0.22,
    title style={font=\footnotesize\bfseries},
    title={(a2) Mean Wall-Clock Latency}
]
\draw[black!30, dashed, line width=0.45pt] (axis cs:0,1.5) -- (axis cs:185,1.5);
\draw[black!20, line width=0.35pt] (axis cs:0,2.5) -- (axis cs:185,2.5);
\draw[black!20, line width=0.35pt] (axis cs:0,3.5) -- (axis cs:185,3.5);
\addplot[draw=black, fill=black!20, line width=0.5pt]
    table[col sep=tab, x=wall_t0, y=idx] {figures/data/steering_summary_cost.txt};
\addplot[draw=black, pattern=north east lines, pattern color=black, line width=0.5pt]
    table[col sep=tab, x=wall_t1, y=idx] {figures/data/steering_summary_cost.txt};
\end{axis}

\begin{axis}[
    at={(steerWall.south west)},
    anchor=south west,
    y dir=reverse,
    scale only axis=true,
    width=6.45cm,
    height=4.0cm,
    xmin=0,
    xmax=185,
    ymin=1,
    ymax=4,
    enlarge y limits=0.22,
    hide axis,
    clip=false
]
\addplot[
    only marks,
    mark=none,
    visualization depends on={value \thisrow{wall_lbl} \as \mdoswalllbl},
    nodes near coords={\mdoswalllbl},
    every node near coord/.append style={font=\footnotesize, anchor=west, xshift=2.5pt, inner sep=0pt, text=black}
] table[col sep=tab, x=wall_tot, y=idx] {figures/data/steering_summary_cost.txt};
\end{axis}

\node[anchor=south, yshift=6.5mm, font=\footnotesize, text=black] at ($(steerTok.north west)!0.5!(steerWall.north east)$) {%
    \tikz{\draw[black, fill=white, line width=0.5pt] (0,0) rectangle (9pt,5.5pt);} Input tokens\hspace{9pt}%
    \tikz{\draw[black, fill=black!48, line width=0.5pt] (0,0) rectangle (9pt,5.5pt);} Output + thinking\hspace{9pt}%
    \tikz{\draw[black, fill=black!20, line width=0.5pt] (0,0) rectangle (9pt,5.5pt);} Wall time ($t_0$)\hspace{9pt}%
    \tikz{\draw[black, pattern=north east lines, pattern color=black, line width=0.5pt] (0,0) rectangle (9pt,5.5pt);} Repair ($t_1$)%
};
\end{tikzpicture}

\vspace{10pt}

\begin{tikzpicture}[font=\normalsize]
\begin{semilogxaxis}[
    name=steerLadder,
    y dir=reverse,
    scale only axis=true,
    width=6.45cm,
    height=4.25cm,
    xmin=10,
    xmax=2500000,
    ymin=0.45,
    ymax=4.55,
    xtick={10,100,1000,10000,100000,1000000},
    xticklabels={$10$,$10^2$,$10^3$,$10^4$,$10^5$,$10^6$},
    ytick={1,2,3,4},
    yticklabels={unsteered,target 25,target 500,target 10k},
    xtick pos=bottom,
    ytick pos=left,
    xlabel={Design-Space Cardinality (log scale)},
    xlabel style={font=\footnotesize},
    tick label style={font=\footnotesize},
    axis line style={draw=black, line width=0.5pt},
    tick style={draw=black, line width=0.4pt},
    xmajorgrids=true,
    grid style={dashed, black!20},
    title style={font=\footnotesize\bfseries, yshift=14pt},
    title={(b) Cardinality: $|\mathcal{S}(\Phi)|$ vs.\ $|\Omega_{\times}|$},
    legend style={
        at={(0.5,1.02)},
        anchor=south,
        legend columns=3,
        draw=none,
        fill=none,
        font=\footnotesize,
        /tikz/every even column/.style={column sep=6pt}
    }
]
\draw[black!30, dashed, line width=0.45pt] (axis cs:10,1.5) -- (axis cs:2500000,1.5);
\draw[black!20, line width=0.35pt] (axis cs:10,2.5) -- (axis cs:2500000,2.5);
\draw[black!20, line width=0.35pt] (axis cs:10,3.5) -- (axis cs:2500000,3.5);

\draw[black, densely dotted, line width=0.9pt] (axis cs:25,1.62) -- (axis cs:25,2.38);
\draw[black, densely dotted, line width=0.9pt] (axis cs:500,2.62) -- (axis cs:500,3.38);
\draw[black, densely dotted, line width=0.9pt] (axis cs:10000,3.62) -- (axis cs:10000,4.38);

\addplot[
    only marks,
    mark=*,
    mark size=1.1pt,
    draw=black!45,
    fill=black!35,
    forget plot
] table[col sep=tab, x=feasible, y=y_s] {figures/data/steering_scatter.txt};

\addplot[
    only marks,
    mark=o,
    mark size=1.2pt,
    draw=black!45,
    forget plot
] table[col sep=tab, x=cross_product, y=y_ox] {figures/data/steering_scatter.txt};

\addplot[
    only marks,
    mark=square*,
    mark size=2.3pt,
    draw=black,
    fill=black,
    line width=0.8pt,
    error bars/.cd,
    x dir=both,
    x explicit,
    error bar style={line width=0.8pt, black},
    error mark options={mark size=2.3pt, line width=0.7pt}
] table[
    col sep=tab,
    x=s_med,
    y expr=\thisrow{idx}-0.16,
    x error minus=s_err_lo,
    x error plus=s_err_hi
] {figures/data/steering_summary_ladder.txt};

\addplot[
    only marks,
    mark=o,
    mark size=2.5pt,
    draw=black,
    fill=white,
    line width=0.8pt,
    error bars/.cd,
    x dir=both,
    x explicit,
    error bar style={line width=0.7pt, black!75},
    error mark options={mark size=2.3pt, line width=0.7pt}
] table[
    col sep=tab,
    x=ox_med,
    y expr=\thisrow{idx}+0.16,
    x error minus=ox_err_lo,
    x error plus=ox_err_hi
] {figures/data/steering_summary_ladder.txt};

\addlegendimage{black, densely dotted, line width=0.9pt}
\legend{$|\mathcal{S}(\Phi)|$, $|\Omega_{\times}|$, Target $N$}

\node[font=\scriptsize, anchor=west, xshift=4pt] at (axis cs:27,1.84) {25};
\node[font=\scriptsize, anchor=west, xshift=4pt] at (axis cs:559,2.84) {509};
\node[font=\scriptsize, anchor=west, xshift=4pt] at (axis cs:12423,3.84) {10.7k};
\end{semilogxaxis}

\begin{axis}[
    name=steerPrim,
    at={(steerLadder.south east)},
    anchor=south west,
    xshift=0pt,
    xbar stacked,
    bar width=10pt,
    y dir=reverse,
    scale only axis=true,
    width=6.45cm,
    height=4.25cm,
    xmin=0,
    xmax=14.2,
    xtick={3,6,9,12},
    ymin=0.45,
    ymax=4.55,
    ytick={1,2,3,4},
    yticklabels={},
    ytick style={draw=none},
    xtick pos=bottom,
    xlabel={Mean Decisions $|V|$ (First-Pass Valid)},
    xlabel style={font=\footnotesize},
    tick label style={font=\footnotesize},
    axis line style={draw=black, line width=0.5pt},
    tick style={draw=black, line width=0.4pt},
    xmajorgrids=true,
    grid style={dashed, black!20},
    title style={font=\footnotesize\bfseries, yshift=14pt},
    title={(c) Primitive Mix \& First-Pass Rate},
    legend style={
        at={(0.5,1.02)},
        anchor=south,
        legend columns=4,
        draw=none,
        fill=none,
        font=\footnotesize,
        /tikz/every even column/.style={column sep=4pt}
    }
]
\draw[black!30, dashed, line width=0.45pt] (axis cs:0,1.5) -- (axis cs:14.2,1.5);
\draw[black!20, line width=0.35pt] (axis cs:0,2.5) -- (axis cs:14.2,2.5);
\draw[black!20, line width=0.35pt] (axis cs:0,3.5) -- (axis cs:14.2,3.5);
\addplot[draw=black, fill=white, line width=0.5pt]
    table[col sep=tab, x=select, y=idx] {figures/data/steering_summary_primitives.txt};
\addplot[draw=black, fill=black!25, line width=0.5pt]
    table[col sep=tab, x=boolean, y=idx] {figures/data/steering_summary_primitives.txt};
\addplot[draw=black, pattern=north east lines, pattern color=black, line width=0.5pt]
    table[col sep=tab, x=numeric, y=idx] {figures/data/steering_summary_primitives.txt};
\addplot[draw=black, fill=black!75, line width=0.5pt]
    table[col sep=tab, x=permutation, y=idx] {figures/data/steering_summary_primitives.txt};
\legend{\texttt{select}, \texttt{bool}, \texttt{num}, \texttt{perm}}
\end{axis}

\begin{axis}[
    at={(steerPrim.south west)},
    anchor=south west,
    y dir=reverse,
    scale only axis=true,
    width=6.45cm,
    height=4.25cm,
    xmin=0,
    xmax=14.2,
    ymin=0.45,
    ymax=4.55,
    hide axis,
    clip=false
]
\addplot[
    only marks,
    mark=none,
    visualization depends on={value \thisrow{v_lbl} \as \mdosvlbl},
    nodes near coords={\mdosvlbl},
    every node near coord/.append style={font=\footnotesize, anchor=west, xshift=2.5pt, inner sep=0pt, text=black}
] table[col sep=tab, x=total_v, y=idx] {figures/data/steering_summary_primitives.txt};
\end{axis}
\end{tikzpicture}

\caption{Open-ended generalization and cardinality steering summary across all 16 benchmark tasks (\texttt{T01}--\texttt{T16}) using Gemini~4 Neon with the authoring guide (64 runs total; complete per-task breakdowns appear in Appendix~\ref{app:steering_bars}). (a1--a2)~Mean total tokens (stacked input versus output+thinking) and wall-clock latency (stacked initial $t_0$ versus repair $t_1$) grouped by steering condition: expanding feasible cardinality $400\times$ from \texttt{target 25} to \texttt{target 10k} raises mean tokens by only $+6.8\%$ ($+12.9\%$ versus \texttt{unsteered} due to combinatorial reasoning overhead). (b)~Horizontal log-scale comparison of exact SAT-feasible counts $|\mathcal{S}(\Phi)|$ (filled squares: median and IQR; small filled dots: individual runs) against unconstrained cross-product $|\Omega_{\times}|$ (hollow circles: median and IQR; small hollow dots: individual runs) across \texttt{unsteered} and the $20\times$ target ladder ($N \in \{25, 500, 10{,}000\}$, dotted ticks): all 16 tasks scale strictly monotonically with medians 25, 509, and 10.7k while $|\Omega_{\times}|$ sits roughly one order of magnitude higher to absorb 82--90\% constraint pruning. (c)~Flush stacked decision counts $|V|$ by primitive family (\texttt{select}, \texttt{boolean}, \texttt{numeric}, \texttt{permutation}), annotated with mean $|V|$ and strict first-pass validity (58/64 overall; 64/64 valid within one repair turn).}
\label{fig:eval_steering}
\end{figure}
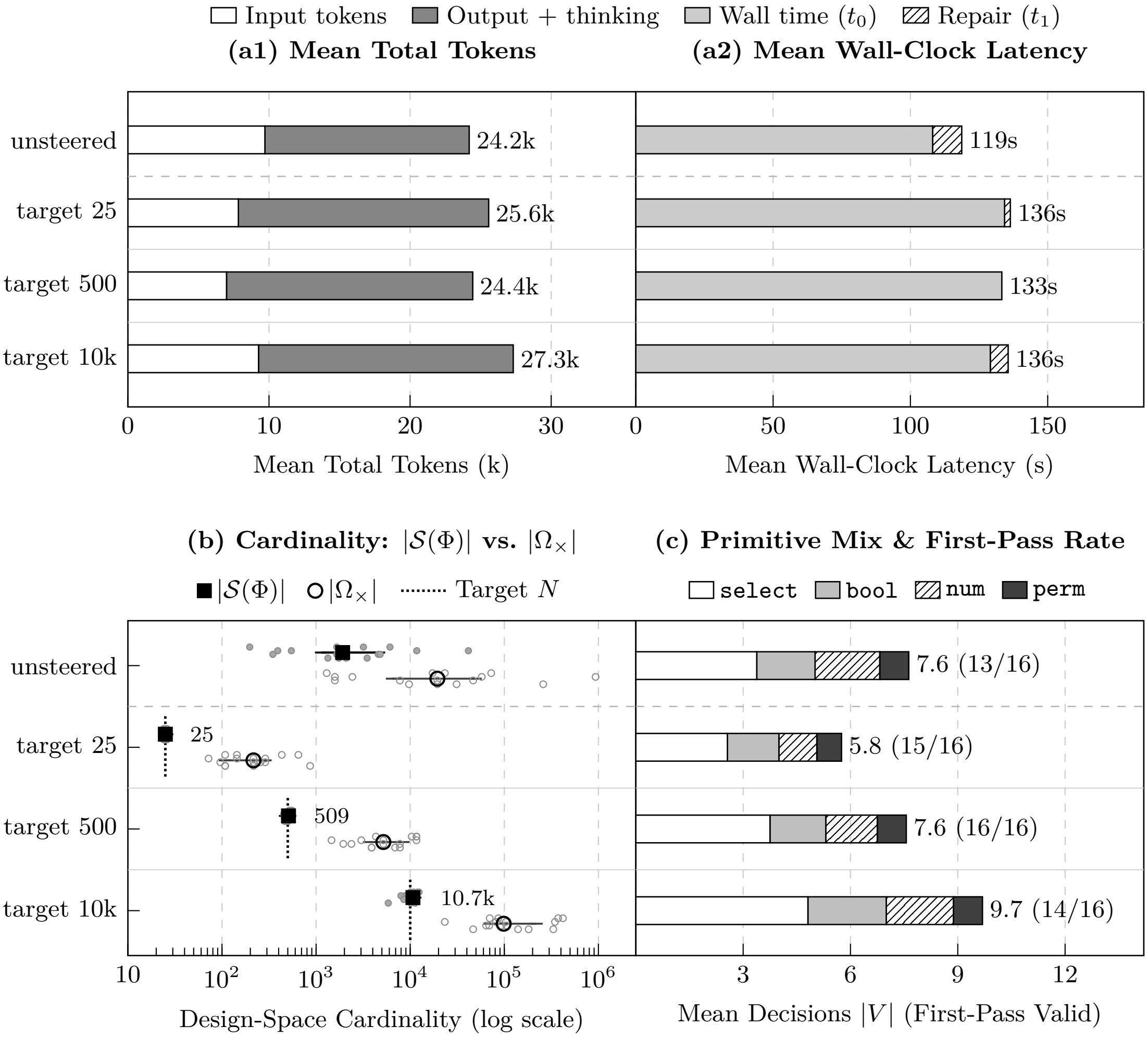

\paragraph{Open-Ended Generalization Across Corpora.}
Without pre-built data sheets, Neon generalizes reliably across all four public corpora, passing strict six-tier validation on the first draft in 58 of 64 runs (90.6\% first-pass validity) and converging in all 64 runs (100\%) within a single repair turn (per-task breakdowns appear in Appendix~\ref{app:steering_bars}, \Cref{fig:eval_steering_bars_a,fig:eval_steering_bars_b}).
First-draft reliability tracks both domain regularity and prompt scaffolding (\Cref{sec:eval_setup}): condensed requirements summaries, attributed hardware excerpts, and structured planning prompts achieve near-perfect first-pass validity (16/16 on PURE, 15/16 on ClaferMoo, and 15/16 on planning tasks), whereas unmodified, prose-heavy WildBench user prompts account for four of the six first-draft failures (12/16 first-pass valid).
Inspecting all six first-draft diagnostics reveals a sharp structural split: five failures occur at Tier~4 (unclosed or mismatched \texttt{<When>} and \texttt{<Item>} tags embedded inside long conditional Markdown lists) and one occurs at Tier~5 (excessive decimal precision in a pseudo-Boolean inequality on \texttt{T08}), whereas Tiers~1, 2, 3, and 6 record zero failures across all 64 open-ended drafts.
Even when inventing every decision domain and constraint from scratch, Neon avoids dead options, singleton numeric ranges, and unsatisfiable constraint sets, while the local validator catches residual body-tag nesting errors deterministically and resolves every case in one repair turn.

\paragraph{Feasible-Space Steering Versus Cross-Product Scaling.}
Left \texttt{unsteered}, Neon produces rich but widely dispersed design spaces whose feasible counts span more than two orders of magnitude across tasks depending on prompt complexity (\Cref{fig:eval_steering}(b)).
Appending a single sentence requesting $N \in \{25, 500, 10{,}000\}$ feasible configurations collapses that spread: feasible cardinality increases strictly monotonically across the $20\times$ target ladder on all 16 tasks, and every one of the 48 steered runs lands within a factor of two of its requested target.
Rather than naively matching the raw cross-product $|\Omega_{\times}|$ to $N$ or dropping constraints, Neon anticipates constraint shrinkage during internal chain-of-thought reasoning.
The model sizes $|\Omega_{\times}|$ roughly an order of magnitude above each target so that heavy constraint pruning leaves approximately $N$ surviving configurations.
To dial that feasible count down or up, Neon spends roughly half again as many internal reasoning tokens as \texttt{unsteered} drafting, coarsening numeric grids into short discrete lists, pinning selected ordering slots, and tightening budget thresholds for compact targets while adding independent choices for broad ones (approaching the lower edge of the $2\times$ band only on the most tightly coupled hardware-allocation task, \texttt{T08}).
Reasoning-capable models can thus internalize combinatorial pruning well enough that a single natural-language size cue steers exploration breadth reliably from a quick two-dozen-option review to a ten-thousand-state engineering space without iterative solver-in-the-loop tuning.

\paragraph{Emergent Primitive Composition and Near-Constant Scaling Cost.}
\Cref{fig:eval_steering}(a1--a2, c) show how Neon adjusts schema structure across target scales while keeping authoring cost weakly sensitive to combinatorial size.
To span a $400\times$ range in feasible cardinality from \texttt{target 25} to \texttt{target 10k}, Neon expands total decision count by roughly two-thirds primarily by adding categorical \texttt{select} forks, \texttt{boolean} toggles, and bounded numeric parameters, while holding constraint counts nearly steady and preserving a consistent pruning ratio.
Primitive selection also adapts naturally to the underlying corpus: \texttt{permutation} decisions appear in every unsteered software-requirements, sequencing, and WildBench specification, yet in only one of four ClaferMoo hardware BOMs where unordered component selection dominates, and drop slightly at \texttt{target 25} because even a four-item ordering consumes a substantial fraction of a 25-state budget.
Local strict validation and exact SAT model counting together require under a second per draft (less than 1\% of model generation latency), and expanding a steered document $400\times$ from 25 to 10{,}000 verified configurations raises mean token consumption by only 6.8\% ($+12.9\%$ relative to \texttt{unsteered} drafting due to combinatorial reasoning overhead), confirming that \mdo{} authoring cost scales primarily with specification prose rather than combinatorial solution count.

\paragraph{Methodological Notes.}
Four methodological details clarify the scope of these measurements.
First, each experimental cell executes a single run ($n = 1$) through a unified agent harness at its default sampling temperature rather than temperature zero, so borderline single-run thresholds (such as Carbon's 95.4\% versus 95\% pruning ratio on \texttt{T06}) reflect point observations rather than multi-seed averages.
Second, usage telemetry differs across model providers: the Gemini endpoint reports internal reasoning tokens separately from visible output, whereas the Claude endpoint folds reasoning tokens into completion totals and produces roughly 50\% higher input token counts on identical prompts, which should be kept in mind when comparing cross-family token totals in \Cref{fig:eval_authoring}(a1).
Third, the authoring guide's negative guardrails were refined from pilot diagnostics on the same 16-task pool, and three of the four open-ended categories supply condensed briefs, domain excerpts, or explicit budget targets alongside the unmodified WildBench user queries (\Cref{sec:eval_setup}).
Fourth, this automated evaluation focuses on initial closed-loop drafting and cardinality steering; multi-agent design-space handoffs and real-world open-source adoption are discussed as future work in \Cref{sec:conclusion}.

\section{Related Work}\label{sec:related_work}

\mdo{} builds directly on four established research threads: textual variability and feature-modeling languages such as Clafer~\cite{bak2016clafer,juodisius2019clafer} and the Universal Variability Language (UVL)~\cite{sundermann2021uvl,benavides2025uvl}, reactive and component-embedded Markdown ecosystems such as Observable~\cite{bostock2018observable}, Quarto~\cite{allaire2022quarto}, MDX~\cite{otander2018mdx}, and Idyll~\cite{conlen2018idyll}, constraint-backed configuration interfaces~\cite{felfernig2014configuration,thum2014featureide,franz2021configfix}, and verifier-coupled LLM workflows~\cite{kambhampati2024modulo,suh2024luminate}.
This paper introduces neither a faster satisfiability algorithm nor a replacement for industrial product-line workbenches.
Instead, as summarized in \Cref{tab:related_work}, \mdo{} adapts and combines ideas from these communities around three concrete design choices tailored to human--AI document authoring:
\begin{enumerate}
    \item \emph{Progressive cofactoring and source-preserving materialization back into plain \texttt{.md}} (\Cref{sec:convergence,sec:format_materialization}): compiling optionality out of the prose via exact character-offset splicing as decisions lock, rather than keeping documents permanently coupled to an external variability model or reactive runtime.
    \item \emph{Guided LLM authoring with local validation} (\Cref{sec:llm_authoring}): pairing upfront authoring guardrails with a deterministic, zero-dependency local validator that catches and repairs structural or pseudo-Boolean errors prior to user review.
    \item \emph{Decoupled advisory \texttt{confidence} weights versus hard Boolean and PB admissibility} (\Cref{sec:decision_primitives,sec:formalization}): surfacing normalized LLM preference weights inside inline Markdown controls while keeping feasibility governed exclusively by the constraint formula $\Phi$.
\end{enumerate}

\begin{table}[t]
\centering
\caption{Positioning \mdo{} relative to close prior art across representation medium, consistency and preference semantics, and final artifact lifecycle.}
\label{tab:related_work}
\small
\begin{tabularx}{\textwidth}{@{}>{\raggedright\arraybackslash}p{0.25\textwidth} >{\raggedright\arraybackslash}p{0.22\textwidth} >{\raggedright\arraybackslash}X >{\raggedright\arraybackslash}p{0.22\textwidth}@{}}
\toprule
\textbf{Prior-Art Family} & \textbf{Primary Medium} & \textbf{Consistency \& Preferences} & \textbf{End-State Artifact} \\
\midrule
Textual variability (Clafer, UVL, TVL)~\cite{classen2011tvl,bak2016clafer,benavides2025uvl} & Standalone variability DSL & Hard SAT, SMT, or CSP rules; numeric feature attributes & Persistent multi-product model \\
\addlinespace[3pt]
Reactive Markdown (Observable, Quarto, MDX)~\cite{otander2018mdx,bostock2018observable,allaire2022quarto} & Executable or JSX Markdown & Forward reactive dataflow; no backward domain pruning & Live notebook runtime or web bundle \\
\addlinespace[3pt]
Interactive configurators (FeatureIDE, ConfigFix)~\cite{thum2014featureide,franz2021configfix} & Dedicated GUI over feature database & Hard SAT/CSP propagation with minimal conflict repairs & Selected symbol assignment \\
\addlinespace[3pt]
Constrained decoding \& LLM-Modulo~\cite{willard2023efficient,kambhampati2024modulo} & Token grammar or external critic & Token-mask syntax or verifier loop toward one target & Single generated artifact or plan \\
\addlinespace[3pt]
LLM exploration UIs (Luminate, Selenite)~\cite{suh2024luminate,liu2024selenite} & Spatial canvas or matrix UI & Unconstrained LLM-generated dimension grids & Canvas state or regenerated prose \\
\midrule
\textbf{\mdo{} (this paper)} & \textbf{YAML + JSX Markdown (\texttt{.mdo})} & \textbf{DPLL+PB propagation; decoupled \texttt{confidence} weights} & \textbf{Plain \texttt{.md} via source-offset cofactoring} \\
\bottomrule
\end{tabularx}
\end{table}

\subsection{Feature Models and Textual Variability Languages}\label{sec:rw_feature_models}

Representing a family of valid designs through discrete choices and cross-cutting constraints originates in Feature-Oriented Domain Analysis (FODA)~\cite{kang1990foda} and software product line engineering (SPLE)~\cite{pohl2005software,apel2013feature}.
Foundational work by Batory~\cite{batory2005feature} and Benavides et al.~\cite{benavides2005automated,benavides2010automated} established the compilation of feature diagrams and attributed feature models into propositional and constraint satisfaction problems (CSP), while E{\'e}n and S{\"o}rensson~\cite{een2006translating} and Sheini and Sakallah~\cite{sheini2006pueblo} developed the SAT encodings and hybrid DPLL+PB propagation techniques that underlie modern pseudo-Boolean solvers~\cite{biere2021handbook}.
To move variability specifications out of graphical editors and into version-controlled text, languages such as TVL~\cite{classen2011tvl}, Clafer~\cite{bak2016clafer,juodisius2019clafer}, and UVL~\cite{sundermann2021uvl,benavides2025uvl,terbeek2025comparing} introduced concise textual grammars for feature hierarchies, numeric attributes, and cross-tree rules, including automated compilation of numerical feature constraints into propositional and pseudo-Boolean formulas~\cite{munoz2023transforming}.
Two concepts from this literature directly anticipate parts of \mdo{}: Czarnecki et al.~\cite{czarnecki2005formalizing} formalized \emph{staged configuration}, in which a feature model is specialized step by step across multiple decision stages, and K{\"a}stner et al.~\cite{kastner2011variability} studied variability-aware parsing of artifacts containing inline conditional compilation guards.

Clafer and UVL are strictly more expressive than \mdo{} for large-scale domain modeling: Clafer unifies feature modeling with object-oriented class hierarchies, clonable cardinalities, and relational constraints~\cite{bak2016clafer}, while UVL provides namespace modularity and language-level extensibility across thousands of product-line features~\cite{benavides2025uvl,terbeek2025comparing}.
\mdo{} deliberately trades away hierarchical types and relational navigation in favor of a flat namespace of discrete decisions embedded directly inside prose (\Cref{sec:format_decisions}).
In SPLE, a variability model is an enduring asset maintained alongside separate code or document templates so engineers can instantiate many distinct products over years.
In specification, planning, and editorial workflows with an LLM, variability is instead temporary scaffolding on the path to one agreed document.
Rather than maintaining a permanent external variability file, \mdo{} co-locates YAML decision declarations, inline controls, and \texttt{<When>} prose guards in one readable document, then applies guard cofactoring and exact source-offset splicing (\Cref{sec:convergence,sec:format_materialization}) to compile optionality out of the file until only plain \texttt{.md} remains.

\subsection{Literate Programming and Reactive Markdown Ecosystems}\label{sec:rw_reactive_markdown}

Interleaving human-readable exposition with structured formal elements traces back to Knuth's literate programming~\cite{knuth1984literate} and language-independent tools such as Ramsey's noweb~\cite{ramsey1994literate}.
Computational notebooks and scientific publishing systems, including Org-mode~\cite{schulte2012multilanguage}, Jupyter~\cite{kluyver2016jupyter,lau2020notebooks}, R~Markdown~\cite{xie2018rmarkdown}, and Quarto~\cite{allaire2022quarto}, brought executable code cells and parameterized document rendering into Markdown workflows.
On the web, MDX~\cite{otander2018mdx} standardized the embedding of JSX component tags inside CommonMark prose, while Idyll~\cite{conlen2018idyll} and Observable~\cite{bostock2018observable,perkel2021reactive} coupled inline prose controls (dropdowns, toggles, and numeric sliders) to reactive dataflow graphs so readers can explore parameterized explanations live.
\mdo{} adopts MDX's ergonomic convention of embedding lightweight JSX tags inside standard Markdown and borrows Idyll's and Observable's pattern of binding inline text widgets and live \texttt{<Value>} summaries to shared document state.

The key distinction lies in both evaluation semantics and artifact permanence.
Observable, Quarto, MDX, and Idyll execute forward, imperative or reactive dataflow: modifying an upstream parameter recomputes downstream expressions, yet downstream assertions cannot prune upstream widget domains, propagate logical implications, or prevent mutually incompatible combinations of choices.
\mdo{} replaces arbitrary Turing-complete code cells with declarative Boolean and PB constraints (\Cref{sec:formalization}), forfeiting general-purpose computation in exchange for multi-directional domain pruning, exact feasible numeric brackets (\Cref{sec:interval_bounds}), and decidable conflict attribution.
Furthermore, Rule et al.~\cite{rule2018exploration} observed a persistent tension in computational notebooks between exploratory branching and clean narrative explanation.
Whereas an MDX, Idyll, or Observable document requires an active JavaScript runtime or compiled web bundle to remain usable, \mdo{} resolves exploration directly into explanation: progressive materialization splices finalized choices into the original text at exact byte and character offsets, stripping tags and frontmatter to yield a runtime-free \texttt{.md} file suitable for standard Git review and archival.

\subsection{Constraint-Based Interfaces and Interactive Configuration}\label{sec:rw_constraint_uis}

Using declarative solvers to maintain interface consistency dates to Borning's ThingLab~\cite{borning1981thinglab} and linear arithmetic layout solvers such as Cassowary~\cite{borning1997solving,badros2001cassowary}, alongside optimization-based interface generators such as Supple~\cite{gajos2010supple}.
In interactive product and software configuration~\cite{felfernig2014configuration,falkner2020solver}, tools such as FeatureIDE~\cite{thum2014featureide}, Range Fixes~\cite{xiong2015range}, and ConfigFix~\cite{franz2021configfix} pair SAT, SMT, or CSP engines with graphical checklists to guide users through complex dependency spaces, often computing minimal conflict explanations via QuickXPlain~\cite{junker2004quickxplain} or synthesizing multi-variable repair patches when selections collide.
Backtrack-free interactive configuration~\cite{hadzic2004fast} precompiles the solution space so that every option still offered to the user extends to a valid product; \mdo{}'s pruned options, implied choices, and lock guards pursue the same guarantee, but solve on demand, which suffices at the scale of LLM-authored documents.

Dedicated configurators such as ConfigFix scale conflict diagnosis and automated repair to tens of thousands of Linux kernel symbols~\cite{franz2021configfix}, far beyond the scale targeted by \mdo{}'s lightweight embedded solver.
Conversely, those systems operate over structured symbol tables rather than narrative prose, and their treatment of soft preferences differs fundamentally from \mdo{}.
Constraint hierarchies in Cassowary~\cite{badros2001cassowary} and weighted soft constraints in optimization-based configurators fold preferences into the solver objective so soft weights actively drive variable assignments.
When an LLM drafts a design space, blending soft model guesses into the constraint solver is hazardous: tentative model preferences can silently resolve open choices or obscure genuine trade-offs.
\mdo{} therefore enforces a strict separation between advisory \texttt{confidence} weights and hard admissibility (\Cref{sec:decision_primitives}).
Normalized confidence weights appear inline inside dropdown pills and option hover cards as transparent, non-binding recommendations from the authoring LLM, whereas $\Phi$ encodes only hard Boolean and PB validity rules, and lock guards verify joint satisfiability before any selection becomes permanent (\Cref{sec:solving}).

\subsection{LLM Design-Space Exploration, Structured Decoding, and Verifier Loops}\label{sec:rw_llm_exploration}

Recent work has sought to curb premature commitment and structural errors in LLM outputs from three angles: constrained decoding, symbolic reasoning loops, and interactive exploration interfaces.

First, grammar- and parser-guided decoding systems such as PICARD~\cite{scholak2021picard}, LMQL~\cite{beurerkellner2023prompting}, Outlines~\cite{willard2023efficient}, and grammar-constrained decoding~\cite{geng2023grammar} mask invalid tokens during autoregressive generation so outputs conform to context-free grammars or regular schemas.
Token masking guarantees surface syntax when logit access is available, yet it cannot readily enforce cross-document semantic invariants (such as attribute totality, global PB satisfiability, or non-contradictory lock prefixes) across hosted black-box LLMs.

Second, deliberate search frameworks such as Tree of Thoughts~\cite{yao2023tree} and Graph of Thoughts~\cite{besta2024graph} branch over intermediate reasoning states, while neuro-symbolic pipelines such as Logic-LM~\cite{pan2023logiclm} and SatLM~\cite{ye2023satlm} translate natural-language problems into symbolic specifications solved by external theorem provers or SAT solvers.
Closer to \mdo{}'s authoring step, NL4Opt~\cite{ramamonjison2023nl4opt} and Holy Grail 2.0~\cite{tsouros2023holygrail} task LLMs with formulating optimization and constraint models from natural-language descriptions and evaluate them against reference formulations; \mdo{} instead asks the LLM to externalize an open design space for human exploration and verifies structural validity and satisfiability rather than equivalence to a reference model.
Related tool-critique architectures, notably CRITIC~\cite{gou2024critic} and Kambhampati et al.'s LLM-Modulo framework~\cite{kambhampati2024modulo}, argue that LLMs cannot reliably plan or verify by themselves, but serve effectively as candidate generators coupled to sound external verifiers in generate--test--repair loops.
\mdo{} adapts the LLM-Modulo pattern to collaborative document authoring (\Cref{sec:llm_authoring}): rather than searching internally for a single answer, the LLM externalizes a constrained design space as a \texttt{.mdo} file under a compact authoring guide, with a zero-dependency local validator catching any remaining schema or $K_3$ satisfiability errors.

Third, human--AI interaction systems have introduced visual interfaces to help users inspect and steer LLM-generated alternatives, including node-link response diagrams in Graphologue~\cite{jiang2023graphologue}, direct-manipulation prompt editing in DirectGPT~\cite{masson2024directgpt}, criteria-by-option sensemaking overviews in Selenite~\cite{liu2024selenite}, and dimensional design-space canvases in Luminate~\cite{suh2024luminate}.
Luminate and Selenite demonstrate the clear cognitive value of eliciting explicit design dimensions and options from an LLM prior to committing to one output.
However, canvas and matrix interfaces treat generated dimensions as unconstrained Cartesian grids and rely on fresh LLM inference calls to synthesize or update artifacts when a user combines options.
\mdo{} complements these exploratory interfaces by encoding both the option dimensions and their formal Boolean/PB compatibility rules directly inside a portable Markdown file: once validated, users explore implied choices, tighten numeric budgets, and progressively materialize a verified \texttt{.md} document locally in well under a second without LLM calls.

\section{Concluding Remarks and Future Work}\label{sec:conclusion}

Autoregressive drafting in plain Markdown pushes LLMs to commit prematurely to a single implicit path, whereas static option lists and sequential clarifying interviews leave coupled trade-offs unverified.
To address this gap, this paper presented \mdo{}, a document format (\texttt{.mdo} and \texttt{.opt.md}), solver-backed exploration interface, and closed-loop authoring workflow that embeds constrained design spaces inside readable Markdown.
In \mdo{}, narrative prose interleaves categorical, Boolean, bounded numeric, and ordering decisions with conditional text sections and live numerical summaries.
Declarative Boolean and pseudo-Boolean (PB) constraints enforce cross-cutting compatibility rules and resource budgets while keeping model recommendations strictly separate from hard feasibility.
A bundled local solver evaluates these rules in well under a second without LLM round-trips, using unit and bound propagation to surface implied choices, narrow valid ranges, and explain conflicts.
As users explore trade-offs and settle verified choices in any order, progressive materialization simplifies remaining conditions and folds chosen prose into place until a plain \texttt{.md} document remains.

More broadly, the findings demonstrate that modern LLMs, paired with upfront authoring guidance and a fast local validator, can reliably map out structured design spaces rather than generating a single fixed answer.
Models can synthesize coupled options and constraints from open-ended prompts and adjust the size of the feasible space to match the scope of a task.
Externalizing an explicit, solver-checked design space opens new opportunities for interacting with LLMs beyond one-shot text generation and sequential conversational prompting.
Instead of steering an LLM through repeated chat turns as hidden dependencies surface, users receive a verifiable map of the decision landscape upfront and navigate trade-offs locally at their own pace.

\subsection{Future Work}

Three directions for future work extend \mdo{} across constraint expressiveness, agent-to-agent communication, and real-world adoption.
First, coupling the format to lightweight satisfiability modulo theories (SMT) solvers~\cite{biere2021handbook} can extend numeric decisions and derived summaries beyond discrete grids and linear PB inequalities to continuous real-valued domains and non-linear engineering formulas.
Expanding decision primitives beyond fixed-set permutations to $k$-of-$n$ subset selection, partial orderings over optional items, and cross-file imports would likewise let modular design spaces span multi-document repositories.
During step-by-step partial materialization, symbolic PB projection could further simplify multi-variable budgets as individual choices settle rather than retaining them until every participating variable resolves.

Second, beyond human--AI exploration, \mdo{} can serve as a structured communication format for passing design spaces directly between AI agents.
In conventional multi-agent workflows, an upstream planning agent hands off a single plain-Markdown draft, forcing downstream agents to inherit premature commitments or renegotiate coupled choices through unstructured text.
Exchanging an \mdo{} document instead lets an upstream agent transmit the full set of feasible options and constraints, which downstream specialist agents can refine, constrain further, or partially materialize.
Deterministic validation and solver queries, including exact model counting, minimal conflict repairs~\cite{junker2004quickxplain,franz2021configfix}, and Pareto-front filtering~\cite{murashkin2013visualization}, can maintain joint consistency across agent handoffs before surfacing any remaining choices to a user.

Third, beyond automated authoring benchmarks, \mdo{} needs to be explored in day-to-day practice.
Rather than relying on controlled laboratory user studies, releasing the format and toolchain as open-source software makes it possible to observe whether and how \mdo{} is adopted in real workflows.
Practical usage across technical specifications, editorial drafting, and agent pipelines will clarify where structured design spaces earn their overhead and where simpler interactions suffice.

\clearpage
\appendix
\section{Per-Task Controlled Authoring Breakdown}\label{app:per_task_bars}

To complement the aggregated trends in \Cref{fig:eval_authoring}, \Cref{fig:eval_authoring_bars_a,fig:eval_authoring_bars_b} present the complete per-task, per-model, and per-condition breakdown across all four curated plain-Markdown data sheets (\texttt{T01}, \texttt{T06}, \texttt{T11}, and \texttt{T16}).
Each row preserves exact input versus output and thinking token splits, initial ($t_0$) versus repair ($t_1$) wall-clock latency, failed validation tiers, design-space cross-product and feasible counts, pruning ratios, and compliance with the nine two-sided complexity bounds.


\newcommand{\mdoTinyRowFont}{\fontsize{5.8}{6.8}\selectfont}
\newcommand{\mdoTinyModelFont}{\fontsize{6.0}{7.0}\selectfont\bfseries}

\pgfplotsset{
    mdoBarAxis/.style={
        xbar stacked,
        scale only axis=true,
        height=6.0cm,
        ymin=-0.1,
        ymax=28.6,
        bar width=3.3pt,
        axis line style={draw=black, line width=0.5pt},
        xtick align=outside,
        tick style={draw=black, line width=0.4pt},
        tick label style={font=\scriptsize},
        xlabel style={font=\footnotesize},
        title style={font=\footnotesize\bfseries, yshift=-1pt},
        xmajorgrids=true,
        grid style={dashed, black!20},
        enlarge y limits=false,
        clip=false
    },
    mdoOverlayAxis/.style={
        scale only axis=true,
        height=6.0cm,
        ymin=-0.1,
        ymax=28.6,
        hide axis,
        clip=false
    },
    mdoMetaAxis/.style={
        scale only axis=true,
        width=5.45cm,
        height=6.0cm,
        xmin=0,
        xmax=100,
        ymin=-0.1,
        ymax=28.6,
        axis line style={draw=black, line width=0.5pt},
        xtick=\empty,
        ytick=\empty,
        xlabel style={font=\footnotesize},
        title style={font=\footnotesize\bfseries, yshift=-1pt},
        clip=false
    }
}

\newcommand{\mdoFlushTaskRow}[8]{%
\begin{axis}[
    mdoBarAxis,
    name=#1Tok,
    #4,
    width=3.35cm,
    xmin=0,
    xmax=152,
    xtick={0,25,50,75,100},
    ytick={27.8,26.8,25.8,24.8,23.8,22.1,21.1,20.1,19.1,18.1,16.4,15.4,14.4,13.4,12.4,10.7,9.7,8.7,7.7,6.7,5,4,3,2,1},
    yticklabels={%
        \texttt{md},low (BASIC),low (SKILL),high (BASIC),high (SKILL),%
        \texttt{md},low (BASIC),low (SKILL),high (BASIC),high (SKILL),%
        \texttt{md},low (BASIC),low (SKILL),high (BASIC),high (SKILL),%
        \texttt{md},low (BASIC),low (SKILL),high (BASIC),high (SKILL),%
        \texttt{md},low (BASIC),low (SKILL),high (BASIC),high (SKILL)%
    },
    yticklabel style={font=\mdoTinyRowFont, anchor=east},
    extra y ticks={25.8,20.1,14.4,8.7,3.0},
    extra y tick labels={Carbon,Neon,Hydrogen,Opus,Sonnet},
    extra y tick style={
        tick style={draw=none},
        grid=none,
        yticklabel style={xshift=-18.5mm, rotate=90, anchor=south, font=\mdoTinyModelFont}
    },
    #5
]
\draw[black!30, line width=0.4pt] (axis cs:0,22.95) -- (axis cs:152,22.95);
\draw[black!30, line width=0.4pt] (axis cs:0,17.25) -- (axis cs:152,17.25);
\draw[black!50, line width=0.55pt] (axis cs:0,11.55) -- (axis cs:152,11.55);
\draw[black!30, line width=0.4pt] (axis cs:0,5.85) -- (axis cs:152,5.85);
\addplot[draw=black, fill=white, line width=0.45pt]
    table[col sep=tab, x=in_k, y=y] {#2};
\addplot[draw=black, fill=black!48, line width=0.45pt]
    table[col sep=tab, x=out_k, y=y] {#2};
\end{axis}
\node[rotate=90, anchor=south, font=\footnotesize\bfseries]
    at ([xshift=-23.0mm]#1Tok.west) {\texttt{#3}};

\begin{axis}[
    mdoOverlayAxis,
    at={(#1Tok.south west)},
    anchor=south west,
    width=3.35cm,
    xmin=0,
    xmax=152
]
\addplot[
    only marks,
    mark=none,
    visualization depends on={value \thisrow{tok_lbl} \as \mdotoklbl},
    nodes near coords={\mdotoklbl},
    every node near coord/.append style={font=\mdoTinyRowFont, anchor=west, xshift=1.8pt, inner sep=0pt, text=black}
]
    table[col sep=tab, x=tot_k, y=y] {#2};
\end{axis}

\begin{axis}[
    mdoBarAxis,
    name=#1Wall,
    at={(#1Tok.south east)},
    anchor=south west,
    xshift=0pt,
    width=3.85cm,
    xmin=0,
    xmax=1040,
    xtick={0,200,400,600},
    ytick={27.8,26.8,25.8,24.8,23.8,22.1,21.1,20.1,19.1,18.1,16.4,15.4,14.4,13.4,12.4,10.7,9.7,8.7,7.7,6.7,5,4,3,2,1},
    yticklabels={},
    ytick style={draw=none},
    #6
]
\draw[black!30, line width=0.4pt] (axis cs:0,22.95) -- (axis cs:1040,22.95);
\draw[black!30, line width=0.4pt] (axis cs:0,17.25) -- (axis cs:1040,17.25);
\draw[black!50, line width=0.55pt] (axis cs:0,11.55) -- (axis cs:1040,11.55);
\draw[black!30, line width=0.4pt] (axis cs:0,5.85) -- (axis cs:1040,5.85);
\addplot[draw=black, fill=black!20, line width=0.45pt]
    table[col sep=tab, x=wall_t0, y=y] {#2};
\addplot[draw=black, pattern=north east lines, pattern color=black, line width=0.45pt]
    table[col sep=tab, x=wall_t1, y=y] {#2};
\end{axis}

\begin{axis}[
    mdoOverlayAxis,
    at={(#1Wall.south west)},
    anchor=south west,
    width=3.85cm,
    xmin=0,
    xmax=1040
]
\addplot[
    only marks,
    mark=none,
    visualization depends on={value \thisrow{wall_lbl} \as \mdowalllbl},
    nodes near coords={\mdowalllbl},
    every node near coord/.append style={font=\mdoTinyRowFont, anchor=west, xshift=1.8pt, inner sep=0pt, text=black}
]
    table[col sep=tab, x=wall_tot, y=y] {#2};
\end{axis}

\begin{axis}[
    mdoMetaAxis,
    name=#1Meta,
    at={(#1Wall.south east)},
    anchor=south west,
    xshift=0pt,
    #7
]
\draw[black!30, line width=0.4pt] (axis cs:0,22.95) -- (axis cs:100,22.95);
\draw[black!30, line width=0.4pt] (axis cs:0,17.25) -- (axis cs:100,17.25);
\draw[black!50, line width=0.55pt] (axis cs:0,11.55) -- (axis cs:100,11.55);
\draw[black!30, line width=0.4pt] (axis cs:0,5.85) -- (axis cs:100,5.85);
\draw[black!18, line width=0.35pt] (axis cs:23.5,0.2) -- (axis cs:23.5,28.6);
\draw[black!18, line width=0.35pt] (axis cs:41.5,0.2) -- (axis cs:41.5,28.6);
\draw[black!18, line width=0.35pt] (axis cs:64.0,0.2) -- (axis cs:64.0,28.6);

\addplot[
    only marks,
    mark=none,
    visualization depends on={value \thisrow{cp_lbl} \as \mdocplbl},
    nodes near coords={\mdocplbl},
    every node near coord/.append style={font=\mdoTinyRowFont, anchor=east, inner sep=0pt, text=black}
]
    table[col sep=tab, x expr=22.0, y=y] {#2};

\addplot[
    only marks,
    mark=none,
    visualization depends on={value \thisrow{feas_lbl} \as \mdofeaslbl},
    nodes near coords={\mdofeaslbl},
    every node near coord/.append style={font=\mdoTinyRowFont, anchor=east, inner sep=0pt, text=black}
]
    table[col sep=tab, x expr=40.0, y=y] {#2};

\addplot[
    only marks,
    mark=none,
    visualization depends on={value \thisrow{pruned_lbl} \as \mdoprunlbl},
    nodes near coords={\mdoprunlbl},
    every node near coord/.append style={font=\mdoTinyRowFont, anchor=east, inner sep=0pt, text=black}
]
    table[col sep=tab, x expr=62.5, y=y] {#2};

\addplot[
    only marks,
    mark=none,
    visualization depends on={value \thisrow{bounds_lbl} \as \mdobndlbl},
    nodes near coords={\mdobndlbl},
    every node near coord/.append style={font=\mdoTinyRowFont, anchor=west, inner sep=0pt, text=black}
]
    table[col sep=tab, x expr=65.8, y=y] {#2};

\ifnum#8=1
    \node[anchor=south, font=\footnotesize\bfseries, yshift=4pt, inner sep=0pt] at (axis cs:11.8,28.6) {$|\Omega_{\times}|$};
    \node[anchor=south, font=\footnotesize\bfseries, yshift=4pt, inner sep=0pt] at (axis cs:32.5,28.6) {Feas};
    \node[anchor=south, font=\footnotesize\bfseries, yshift=4pt, inner sep=0pt] at (axis cs:52.8,28.6) {Pruned};
    \node[anchor=south west, font=\footnotesize\bfseries, yshift=4pt, inner sep=0pt] at (axis cs:65.8,28.6) {Bounds};
\fi
\end{axis}
}

\newcommand{\mdoEvalLegendBar}{%
\begin{tikzpicture}[font=\footnotesize]
\matrix[column sep=8pt, row sep=0pt, ampersand replacement=\&] {
    \node[draw=black, fill=white, minimum width=10pt, minimum height=6pt, inner sep=0pt] {}; \&
    \node[inner sep=0pt, anchor=west] {Input tokens}; \&
    \node[draw=black, fill=black!48, minimum width=10pt, minimum height=6pt, inner sep=0pt] {}; \&
    \node[inner sep=0pt, anchor=west] {Output + thinking tokens}; \&
    \node[draw=black, fill=black!20, minimum width=10pt, minimum height=6pt, inner sep=0pt] {}; \&
    \node[inner sep=0pt, anchor=west] {Wall time ($t_0$)}; \&
    \node[draw=black, pattern=north east lines, pattern color=black, minimum width=10pt, minimum height=6pt, inner sep=0pt] {}; \&
    \node[inner sep=0pt, anchor=west] {Repair turn ($t_1$--$t_2$)}; \\
};
\end{tikzpicture}%
}

\begin{figure}[!ht]
\centering
\mdoEvalLegendBar

\vspace{4pt}
\begin{tikzpicture}[font=\normalsize]
\mdoFlushTaskRow{top}{figures/data/eval-T01.txt}{T01}{}{%
    xtick pos=top, xtick style={draw=none}, xticklabels={}, title={Tokens (In + Out)}%
}{%
    xtick pos=top, xtick style={draw=none}, xticklabels={}, title={Wall Time ($t_0$ + $t_1$)}%
}{%
    title={}%
}{1}
\mdoFlushTaskRow{bot}{figures/data/eval-T06.txt}{T06}{%
    at={(topTok.south west)}, anchor=north west, yshift=0pt%
}{%
    xtick pos=bottom, xlabel={Total Tokens (k)}%
}{%
    xtick pos=bottom, xlabel={Wall Time (s)}%
}{%
    xlabel={Design Space \& Contract Bounds}%
}{0}
\draw[black, line width=1.0pt] (topTok.south west) -- (topMeta.south east);
\end{tikzpicture}

\caption{Controlled data-sheet authoring comparison on \texttt{T01} (THEMAS building energy, PURE; top) and \texttt{T06} (mobile device hardware BOM, ClaferMoo; bottom) across five models (Gemini~4 Carbon, Neon, and Hydrogen, alongside Claude~5.5 Opus and Sonnet) and five conditions (\texttt{md} baseline, and \texttt{low}/\texttt{high} under \texttt{BASIC} surface grammar versus \texttt{SKILL} authoring guide). Left columns stack input and output+thinking tokens; center columns stack initial ($t_0$) and hatched repair ($t_1$--$t_2$) wall time annotated with the initial failed tier (\textbf{T1}:~envelope, \textbf{T2}:~YAML syntax, \textbf{T3}:~schema, \textbf{T4}:~body tags, \textbf{T5}:~expressions, \textbf{T6}:~SAT/viability); right columns report cross-product size $|\Omega_{\times}|$, feasible count $|\mathcal{S}(\Phi)|$, pruning ratio, and compliance with the 9 two-sided complexity bounds (\textbf{FAIL} marks non-convergence after $r \le 2$ repairs; bold fractions mark bound violations: D:~decisions, C:~constraints, $\Omega$:~cross-product, F:~feasible, P:~pruned\%, Wh:~\texttt{<When>}, V:~\texttt{<Value>}, W:~body words, Pr:~primitives).}
\label{fig:eval_authoring_bars_a}
\end{figure}

\begin{figure}[!p]
\centering
\mdoEvalLegendBar

\vspace{4pt}
\begin{tikzpicture}[font=\normalsize]
\mdoFlushTaskRow{top}{figures/data/eval-T11.txt}{T11}{}{%
    xtick pos=top, xtick style={draw=none}, xticklabels={}, title={Tokens (In + Out)}%
}{%
    xtick pos=top, xtick style={draw=none}, xticklabels={}, title={Wall Time ($t_0$ + $t_1$)}%
}{%
    title={}%
}{1}
\mdoFlushTaskRow{bot}{figures/data/eval-T16.txt}{T16}{%
    at={(topTok.south west)}, anchor=north west, yshift=0pt%
}{%
    xtick pos=bottom, xlabel={Total Tokens (k)}%
}{%
    xtick pos=bottom, xlabel={Wall Time (s)}%
}{%
    xlabel={Design Space \& Contract Bounds}%
}{0}
\draw[black, line width=1.0pt] (topTok.south west) -- (topMeta.south east);
\end{tikzpicture}

\caption{Controlled data-sheet authoring comparison on \texttt{T11} (3-day Las Vegas \$1{,}300 itinerary, TravelPlanner; top) and \texttt{T16} (6-day equipment-free home hypertrophy plan, WildBench; bottom) under the same flush layout, shared axes, tier codes (\textbf{T1}--\textbf{T6}), and 9-check complexity-bound codes as \Cref{fig:eval_authoring_bars_a}. Across all four tasks and five models (100 runs), \texttt{SKILL} raises first-pass strict validity from 23/40 (57.5\%) under \texttt{BASIC} to 40/40 (100\%), eliminates every repair bar, and cuts mean total tokens by 22.3\%.}
\label{fig:eval_authoring_bars_b}
\end{figure}

\clearpage
\section{Per-Task Cardinality Steering Breakdown}\label{app:steering_bars}

\Cref{fig:eval_steering_bars_a,fig:eval_steering_bars_b} report the complete per-task, per-condition token usage, wall-clock latency, design-space cross-product $|\Omega_{\times}|$, SAT-feasible count $|\mathcal{S}(\Phi)|$, pruning ratio, target ratio $|\mathcal{S}|/N$, and decision/constraint counts $|V|/|C|$ across all 16 raw benchmark tasks (\texttt{T01}--\texttt{T16}, 64 runs total), following the same monochrome flush-matrix layout as \Cref{fig:eval_authoring_bars_a,fig:eval_authoring_bars_b}.


\pgfplotsset{
    mdoSteerBarAxis/.style={
        xbar stacked,
        scale only axis=true,
        height=6.25cm,
        ymin=-0.1,
        ymax=18.75,
        bar width=5.8pt,
        axis line style={draw=black, line width=0.5pt},
        xtick align=outside,
        tick style={draw=black, line width=0.4pt},
        tick label style={font=\footnotesize},
        xlabel style={font=\footnotesize},
        title style={font=\footnotesize\bfseries, yshift=-1pt},
        xmajorgrids=true,
        grid style={dashed, black!20},
        enlarge y limits=false,
        clip=false
    },
    mdoSteerOverlayAxis/.style={
        scale only axis=true,
        height=6.25cm,
        ymin=-0.1,
        ymax=18.75,
        hide axis,
        clip=false
    },
    mdoSteerMetaAxis/.style={
        scale only axis=true,
        width=5.85cm,
        height=6.25cm,
        xmin=0,
        xmax=100,
        ymin=-0.1,
        ymax=18.75,
        axis line style={draw=black, line width=0.5pt},
        xtick=\empty,
        ytick=\empty,
        xlabel style={font=\footnotesize},
        title style={font=\footnotesize\bfseries, yshift=-1pt},
        clip=false
    }
}

\newcommand{\mdoSteerStratumBlock}[9]{%
\begin{axis}[
    mdoSteerBarAxis,
    name=#1Tok,
    #5,
    width=3.25cm,
    xmin=0,
    xmax=72,
    xtick={0,20,40,60},
    ytick={17.95,16.95,15.95,14.95,13.30,12.30,11.30,10.30,8.65,7.65,6.65,5.65,4.00,3.00,2.00,1.00},
    yticklabels={%
        unsteered,target 25,target 500,target 10k,%
        unsteered,target 25,target 500,target 10k,%
        unsteered,target 25,target 500,target 10k,%
        unsteered,target 25,target 500,target 10k%
    },
    yticklabel style={font=\footnotesize, anchor=east},
    extra y ticks={16.45,11.80,7.15,2.50},
    extra y tick labels={#4},
    extra y tick style={
        tick style={draw=none},
        grid=none,
        yticklabel style={xshift=-18.8mm, font=\footnotesize\bfseries\ttfamily, anchor=east}
    },
    #6
]
\draw[black!30, line width=0.4pt] (axis cs:0,14.125) -- (axis cs:72,14.125);
\draw[black!30, line width=0.4pt] (axis cs:0,9.475) -- (axis cs:72,9.475);
\draw[black!30, line width=0.4pt] (axis cs:0,4.825) -- (axis cs:72,4.825);
\addplot[draw=black, fill=white, line width=0.45pt]
    table[col sep=tab, x=in_k, y=y] {#2};
\addplot[draw=black, fill=black!48, line width=0.45pt]
    table[col sep=tab, x=out_k, y=y] {#2};
\end{axis}
\node[rotate=90, anchor=south, font=\footnotesize\bfseries]
    at ([xshift=-26.8mm]#1Tok.west) {#3};

\begin{axis}[
    mdoSteerOverlayAxis,
    at={(#1Tok.south west)},
    anchor=south west,
    width=3.25cm,
    xmin=0,
    xmax=72
]
\addplot[
    only marks,
    mark=none,
    visualization depends on={value \thisrow{tok_lbl} \as \mdostoklbl},
    nodes near coords={\mdostoklbl},
    every node near coord/.append style={font=\footnotesize, anchor=west, xshift=1.8pt, inner sep=0pt, text=black}
]
    table[col sep=tab, x=tot_k, y=y] {#2};
\end{axis}

\begin{axis}[
    mdoSteerBarAxis,
    name=#1Wall,
    at={(#1Tok.south east)},
    anchor=south west,
    xshift=0pt,
    width=3.55cm,
    xmin=0,
    xmax=360,
    xtick={0,100,200,300},
    ytick={17.95,16.95,15.95,14.95,13.30,12.30,11.30,10.30,8.65,7.65,6.65,5.65,4.00,3.00,2.00,1.00},
    yticklabels={},
    ytick style={draw=none},
    #7
]
\draw[black!30, line width=0.4pt] (axis cs:0,14.125) -- (axis cs:360,14.125);
\draw[black!30, line width=0.4pt] (axis cs:0,9.475) -- (axis cs:360,9.475);
\draw[black!30, line width=0.4pt] (axis cs:0,4.825) -- (axis cs:360,4.825);
\addplot[draw=black, fill=black!20, line width=0.45pt]
    table[col sep=tab, x=wall_t0, y=y] {#2};
\addplot[draw=black, pattern=north east lines, pattern color=black, line width=0.45pt]
    table[col sep=tab, x=wall_t1, y=y] {#2};
\end{axis}

\begin{axis}[
    mdoSteerOverlayAxis,
    at={(#1Wall.south west)},
    anchor=south west,
    width=3.55cm,
    xmin=0,
    xmax=360
]
\addplot[
    only marks,
    mark=none,
    visualization depends on={value \thisrow{wall_lbl} \as \mdoswalllbl},
    nodes near coords={\mdoswalllbl},
    every node near coord/.append style={font=\footnotesize, anchor=west, xshift=1.8pt, inner sep=0pt, text=black}
]
    table[col sep=tab, x=wall_tot, y=y] {#2};
\end{axis}

\begin{axis}[
    mdoSteerMetaAxis,
    name=#1Meta,
    at={(#1Wall.south east)},
    anchor=south west,
    xshift=0pt,
    #8
]
\draw[black!30, line width=0.4pt] (axis cs:0,14.125) -- (axis cs:100,14.125);
\draw[black!30, line width=0.4pt] (axis cs:0,9.475) -- (axis cs:100,9.475);
\draw[black!30, line width=0.4pt] (axis cs:0,4.825) -- (axis cs:100,4.825);
\draw[black!18, line width=0.35pt] (axis cs:24.0,0.2) -- (axis cs:24.0,18.75);
\draw[black!18, line width=0.35pt] (axis cs:43.5,0.2) -- (axis cs:43.5,18.75);
\draw[black!18, line width=0.35pt] (axis cs:63.0,0.2) -- (axis cs:63.0,18.75);
\draw[black!18, line width=0.35pt] (axis cs:81.5,0.2) -- (axis cs:81.5,18.75);

\addplot[
    only marks,
    mark=none,
    visualization depends on={value \thisrow{cp_lbl} \as \mdoscplbl},
    nodes near coords={\mdoscplbl},
    every node near coord/.append style={font=\footnotesize, anchor=east, inner sep=0pt, text=black}
]
    table[col sep=tab, x expr=22.5, y=y] {#2};

\addplot[
    only marks,
    mark=none,
    visualization depends on={value \thisrow{feas_lbl} \as \mdosfeaslbl},
    nodes near coords={\mdosfeaslbl},
    every node near coord/.append style={font=\footnotesize, anchor=east, inner sep=0pt, text=black}
]
    table[col sep=tab, x expr=42.0, y=y] {#2};

\addplot[
    only marks,
    mark=none,
    visualization depends on={value \thisrow{pruned_lbl} \as \mdosprunlbl},
    nodes near coords={\mdosprunlbl},
    every node near coord/.append style={font=\footnotesize, anchor=east, inner sep=0pt, text=black}
]
    table[col sep=tab, x expr=61.5, y=y] {#2};

\addplot[
    only marks,
    mark=none,
    visualization depends on={value \thisrow{ratio_lbl} \as \mdosratlbl},
    nodes near coords={\mdosratlbl},
    every node near coord/.append style={font=\footnotesize, anchor=east, inner sep=0pt, text=black}
]
    table[col sep=tab, x expr=80.0, y=y] {#2};

\addplot[
    only marks,
    mark=none,
    visualization depends on={value \thisrow{vc_lbl} \as \mdosvclbl},
    nodes near coords={\mdosvclbl},
    every node near coord/.append style={font=\footnotesize, anchor=east, inner sep=0pt, text=black}
]
    table[col sep=tab, x expr=98.2, y=y] {#2};

\ifnum#9=1
    \node[anchor=south, font=\footnotesize\bfseries, yshift=4pt, inner sep=0pt] at (axis cs:12.0,18.75) {$|\Omega_{\times}|$};
    \node[anchor=south, font=\footnotesize\bfseries, yshift=4pt, inner sep=0pt] at (axis cs:33.8,18.75) {Feas};
    \node[anchor=south, font=\footnotesize\bfseries, yshift=4pt, inner sep=0pt] at (axis cs:53.2,18.75) {Pruned};
    \node[anchor=south, font=\footnotesize\bfseries, yshift=4pt, inner sep=0pt] at (axis cs:72.2,18.75) {$|\mathcal{S}|/N$};
    \node[anchor=south, font=\footnotesize\bfseries, yshift=4pt, inner sep=0pt] at (axis cs:90.8,18.75) {$|V|/|C|$};
\fi
\end{axis}
}

\begin{figure}[!ht]
\centering
\mdoEvalLegendBar

\vspace{6pt}
\begin{tikzpicture}[font=\normalsize]
\mdoSteerStratumBlock{top}{figures/data/steering-stratum-pure.txt}{PURE}{T01,T02,T03,T04}{}{%
    xtick pos=top, xtick style={draw=none}, xticklabels={}, title={Tokens (In + Out)}%
}{%
    xtick pos=top, xtick style={draw=none}, xticklabels={}, title={Wall Time ($t_0$ + $t_1$)}%
}{%
    title={}%
}{1}
\mdoSteerStratumBlock{bot}{figures/data/steering-stratum-clafermoo.txt}{ClaferMoo}{T05,T06,T07,T08}{%
    at={(topTok.south west)}, anchor=north west, yshift=0pt%
}{%
    xtick pos=bottom, xlabel={Total Tokens (k)}%
}{%
    xtick pos=bottom, xlabel={Wall Time (s)}%
}{%
    xlabel={Design Space \& Target Calibration}%
}{0}
\draw[black, line width=1.0pt] (topTok.south west) -- (topMeta.south east);
\end{tikzpicture}

\caption{Open-ended authoring and cardinality steering breakdown for the PURE software-requirements category (\texttt{T01}--\texttt{T04}; top) and the ClaferMoo attributed hardware BOM category (\texttt{T05}--\texttt{T08}; bottom) using Gemini~4 Neon with the authoring guide across four conditions (\texttt{unsteered} and target feasible sizes $N \in \{25, 500, 10{,}000\}$; 32 runs shown). Columns match \Cref{fig:eval_authoring_bars_a}: stacked input and output+thinking tokens (left), initial ($t_0$) and hatched repair ($t_1$) wall time annotated with the failed validation tier (center), and exact cross-product $|\Omega_{\times}|$, SAT-feasible count $|\mathcal{S}(\Phi)|$, pruning ratio, target ratio $|\mathcal{S}|/N$, and decision/constraint counts $|V|/|C|$ (right).}
\label{fig:eval_steering_bars_a}
\end{figure}

\begin{figure}[!p]
\centering
\mdoEvalLegendBar

\vspace{6pt}
\begin{tikzpicture}[font=\normalsize]
\mdoSteerStratumBlock{top}{figures/data/steering-stratum-planning.txt}{Planning}{T09,T10,T11,T12}{}{%
    xtick pos=top, xtick style={draw=none}, xticklabels={}, title={Tokens (In + Out)}%
}{%
    xtick pos=top, xtick style={draw=none}, xticklabels={}, title={Wall Time ($t_0$ + $t_1$)}%
}{%
    title={}%
}{1}
\mdoSteerStratumBlock{bot}{figures/data/steering-stratum-wildbench.txt}{WildBench}{T13,T14,T15,T16}{%
    at={(topTok.south west)}, anchor=north west, yshift=0pt%
}{%
    xtick pos=bottom, xlabel={Total Tokens (k)}%
}{%
    xtick pos=bottom, xlabel={Wall Time (s)}%
}{%
    xlabel={Design Space \& Target Calibration}%
}{0}
\draw[black, line width=1.0pt] (topTok.south west) -- (topMeta.south east);
\end{tikzpicture}

\caption{Open-ended authoring and cardinality steering breakdown for the NATURAL PLAN / TravelPlanner sequencing category (\texttt{T09}--\texttt{T12}; top) and the WildBench real-world prompt category (\texttt{T13}--\texttt{T16}; bottom) under the same flush layout, shared axes, and validation tier codes (\textbf{T1}--\textbf{T6}) as \Cref{fig:eval_steering_bars_a} (32 runs shown; 64 runs total across both figures). Every first-draft failure across all 16 tasks (5$\times$\textbf{T4} body tag nesting, 1$\times$\textbf{T5} PB decimal precision) recovers in a single repair turn ($t_1$), yielding 64/64 (100\%) validity within one repair turn and 16/16 strict monotonicity across the $20\times$ target ladder.}
\label{fig:eval_steering_bars_b}
\end{figure}

\end{document}